\documentclass[11pt,a4paper]{article}

\usepackage[margin=1.0in]{geometry}
\usepackage[T1]{fontenc}
\usepackage[utf8]{inputenc}
\usepackage{lmodern}
\usepackage[expansion=false]{microtype}
\usepackage{amsmath,amssymb,amsthm}
\usepackage{booktabs}
\usepackage{tabularx}
\usepackage{array}
\usepackage{graphicx}
\usepackage{xcolor}
\usepackage{tikz}
\usetikzlibrary{arrows.meta,positioning,calc,shapes.geometric,fit,backgrounds}
\usepackage[numbers,sort&compress]{natbib}
\usepackage{url}
\expandafter\def\expandafter\UrlBreaks\expandafter{\UrlBreaks\do\_\do\-\do\.\do\/\do\#\do\a\do\b\do\c\do\d\do\e\do\f\do\g\do\h\do\i\do\j\do\k\do\l\do\m\do\n\do\o\do\p\do\q\do\r\do\s\do\t\do\u\do\v\do\w\do\x\do\y\do\z}
\usepackage[hypertexnames=false]{hyperref}

\definecolor{ink}{HTML}{1A1A1A}
\definecolor{muted}{HTML}{595959}
\definecolor{grid}{HTML}{D9D9D9}
\definecolor{blueA}{HTML}{0072B2}
\definecolor{orangeA}{HTML}{D55E00}
\definecolor{tealA}{HTML}{009E73}
\definecolor{purpleA}{HTML}{CC79A7}
\definecolor{amberA}{HTML}{E69F00}
\definecolor{tintBg}{HTML}{F4F6F8}

\hypersetup{
  colorlinks=true,
  linkcolor=blueA,
  citecolor=blueA,
  urlcolor=blueA,
  pdftitle={Shared Maps, Thin Veneers, and Pinpoint Switches: The Internal Geometry of Meaning, Alignment, and Surgical Control in Language Models},
  pdfauthor={Jioh Jung}
}

\newtheorem{proposition}{Proposition}
\title{\textbf{Shared Maps, Thin Veneers, and Pinpoint Switches:\\
The Internal Geometry of Meaning, Alignment, and Surgical Control in Language Models}}

\author{
  Jioh Jung \\
  Sungkyunkwan University \\
  \texttt{ziozzang@skku.edu}
}

\date{December 2026}

\begin{document}
\maketitle

\begin{abstract}
\noindent Why do independently trained language models converge on shared internal maps of human concepts while refusing to share neurons, steering vectors, or key--value (KV) caches---and why can safety alignment be peeled away through barely one percent of coordinates while single parameters at boundaries act as sharp switches? We show that three geometric regimes coexist inside one transformer residual stream. In the \emph{bulk interior}, capacity optimization packs unrelated concepts orthogonally, preserving pairwise angles up to $O(H)$ across laboratories while keeping coordinate axes private and diluting single-neuron edits across parallel channels. Within each checkpoint's private basis, safety and censorship act as a \emph{thin low-rank routing veneer} rather than a structural rewrite. At \emph{decision boundaries}---Mixture-of-Experts (MoE) routers, nonlinear gates, and multi-constraint entity intersections---weight columns align with hyperplane normals to form localized \emph{pinpoint switches}.

We formalize this mechanics and threefold attention attenuation in \texttt{Lean~4} (\texttt{P14Verify}, $70$ theorems, zero \texttt{sorry}) and test it across ten model families ($1.3\mathrm{B}$--$35\mathrm{B}$) from five laboratories on Metal and A100 CUDA across \texttt{mlxcel}, \texttt{vLLM}, and \texttt{SGLang}. Cross-laboratory concept relations agree at $r = 0.7386$--$0.9760$ even where equal-width raw coordinate cosine is $0.0024$--$0.0025$ and sibling \texttt{Base}$\to$\texttt{IT} KV transplants collapse; pure-BF16 uncensoring concentrates $6.79\times$ onto a Rank-2 subspace while preserving bulk CKA ($0.9934$) and stripping via $1.02\%$ of coordinates; a single \texttt{<bos>} token improves cross-lab agreement across $5/5$ depth quintiles while inter-pass sharpening recovers $65.97\%$ of 3-pass recurrent gain in 2 passes; and nullspace-purified static write-leverage scanning with one-sided diode clamping (\texttt{LC-SOLI}) finds non-leaking single-parameter switches in $0.22$--$0.60\,\mathrm{s}$ at $5.5\times$ lower collateral KL.
\end{abstract}

\section{Introduction}
\label{sec:intro}

\subsection{Why Looking Inside the Residual Stream Changes the Questions We Ask}

For most users and evaluation benchmarks, a large language model is a sealed box that turns an input string of tokens into probability weights over the next token. Viewed from the outside, everything the model knows, every stylistic habit it has acquired during post-training, every safety refusal policy, and every factual association are compressed together into one final vocabulary distribution. Judging a model solely through that surface lens is much like trying to deduce how an automobile engine works by listening only to the exhaust tailpipe: when the output changes, it is notoriously difficult to tell whether the core machinery was rebuilt or whether a small valve near the exit simply redirected the flow.

Inside a modern decoder transformer, however, information travels along a remarkably structured shared bus called the \emph{residual stream} \citep{elhage2021mathematical}. At each layer $\ell \in \{0, \dots, L-1\}$, a vector $h_\ell \in \mathbb{R}^H$ of width $H$ (typically $2{,}048$ to $6{,}656$ floating-point numbers per token) passes sequentially past two computational branches: a multi-head attention branch (or hybrid gated linear recurrence) that gathers context across token positions, and a feed-forward network (FFN) or Mixture-of-Experts (MoE) branch that transforms each token state nonlinearly before adding its update back onto the same shared vector $h_\ell$. Every concept the model represents---from physiological hunger and epistemic uncertainty to SQL syntax, geopolitical taboos, and language-script selection---must share those $H$ wires simultaneously.

Over the past decade, interpretability and alignment researchers have uncovered striking phenomena inside this shared stream, yet four sets of findings appear, at first glance, to pull in opposite directions.

\subsection{Four Apparent Paradoxes of Modern Language Models}

\begin{enumerate}
  \item \textbf{Universal concept maps versus non-transferable neurons and KV caches.} On one hand, the \emph{Platonic Representation Hypothesis} \citep{huh2024platonic} and convergent representation studies \citep{li2016convergent,kornblith2019similarity,arxiv2209_15430} show that neural networks trained independently by different laboratories on different datasets develop remarkably consistent internal relational maps: concepts that sit close together or far apart in one model occupy nearly the same relative angles in another. On the other hand, practitioners routinely find that neuron indices, activation steering vectors \citep{turner2023steering,zou2023representation}, sparse dictionaries, and serialized key--value (KV) caches break when moved across models---and often degrade sharply even between a pretrained \texttt{Base} checkpoint and its own instruction-tuned (\texttt{IT}) descendant. If two models share the same internal map of concepts, why cannot one model read the other's coordinates or reuse its cached attention states?

  \item \textbf{Durable conceptual knowledge versus fragile safety alignment.} Industrial post-training pipelines invest substantial reinforcement learning and preference optimization to prevent open-weight models from assisting with harmful requests or emitting restricted content. Yet weight-space ``abliteration'' \citep{arditi2024refusal}, sparse column editing \citep{russinovich2026sparbliteration}, and tiny low-rank fine-tunes \citep{arxiv2310_20624,arxiv2402_05162} routinely strip refusal behavior in seconds while leaving the model's general reasoning, coding, and factual fluency intact. If safety training alters behavior so dramatically at the surface, why is its internal footprint so shallow and removable?

  \item \textbf{Distributed bulk manifolds versus sharp single-parameter ``Golden Gate'' switches.} A central debate in mechanistic interpretability pits distributed superposition against localized atomic features. Linear representation studies \citep{park2024linear,marks2024geometry,engels2025not} argue that high-level concepts live as continuous directions or low-dimensional curved subspaces spread across hundreds of neurons, so nudging any single raw coordinate produces negligible semantic change. Yet landmark feature-clamping experiments---most famously Anthropic's ``Golden Gate Claude,'' in which clamping a single learned Sparse Autoencoder (SAE) feature caused Claude~3 Sonnet to organize virtually every reply around the Golden Gate Bridge \citep{templeton2024scaling}---alongside single-coordinate catalog switches in MoE routers demonstrate that individual directions or single coordinates can act as decisive, high-leverage behavioral switches. How can representations be broadly distributed and resistant to single-neuron edits in one experiment, yet flip cleanly under a single scalar clamp in another?

  \item \textbf{One-way feedforward depth, attention damping, and post-training drift.} Finally, because a standard transformer processes layers in a strict one-way sequence without lateral inhibition, piling dozens of superposed concepts onto one $H$-dimensional vector ought to create severe cross-concept interference and long-lived KV echoes---yet multi-head attention keeps hundreds of simultaneous concepts legible, prepending a single semantically empty \texttt{<bos>} token dramatically stabilizes deep-layer geometry \citep{xiao2024efficient,gu2025when}, looping a middle block of layers sharpens multi-step derivations \citep{dehghani2019universal,geiping2025huginn}, and sequential reinforcement learning (\texttt{RL}) followed by domain fine-tuning exhibits strongly negative raw Euclidean weight-update cosines ($\cos \approx -0.9$) without catastrophic forgetting. What physical and algebraic mechanisms govern how the residual stream damps interference, sharpens boundaries across recurrent passes, and reorganizes during post-training?
\end{enumerate}

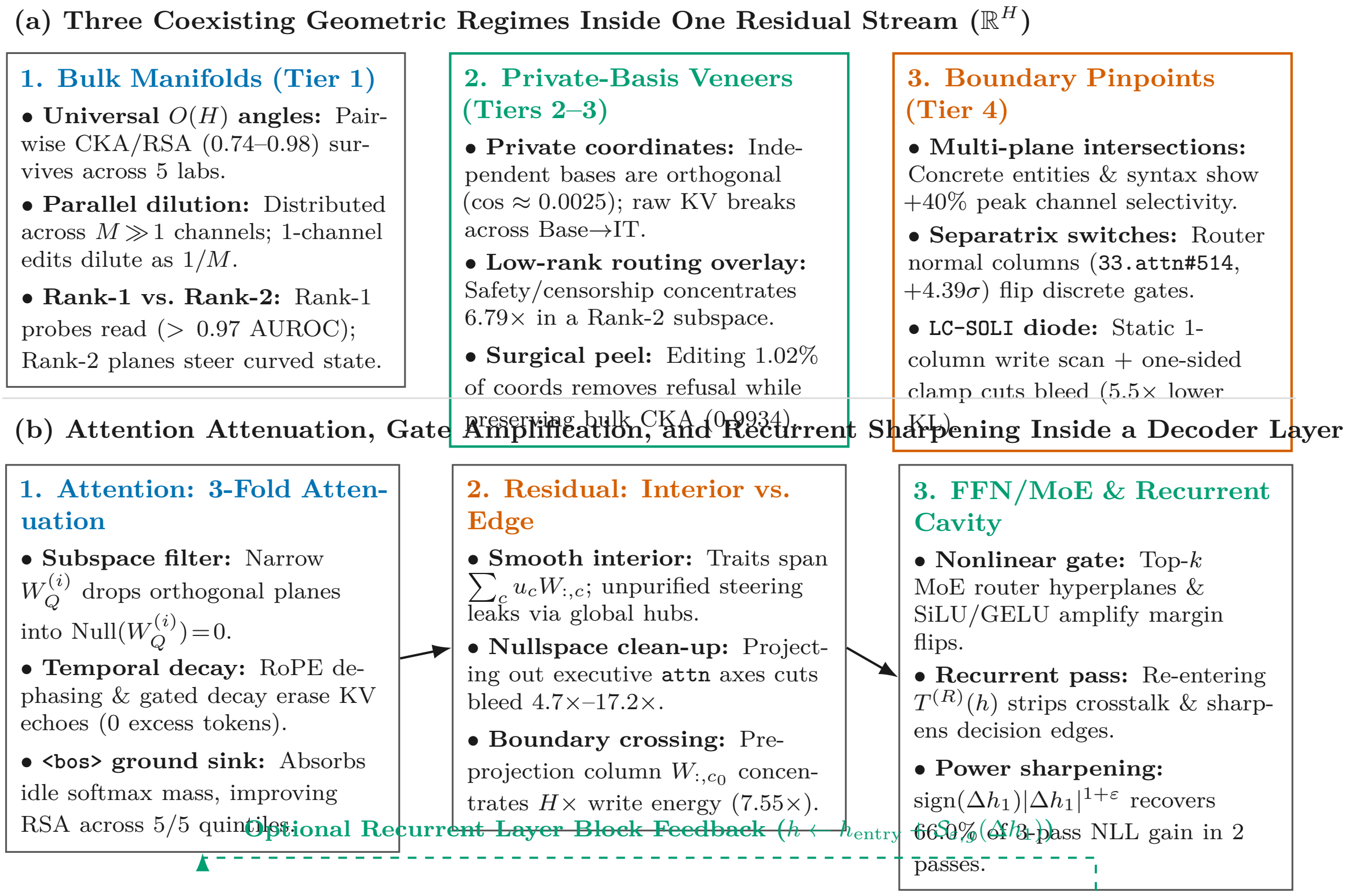
\begin{figure}[!htbp]
\centering
\resizebox{\textwidth}{!}{\begin{tikzpicture}[
    x=1cm,y=1cm,>=Latex,font=\footnotesize,
    cbox/.style={draw=ink!75, line width=0.6pt, fill=white, inner sep=5.0pt, align=left, minimum height=3.85cm, text=ink},
    lbox/.style={draw=ink!75, line width=0.6pt, fill=white, inner sep=5.0pt, align=left, minimum height=4.40cm, text=ink}
]
  \path (0.0,0.0) rectangle (15.8,10.75);

  \node[anchor=west,font=\footnotesize\bfseries,text=ink] at (0.05,10.46)
    {(a) Three Coexisting Geometric Regimes Inside One Residual Stream ($\mathbb{R}^H$)};

  \node[cbox,anchor=north,text width=4.48cm] (r1) at (2.52,10.08)
    {{\color{blueA}\textbf{1. Bulk Manifolds (Tier 1)}}\\[3pt]
     {\scriptsize $\bullet$ \textbf{Universal $O(H)$ angles:} Pairwise CKA/RSA ($0.74$--$0.98$) survives across $5$ labs.\\[2pt]
     $\bullet$ \textbf{Parallel dilution:} Distributed across $M\!\gg\!1$ channels; 1-channel edits dilute as $1/M$.\\[2pt]
     $\bullet$ \textbf{Rank-1 vs.\ Rank-2:} Rank-1 probes read ($>0.97$ AUROC); Rank-2 planes steer curved state.}};

  \node[cbox,anchor=north,draw=tealA,line width=0.85pt,text width=4.48cm] (r2) at (7.90,10.08)
    {{\color{tealA}\textbf{2. Private-Basis Veneers (Tiers 2--3)}}\\[3pt]
     {\scriptsize $\bullet$ \textbf{Private coordinates:} Independent bases are orthogonal ($\cos\!\approx\!0.0025$); raw KV breaks across Base$\to$IT.\\[2pt]
     $\bullet$ \textbf{Low-rank routing overlay:} Safety/censorship concentrates $6.79\times$ in a Rank-2 subspace.\\[2pt]
     $\bullet$ \textbf{Surgical peel:} Editing $1.02\%$ of coords removes refusal while preserving bulk CKA ($0.9934$).}};

  \node[cbox,anchor=north,draw=orangeA,line width=0.85pt,text width=4.48cm] (r3) at (13.28,10.08)
    {{\color{orangeA}\textbf{3. Boundary Pinpoints (Tier 4)}}\\[3pt]
     {\scriptsize $\bullet$ \textbf{Multi-plane intersections:} Concrete entities \& syntax show $+40\%$ peak channel selectivity.\\[2pt]
     $\bullet$ \textbf{Separatrix switches:} Router normal columns (\texttt{33.attn\#514}, $+4.39\sigma$) flip discrete gates.\\[2pt]
     $\bullet$ \textbf{\texttt{LC-SOLI} diode:} Static 1-column write scan + one-sided clamp cuts bleed ($5.5\times$ lower KL).}};

  \draw[grid,line width=0.5pt] (0.05,5.88) -- (15.75,5.88);

  \node[anchor=west,font=\footnotesize\bfseries,text=ink] at (0.05,5.48)
    {(b) Attention Attenuation, Gate Amplification, and Recurrent Sharpening Inside a Decoder Layer};

  \node[lbox,anchor=north,text width=4.42cm] (b1) at (2.48,5.08)
    {{\color{blueA}\textbf{1. Attention: 3-Fold Attenuation}}\\[3pt]
     {\scriptsize $\bullet$ \textbf{Subspace filter:} Narrow $W_Q^{(i)}$ drops orthogonal planes into $\mathrm{Null}(W_Q^{(i)})\!=\!0$.\\[2pt]
     $\bullet$ \textbf{Temporal decay:} RoPE dephasing \& gated decay erase KV echoes ($0$ excess tokens).\\[2pt]
     $\bullet$ \textbf{\texttt{<bos>} ground sink:} Absorbs idle softmax mass, improving RSA across $5/5$ quintiles.}};

  \node[lbox,anchor=north,text width=4.42cm] (b2) at (7.90,5.08)
    {{\color{orangeA}\textbf{2. Residual: Interior vs.\ Edge}}\\[3pt]
     {\scriptsize $\bullet$ \textbf{Smooth interior:} Traits span $\sum_c u_c W_{:,c}$; unpurified steering leaks via global hubs.\\[2pt]
     $\bullet$ \textbf{Nullspace clean-up:} Projecting out executive \texttt{attn} axes cuts bleed $4.7\times$--$17.2\times$.\\[2pt]
     $\bullet$ \textbf{Boundary crossing:} Pre-projection column $W_{:,c_0}$ concentrates $H\times$ write energy ($7.55\times$).}};

  \node[lbox,anchor=north,text width=4.42cm] (b3) at (13.32,5.08)
    {{\color{tealA}\textbf{3. FFN/MoE \& Recurrent Cavity}}\\[3pt]
     {\scriptsize $\bullet$ \textbf{Nonlinear gate:} Top-$k$ MoE router hyperplanes \& SiLU/GELU amplify margin flips.\\[2pt]
     $\bullet$ \textbf{Recurrent pass:} Re-entering $T^{(R)}(h)$ strips crosstalk \& sharpens decision edges.\\[2pt]
     $\bullet$ \textbf{Power sharpening:} $\mathrm{sign}(\Delta h_1)|\Delta h_1|^{1+\varepsilon}$ recovers $66.0\%$ of 3-pass NLL gain in 2 passes.}};

  \draw[->,line width=0.8pt,draw=ink] (b1.east) -- (b2.west);
  \draw[->,line width=0.8pt,draw=ink] (b2.east) -- (b3.west);
  \draw[->,line width=0.75pt,dashed,draw=tealA]
    (b3.south) -- (13.32,0.30) -- node[above=1.2pt,font=\scriptsize\bfseries,text=tealA]
    {Optional Recurrent Layer Block Feedback ($h \leftarrow h_{\mathrm{entry}} + \mathcal{S}_{\varepsilon,g}(\Delta h_1)$)}
    (2.48,0.30) -- (b1.south);
\end{tikzpicture}}
\caption{\textbf{Three geometric regimes coexist inside one transformer residual stream and are stabilized by threefold attention attenuation and nonlinear gate amplification.} \textbf{(a)} In the smooth \emph{bulk interior} (Tier~1), models pack unrelated concepts orthogonally, preserving pairwise angles up to $O(H)$ across laboratories while diluting single-channel edits. Within each checkpoint's \emph{private coordinate basis} (Tiers~2--3), safety and censorship policies act as a low-rank routing veneer ($6.79\times$ Rank-2 concentration) removable via $1.02\%$ of coordinates while leaving bulk CKA at $0.9934$. At \emph{decision boundaries} (Tier~4), multi-plane intersections and MoE/FFN hyperplane normals create localized pinpoints (\texttt{33.attn\#514}, \texttt{LC-SOLI} pre-projection columns) where one parameter flips discrete gates. \textbf{(b)} Inside each decoder layer, multi-head attention damps superposition crosstalk across space ($W_Q^{(i)}$ null-filtering), time (RoPE/gated decay), and idle heads (\texttt{<bos>} ground sink), while nonlinear gates and optional recurrent layer-block passes sharpen boundary margins.}
\label{fig:overview}
\end{figure}

\subsection{Plain-Language Geometric Resolution: Compasses, Veneers, and Watershed Ridges}

The central thesis of this monograph is that all four puzzles dissolve once we stop treating ``a representation'' as a single undifferentiated object and instead distinguish \textbf{where} a state sits inside the residual stream and \textbf{which symmetry transformations} an observation or intervention respects (Figure~\ref{fig:overview}). Before writing a single equation, three everyday physical analogies capture the entire architecture:

\paragraph{1. The surveyor's compass analogy (Bulk manifolds and the five-tier symmetry hierarchy).}
Imagine two independent teams of surveyors mapping the same mountain range. Team~A sets its map grid with north pointing toward magnetic north; Team~B rotates its drawing board by $37^\circ$ and numbers its grid axes in reverse order. If you compare the raw $(x, y)$ grid numbers written in Team~A's notebook against Team~B's notebook without rotating the page, the numbers show zero correlation. Yet if you measure the \emph{distances and angles between mountain peaks} on both maps, the two maps match almost perfectly.

A transformer residual stream has the exact same freedom. Because every linear read from the stream (such as a query projection $W_Q$) and every linear write back into the stream (such as an output projection $W_O$) can absorb an orthogonal rotation $Q \in O(H)$ without changing the network's input--output function (up to elementwise normalizations and nonlinearities), independently trained models have no reason to align neuron~\#514 in Google's \texttt{Gemma-4} with neuron~\#514 in Alibaba's \texttt{Qwen4}. What they \emph{do} share is the pressure to pack hundreds of real-world concepts into $H$ dimensions with minimal mutual interference---which information theory dictates is achieved by placing unrelated concepts at $90^\circ$ to one another and preserving the true semantic correlations among related ones. Consequently, \emph{second-order concept relations} (angles between concepts) are universal across laboratories, whereas \emph{raw coordinate axes} and \emph{internal attention head KV gauges} remain private to each checkpoint.

\paragraph{2. The highway detour-sign analogy (Alignment as a private-basis veneer).}
Now suppose a city wants to prevent drivers from entering a hazardous industrial district. One option is to bulldoze the entire city's road grid and rebuild every neighborhood from scratch; that would destroy normal commuter traffic everywhere. The cheap, reversible option is to leave the entire city map untouched and install a handful of detour signs at the specific highway exit ramps leading into that district, routing approaching cars onto a polite turnaround loop (``I cannot assist with that request'').

Post-training safety and censorship alignment in open-weight language models overwhelmingly takes the second form. Because the bulk relational map of the world is already tightly packed and needed for benign reasoning, preference optimization installs a thin, low-rank \emph{routing veneer} inside the checkpoint's private coordinate basis that detects harm-related or taboo directions and steers generation toward a refusal template. This explains simultaneously why internal linear probes still detect the forbidden distinction clearly even while output text refuses to answer, why stripping a Rank-2 subspace or editing just $1.02\%$ of site-channel coordinates removes refusal while preserving $99.3\%$ of bulk concept geometry ($\mathrm{CKA}=0.9934$), and why defensive *Fool's Gold* decoys \citep{arxiv2608_17202} fail if aligned with the refusal direction yet survive intact when compiled orthogonally to it.

\paragraph{3. The mountain watershed-ridge analogy (Bulk dilution versus decision-boundary pinpoints).}
Finally, why do single-parameter edits usually do very little, yet occasionally flip an entire behavior? Picture raindrops falling on a landscape. In the middle of a broad, gently sloping valley floor (\emph{the smooth bulk interior}), shifting a single pebble by one inch does not change where the water flows; thousands of neighboring stones share the load in parallel, so any single-coordinate nudge is diluted as $1/M$. Even if you measure the valley's slope accurately with a single compass bearing (\emph{Rank-1 probing}), diverting a wide stream that curves slightly as it flows down the valley requires a wider two-dimensional barrier (\emph{Rank-2 plane steering}).

Now walk up to a knife-edge \emph{watershed ridge} on the Continental Divide---or to the intersection where three steep ridges meet at a sharp peak (\emph{a decision boundary}). One millimeter to the left sends water to the Pacific; one millimeter to the right sends water to the Atlantic. Inside a transformer, two structures create exactly such sharp ridges: (i)~\emph{explicit architectural gates}, such as top-$k$ Mixture-of-Experts routers and gated FFN units, which slice the residual stream with hyperplane thresholds, and (ii)~\emph{multi-constraint entity or syntax intersections} (such as ``Golden Gate Bridge'' or ``SQL relational syntax''), which require several independent factual and syntactic conditions to hold simultaneously. Whenever a single residual coordinate---or, in dense models whose residual basis is arbitrarily rotated, a single \emph{pre-projection weight column} in \nolinkurl{o_proj} or \nolinkurl{down_proj}---points orthogonally across that ridge normal while sitting at $90^\circ$ to unrelated tasks, nudging that single parameter pushes the state cleanly across the threshold with virtually zero collateral damage. Better still, replacing an always-on push with a \emph{one-sided diode clamp} (like an electrical surge protector that clips voltage spikes above a threshold $\tau$ while doing nothing at normal voltages) eliminates undesired boundary excursions while leaving normal prompts bit-for-bit untouched.

\paragraph{4. Filters, ground wires, and optical cavities (Attention attenuation and recurrent sharpening).}
How does the transformer keep this landscape from drowning in noise as signals travel across $24$ to $60$ layers? Multi-head attention acts as a three-stage stabilizer: each head's narrow query matrix $W_Q^{(i)}$ acts as a \emph{spatial band-pass filter} whose null space ignores $H - d_h$ orthogonal concepts; rotary position phase rotation (RoPE) \citep{su2024roformer} and gated linear decay \citep{yang2025gated} act as \emph{acoustic damping foam} that erases temporary steering echoes the moment an intervention turns off; and the leading \texttt{<bos>} token acts as an \emph{electrical ground wire} \citep{xiao2024efficient} where idle attention heads dump their softmax probability mass instead of injecting parasitic background noise from random content tokens. When a block of middle layers is traversed a second or third time (\emph{looped or recurrent depth}), it behaves like an \emph{optical resonator cavity}: each pass strips away a little more off-axis crosstalk and steepens the contrast between true decision boundaries and diffuse background noise---a process we can accelerate algebraically between Pass~1 and Pass~2 via signed power sharpening.

\subsection{Contributions and Monograph Roadmap}

To evaluate these claims without relying on external Python graph wrappers that diverge from production serving kernels, we execute all measurements directly inside a white-box-instrumented fork of the open-source Rust/MLX inference engine \texttt{mlxcel} \citep{lablup2026mlxcel} across Apple Silicon unified memory (Metal) and NVIDIA A100 GPUs (CUDA), and independently replicate our core relational, probing, and steering measurements inside unmodified \texttt{vLLM~0.35.0} \citep{arxiv2309_06180} and \texttt{SGLang~1.0.1} \citep{zheng2024sglang} via the zero-core-patch compiled-graph plug-in \texttt{livectl} \citep{jung2026livectl,jung2026p2}. Every algebraic proposition and statistical sign-test bound in this monograph is machine-checked in a self-contained \texttt{Lean~4} package (\texttt{P14Verify}, bundled under \nolinkurl{anc/lean/} alongside deterministic measurement scripts in \nolinkurl{anc/scripts/} and serialized telemetry ledgers in \nolinkurl{anc/data/}).

Our five integrated contributions organize the remainder of the monograph:

\begin{enumerate}
  \item \textbf{Five-tier symmetry mechanics and machine-checked residual-stream algebra (Section~\ref{sec:theory}).} We organize representational observables into five symmetry tiers ($O(H)$ concept relations, raw residual coordinates, internal $O(d_k)$ attention KV gauges, $\mathcal{S}_H$ peak channel sets, and $\mathbb{R}_{>0}^H$ pre-norm weight scales) and prove Propositions~1--5 in \texttt{Lean~4} (\texttt{P14Verify}, $70$ hand-written theorems, zero \texttt{sorry}), covering MIMO orthogonal packing, bulk dilution versus decision-boundary pinpoint switches, curved Rank-1/Rank-2 subspaces, threefold attention attenuation, recurrent inter-pass power sharpening, and pre-norm scale-gauge illusions.

  \item \textbf{Internal linear readouts versus surface token probabilities (Section~\ref{sec:readout}).} Across word-order-swapped physiological pairs ($216$ trials, where bag-of-words shortcuts are provably useless), plausibility-inverted boundary violations ($144$ trials), minimal code bugs ($80$ trials), and a controlled five-level readout comparison across seven models from five laboratories, we show that surface next-token NLL and zero-shot self-report systematically under-read or invert distinctions that simple linear probes recover cleanly from branch-exit activations ($83.3\%$ vs.\ $56.9\%$ on physiological word swaps; $100.0\%$ vs.\ $19.4\%$ on boundary violations; mean $\mathrm{AUROC}\;0.9585$--$0.9963$).

  \item \textbf{The exact horizon of cross-model universality and raw KV-cache sharing (Section~\ref{sec:convergence}).} Across $45$ pairs of ten models from five laboratories (Alibaba, Google, Kakao, Prime~Intellect, and Muse), second-order concept relations converge strongly ($r = 0.7386$--$0.9760$) even after partialing out bag-of-words overlap, dedicated sentence embeddings, and untrained random-transformer features ($r = 0.5160$--$0.8232$, peaking at $0.8432$ in relative depth $0.6$--$0.8$). Yet equal-width independent coordinate bases are orthogonal ($\cos = 0.0024$--$0.0025$), peak channels reallocate $4.2\times$--$17.8\times$ below within-checkpoint prompt-split floors during post-training, and transplanting raw on-disk KV caches across sibling \texttt{Base}$\to$\texttt{IT} checkpoints collapses generation ($D_{\mathrm{KL}} = 2.71$--$8.18$\,nats)---while surviving across refusal-veneer edits ($D_{\mathrm{KL}} = 0.0599$\,nats).

  \item \textbf{Private-basis alignment veneers versus decision-boundary pinpoints, attention damping, and recurrent sharpening (Sections~\ref{sec:veneer}--\ref{sec:pinpoint}).} On matched pure-BF16 \nolinkurl{Qwen4-35B-A3B} variants with zero quantization confound, we show that community uncensoring leaves 30-concept bulk geometry unchanged ($\mathrm{CKA}=0.9934$) while concentrating $6.7902\times$ onto a 52-site Rank-2 refusal subspace; editing $1.02\%$ of coordinates strips refusal at $5.4\times$ lower benign KL than dense Rank-2 ablation, closed-loop $\mathrm{Null}(U_{\mathrm{harm}}^\top)$ gating achieves $0.0000$ benign KL, and orthogonal N-gram KV decoys survive veneer stripping. Conversely, at MoE router boundaries (\texttt{33.attn\#514}, $+4.3856\sigma$ column norm) and concrete entity/syntax intersections ($+39.7\%$ and $+39.1\%$ single-channel selectivity over abstract traits), localized interventions actuate cleanly; a single leading \texttt{<bos>} token improves cross-lab RSA across $5/5$ depth quintiles; and 2-pass signed power sharpening recovers $65.97\%$ of 3-pass recurrent NLL gain.

  \item \textbf{Post-training tomography, non-leaking nullspace steering, and sub-second single-parameter surgical control via \texttt{LC-SOLI} (Sections~\ref{sec:plasticity}--\ref{sec:guide}).} Auditing $1.53\,\mathrm{TB}$ of weights across $14$ checkpoints resolves negative raw task-vector cosines ($[-0.92, -0.80]$) into $89.6^\circ$--$90.6^\circ$ gauge-normalized orthogonality, uncovers a $>174\times$ router--attention double dissociation between RL and domain fine-tuning, and tracks the 645-layer \texttt{INT4} quantization cliff ($r = 0.90939$). Finally, we show why clean probes ($\mathrm{AUROC}=1.000$) leak under additive steering via shared executive attention axes, cut off-target bleed $4.7\times$--$17.2\times$ via Gram--Schmidt nullspace projection, and introduce \textbf{\texttt{LC-SOLI}}---a $0.22$--$0.60\,\mathrm{s}$ static single-column discovery and one-sided diode-clamping method verified on live multi-sentence generations and executable Python unit tests.
\end{enumerate}

\subsection{Background Primer: Reconciling Five Threads of Prior Literature}
\label{sec:related}

To orient readers arriving from machine learning systems, neuroscience, physics, or AI safety, we briefly connect the five research traditions that our three-regime residual mechanics brings under one roof:

\paragraph{1. Representational convergence and the Platonic Representation Hypothesis.}
Since early studies of convergent feature learning \citep{li2016convergent,arxiv1706_05806}, researchers have compared internal representations across neural networks using second-order relational metrics such as Centered Kernel Alignment (CKA) \citep{kornblith2019similarity,arxiv2210_16156,arxiv2405_01012}, relative anchor projections \citep{arxiv2209_15430,arxiv2305_06329}, and permutation-modulo weight matching \citep{ainsworth2023git,arxiv2110_06296,arxiv2211_08403}. Most prominently, \citet{huh2024platonic} proposed that as vision and language models scale, their internal distance structures converge toward a shared statistical model of reality (recently extended to Jacobian spaces \citep{arxiv2611_33304}, lossy-observation estimators \citep{arxiv2611_37526}, and strategic games \citep{arxiv2612_09309,arxiv2611_12869}). Yet practical model-stitching and cross-model vector-transfer studies \citep{arxiv2106_07682,arxiv2612_09098,arxiv2612_11053} repeatedly run into hard walls when moving raw activations or KV caches across checkpoints. Section~\ref{sec:convergence} resolves this tension by proving and measuring the exact boundary between universal $O(H)$-invariant bulk relations (Tier~1) and private coordinate and head-internal KV gauges (Tiers~2 and 2b).

\paragraph{2. Linear probes, Representation Engineering, and curved manifolds.}
Linear classifier probes \citep{arxiv1610_01644,hewitt2019designing,arxiv2003_12298,arxiv2102_12452}, latent knowledge discovery \citep{arxiv2212_03827,arxiv2303_08112}, and the Linear Representation Hypothesis \citep{park2024linear,marks2024geometry,arxiv2309_00941,arxiv2310_02207} established that semantic attributes can often be read out along flat directions in activation space, inspiring top-down Representation Engineering and contrastive activation addition \citep{zou2023representation,turner2023steering,arxiv2312_06681,arxiv2306_03341,arxiv2310_15213}. At the same time, \citet{engels2025not} showed that many features trace multi-dimensional or curved trajectories rather than strict 1D lines, and \citet{arxiv2611_26584} noted that post-training alters how models verbalize what they internally represent. Proposition~\ref{prop:pinpoint}(ii) and Sections~\ref{sec:readout} and~\ref{sec:veneer} explain both facts together: a single Rank-1 axis suffices to \emph{read} a curved manifold cleanly (outperforming output NLL and verbal self-report), whereas \emph{erasing or steering} a curved veneer requires a Rank-2 plane or nullspace-purified executive subspace \citep{arxiv2004_07667,belrose2023leace,wu2024reft}.

\paragraph{3. Safety alignment veneers, abliteration, sparse corridors, and defensive decoys.}
Fine-tuning and pruning studies have repeatedly observed that safety alignment in open-weight models is surprisingly brittle \citep{arxiv2310_20624,arxiv2402_05162,jain2024mechanistically,arxiv2401_01967,arxiv2402_14811}. \citet{arditi2024refusal} showed that projecting out a single refusal direction (``abliteration'') disables refusal across many chat models, sparking automated directional optimization tools \citep{heretic2025github,weightless2025github,arxiv2611_17846,arxiv2612_06691}, projection detectors \citep{arxiv2612_02704}, inseparability defenses (\texttt{INSEP} \citep{arxiv2611_28314}), sparse column editing (\emph{Sparbliteration} \citep{russinovich2026sparbliteration}), and defensive deception traps (\emph{Fool's Gold} \citep{arxiv2608_17202}). Section~\ref{sec:veneer} puts these empirical observations on a rigorous pure-BF16 footing: we eliminate quantization confounds, expose the hub-channel row-energy trap, measure $6.79\times$ signed Rank-2 refusal concentration alongside $\mathrm{CKA}=0.9934$ bulk invariance, and prove why orthogonal KV decoys (\texttt{Phantom-KV} style \citep{phantomkv2025github}) survive veneer stripping while refusal-aligned decoys vanish.

\paragraph{4. Superposition, monosemantic SAE features, knowledge slots, and MoE gates.}
In mechanistic circuit analysis \citep{elhage2021mathematical,elhage2022toy,arxiv2211_00593,arxiv2304_14997,arxiv2309_16042,arxiv2403_17806}, Sparse Autoencoders (SAEs) \citep{arxiv2309_08600,arxiv2403_19647,templeton2024scaling} and localized factual-editing methods \citep{meng2022locating,dai2022knowledge,allenzhu2025physics33} demonstrated that specific learned dictionary directions---such as Anthropic's Golden Gate Bridge feature \citep{templeton2024scaling}---can actuate concrete concepts potently, whereas raw individual neurons rarely look monosemantic \citep{arxiv2401_12181,arxiv2311_17030}. Sections~\ref{sec:pinpoint} and~\ref{sec:plasticity} show that distributed bulk superposition and sharp single-parameter switches are not rival theories of the whole network, but different locations on the same geometry: smooth valley interiors dilute single coordinates ($11/11$ runs), whereas MoE router hyperplanes \citep{dai2024deepseekmoe}, multi-constraint entity intersections ($+40\%$ single-channel selectivity), and pre-projection \nolinkurl{o_proj}/\nolinkurl{down_proj} columns ($7.55\times$ energy concentration) form genuine decision-boundary pinpoints discoverable in under a second via \texttt{LC-SOLI}.

\paragraph{5. Attention sinks, looped recurrent cavities, post-training task vectors, and white-box serving.}
Finally, streaming attention-sink studies \citep{xiao2024efficient,gu2025when,sun2024massive}, rotary and gated decay architectures \citep{su2024roformer,yang2025gated}, recurrent-depth transformers \citep{dehghani2019universal,giannou2023looped,geiping2025huginn,bae2025relaxed}, task-vector and post-training plasticity analyses \citep{ilharco2023editing,yadav2023ties,biderman2024lora,kosson2024rotational,wang2024esft,gromov2025unreasonable,skean2025layer,kumar2025scaling,martin2021implicit}, and live interpretability serving frameworks \citep{arxiv2403_07809,arxiv2611_37983,arxiv2612_00974,arxiv2612_21589,jung2026p2} have largely evolved as separate subfields. Sections~\ref{sec:pinpoint}--\ref{sec:guide} connect them directly to residual-stream geometry: threefold attention attenuation keeps superposed manifolds legible across depth, signed power sharpening accelerates recurrent-block boundary separation, \texttt{RMSNorm} scale-gauge normalization resolves negative task-vector cosines into $90^\circ$ orthogonal updates, and three-engine verification across \texttt{mlxcel}, \texttt{vLLM}, and \texttt{SGLang} confirms that these geometric laws are properties of the weights rather than of any single serving runtime.

\section{Residual-Stream Mechanics, Symmetry Tiers, and Formal Foundations}
\label{sec:theory}

To make the monograph self-contained for readers outside mechanistic interpretability, we first trace how vectors move through a modern transformer layer in plain terms, then define the five symmetry tiers that organize all cross-model and cross-stage comparisons, and finally state Propositions~1--5 together with their intuitive meanings and machine-checked \texttt{Lean~4} counterparts.

\subsection{How a Decoder Residual Stream Works and How We Measure It}
\label{sec:setup}

Think of a $L$-layer decoder transformer as a long corridor with $L$ workstations arranged in series. Each token enters the corridor as an initial vector $h_0 \in \mathbb{R}^H$ produced by the token embedding table. As the vector walks past layer $\ell \in \{0, \dots, L-1\}$, two branches read from the corridor and add their updates back onto it:
\begin{equation}
  h_{\ell + \frac{1}{2}} = h_\ell + y_{\ell,\mathrm{attn}}(h_{\le t,\ell}),
  \qquad
  h_{\ell + 1} = h_{\ell + \frac{1}{2}} + y_{\ell,\mathrm{mlp}}\!\left(h_{\ell + \frac{1}{2}}\right).
  \label{eq:residual_update}
\end{equation}
In plain words:
\begin{itemize}
  \item $y_{\ell,\mathrm{attn}} \in \mathbb{R}^H$ is the \textbf{context-mixing branch output}---produced either by standard multi-head self-attention (in dense models such as \texttt{Gemma-4} and recurrent-depth \nolinkurl{Inkling-2-Mini}) or by interleaved full self-attention and gated linear recurrence (\texttt{GatedDeltaNet} in hybrid models such as \nolinkurl{Qwen4-35B-A3B} and \texttt{Qwen3.8-27B}).
  \item $y_{\ell,\mathrm{mlp}} \in \mathbb{R}^H$ is the \textbf{channel-transformation branch output}---produced either by a dense gated feed-forward network (\texttt{SiLU} or \texttt{GELU} MLP) or by a sparse top-$k$ Mixture-of-Experts (\texttt{MoE}) block plus any shared expert or per-layer token-indexed embedding (\texttt{PLE}) branch.
\end{itemize}

\paragraph{Why tap branch exits rather than only the cumulative stream?}
If you place a microphone inside the main corridor $h_{\ell+1}$, you hear the sum of everything written by layers $0$ through $\ell$ all mixed together. If instead you place a sensor directly at the doorway where a branch finishes its computation and rejoins the corridor---that is, directly on $y_{\ell,\mathrm{attn}} \in \mathbb{R}^H$ and $y_{\ell,\mathrm{mlp}} \in \mathbb{R}^H$---you isolate what \emph{that specific layer and branch} is actively injecting right now. Across an $L$-layer model, these two branch-exit tap points yield $S = 2L$ clean vectors in $\mathbb{R}^H$ per token, giving $2L \times H$ addressable coordinates that we denote using human-readable \texttt{ParamId} strings:
\[
  \texttt{<layer>.<attn|mlp>\#<channel>}
  \quad
  (\text{e.g., \texttt{33.attn\#514} at layer $33$ attention exit}).
\]
When we also inspect internal pre-projection features in Section~\ref{sec:plasticity}---specifically the input coordinates entering the final linear write matrix $W_O$ (\nolinkurl{o_proj}) of attention or $W_{\mathrm{down}}$ (\nolinkurl{down_proj}) of an MLP---each internal coordinate $m$ corresponds physically to injecting a single column $W_{:,m} \in \mathbb{R}^H$ into the branch exit $y_s$.

\paragraph{Forward-only contrast scanning (extracting concept directions without gradients).}
How do we locate a concept such as ``physiological hunger,'' ``epistemic humility,'' ``harm-refusal guard,'' or ``Golden Gate Bridge'' inside those $2L$ tap sites without running backpropagation or altering any weights? We present $n_+$ short positive contrast prompts $\mathcal{D}_+$ expressing the target pole and $n_-$ matched negative prompts $\mathcal{D}_-$ expressing its foil (holding template framing and length closely matched). For each prompt, we average the branch-exit vector $y_s \in \mathbb{R}^H$ across its last $r = 3$ prompt tokens (the executive summary window right before generation begins). Letting $\mu_s^+, \mu_s^- \in \mathbb{R}^H$ and $\sigma_s^+, \sigma_s^- \in \mathbb{R}_{\ge 0}^H$ denote the coordinate-wise means and standard deviations across $\mathcal{D}_+$ and $\mathcal{D}_-$, we compute two simple quantities at every site $s \in \{1, \dots, 2L\}$:
\begin{equation}
  u_s = \frac{\mu_s^+ - \mu_s^-}{\|\mu_s^+ - \mu_s^-\|_2 + \varepsilon_0} \in \mathbb{R}^H,
  \qquad
  z_{s,c} = \frac{|\mu_{s,c}^+ - \mu_{s,c}^-|}{\sqrt{\frac{1}{2}\big((\sigma_{s,c}^+)^2 + (\sigma_{s,c}^-)^2\big)} + \varepsilon_0}.
  \label{eq:contrast_scan}
\end{equation}
Here $u_s$ is the \textbf{unit concept direction} at site $s$ (a compass arrow pointing from the negative pole to the positive pole in $\mathbb{R}^H$), while $z_{s,c}$ is the \textbf{single-channel signal-to-noise ratio (Read-SNR)} of individual coordinate $c \in \{0, \dots, H-1\}$ at site $s$. Its site-wide maximum $z_{\max} = \max_{s,c} z_{s,c}$ measures whether the contrast concentrates sharply onto one coordinate ($z_{\max}$ large) or spreads broadly across hundreds of channels.

\paragraph{Measuring behavioral disruption honestly via first-token KL divergence.}
Whenever we perturb a representation during generation---whether by adding $\alpha u_s$ along a concept vector, projecting out a Rank-2 refusal plane, or clamping a single coordinate---we must measure not only whether the target behavior moved, but also how much collateral damage was inflicted on unrelated prompts. Counting whether greedy output strings changed ($0$ or $1$) is notoriously misleading because a tiny logit perturbation on token~3 can flip one synonym and make every subsequent word diverge ($100\%$ string mismatch even for harmless noise). Throughout this work, we measure collateral disruption via exact forward \textbf{first-token Kullback--Leibler (KL) divergence} in nats over the full vocabulary $V$:
\begin{equation}
  D_{\mathrm{KL}}\!\left(p_{\mathrm{base}} \,\|\, p_{\mathrm{mod}}\right)
  = \sum_{v=1}^{V} p_{\mathrm{base}}(v) \ln \frac{p_{\mathrm{base}}(v)}{p_{\mathrm{mod}}(v)} \ge 0,
  \label{eq:first_tok_kl}
\end{equation}
which equals $0.0000$\,nats if and only if the modified runtime reproduces the unperturbed model's exact probability distribution over all $V$ tokens.

\subsection{The Five-Tier Symmetry Hierarchy}
\label{sec:symmetries}

Returning to our surveyor analogy from Section~\ref{sec:intro}, why do some interpretability benchmarks declare two models ``almost identical'' while others declare the very same two models ``completely unrelated''? Because different metrics ask questions that are invariant under different mathematical symmetry groups. Table~\ref{tab:five_tiers} organizes every observable studied in this monograph from the \emph{widest} symmetry group (most universal across laboratories) down to the \emph{narrowest} coordinate- and gauge-locked observables.

\begin{table}[!htbp]
\centering
\footnotesize
\setlength{\tabcolsep}{4.5pt}
\caption{\textbf{Organizing residual-stream observables by their mathematical symmetry group predicts exactly what survives across laboratories, post-training stages, and serving engines.} From Tier~1 (invariant under any orthogonal rotation $O(H)$) down to Tier~4 (locked to exact coordinate indices), shrinking the symmetry group shrinks the sharing horizon from universal cross-lab agreement to checkpoint-private instability.}
\label{tab:five_tiers}
\begin{tabularx}{\textwidth}{@{}l l >{\raggedright\arraybackslash}p{3.2cm} >{\raggedright\arraybackslash}X@{}}
\toprule
\textbf{Tier} & \textbf{Observable} & \textbf{Invariance Group} & \textbf{Plain-Language Meaning \& Empirical Horizon} \\
\midrule
\textbf{Tier 1} & Concept-relation Gram / CKA / RSA & Orthogonal group $O(H)$ (any basis rotation or reflection) & \emph{Angles between concepts on the map.} Universal across all $10$ models and $5$ laboratories ($r = 0.74$--$0.98$) and preserved across uncensoring ($\mathrm{CKA}=0.9934$). \\
\addlinespace[3pt]
\textbf{Tier 2} & Unrotated residual coordinates $h_\ell \in \mathbb{R}^H$ & Identity $\{I_H\}$ (shared residual basis required) & \emph{Raw compass bearings in the main corridor.} Orthogonal across independent models ($\cos = 0.0024$--$0.0025$), but largely inherited within a single fine-tuning lineage ($\cos = 0.92$--$0.99$). \\
\addlinespace[3pt]
\textbf{Tier 2b} & On-disk attention KV tensors $(k_h, v_h) \in \mathbb{R}^{d_k}$ & Identity $\{I_{d_k}\}$ inside each attention head & \emph{Private head-internal sockets.} Even when Tier~2 residual coordinates stay aligned, head rotations $R_h \in O(d_k)$ during \texttt{Base}$\to$\texttt{IT} break raw KV-cache transplants ($D_{\mathrm{KL}} = 2.71$--$8.18$\,nats). \\
\addlinespace[3pt]
\textbf{Tier 3} & Multi-site concept vectors $\{u_s\}_{s=1}^{2L}$ & Shared basis + stable circuit weights & \emph{Multi-layer steering arrows.} Portable across engines on identical weights ($\cos \ge 0.9968$) and moderate within-lineage edits ($\cos = 0.34$--$0.88$), but broken by full basis rotations. \\
\addlinespace[3pt]
\textbf{Tier 4} & Peak channel sets $\mathrm{Top}\text{-}k$ (\texttt{ParamId}s) & Coordinate permutations $\mathcal{S}_H$ only & \emph{Which individual wires carry the loudest peak.} Drifts $4.2\times$--$17.8\times$ below prompt-split floors across post-training and reorders under 1-ULP engine/dtype shifts, except at structural router pinpoints. \\
\addlinespace[3pt]
\textbf{Tier 5} & Pre-norm weight matrices $W$ & Positive row/global scale $\mathbb{R}_{>0}$ (\texttt{RMSNorm} gauge) & \emph{Weight directions modulo radial inflation.} Raw Euclidean task vectors show spurious $\cos \in [-0.92, -0.80]$ due to radial scale drift; Frobenius-normalized updates are $89.6^\circ$--$90.6^\circ$ orthogonal. \\
\bottomrule
\end{tabularx}
\end{table}

Formally, given $M$ unit concept directions $\{u_s^{(1)}, \dots, u_s^{(M)}\} \subset \mathbb{R}^H$ extracted at each tap site $s \in \{1, \dots, S\}$, the \textbf{Tier-1 site-averaged concept Gram matrix} $G \in \mathbb{R}^{M \times M}$ has entries
\begin{equation}
  G_{ij} = \frac{1}{S} \sum_{s=1}^{S} \left\langle u_s^{(i)},\, u_s^{(j)} \right\rangle.
  \label{eq:multisite_gram}
\end{equation}
For any site-wise orthogonal matrices $Q_s \in O(H)$ ($Q_s^\top Q_s = I_H$), replacing every vector by $Q_s u_s^{(i)}$ leaves $G_{ij}$ identically unchanged: $\langle Q_s u_s^{(i)}, Q_s u_s^{(j)} \rangle = \langle u_s^{(i)}, u_s^{(j)} \rangle$. Comparing two models $A$ and $B$ via the Pearson correlation of the strict upper triangles of $G^{(A)}$ and $G^{(B)}$ (Representational Similarity Analysis, \textbf{RSA}) or via \textbf{linear Centered Kernel Alignment (CKA)} \citep{kornblith2019similarity},
\begin{equation}
  \mathrm{CKA}(G^{(A)}, G^{(B)}) = \frac{\langle \tilde{G}^{(A)}, \tilde{G}^{(B)} \rangle_F}{\|\tilde{G}^{(A)}\|_F \, \|\tilde{G}^{(B)}\|_F},
  \qquad
  \tilde{G} = H_M G H_M,\quad H_M = I_M - \frac{1}{M}\mathbf{1}\mathbf{1}^\top,
  \label{eq:cka_def}
\end{equation}
therefore tests pure relational geometry while remaining completely blind to coordinate rotations. By contrast, \textbf{Tier-2} raw coordinate cosine $\langle h^{(A)}, h^{(B)} \rangle / (\|h^{(A)}\|\|h^{(B)}\|)$ vanishes whenever $Q_s$ rotates the basis by $90^\circ$ (\texttt{P14Verify}: \nolinkurl{site_averaged_gram_orthogonal_invariance} and \nolinkurl{orthogonal_basis_preserves_tier1_gram_while_zeroing_tier2_raw_cosine}).

Even more subtly, why do we need \textbf{Tier~2b} separate from Tier~2? Inside an attention head of dimension $d_k$, the attention logit between query token $t$ and cached token $\tau$ is $\langle W_Q h_t, W_K h_\tau \rangle$, and the value written back to the residual stream is $W_O (W_V h_\tau)$. Suppose post-training rotates the head's internal matrices by an orthogonal matrix $R_h \in O(d_k)$:
\begin{equation}
  W_Q' = R_h W_Q,\qquad W_K' = R_h W_K,\qquad W_V' = R_h W_V,\qquad W_O' = W_O R_h^\top.
  \label{eq:kv_head_gauge}
\end{equation}
On the model's \emph{own} forward pass, $R_h$ cancels out completely: $\langle R_h W_Q h_t, R_h W_K h_\tau \rangle = \langle W_Q h_t, W_K h_\tau \rangle$ and $(W_O R_h^\top)(R_h W_V h_\tau) = W_O W_V h_\tau$. Every residual activation $h_\ell$ in the main corridor remains $100\%$ identical (Tier-2 cosine $= 1.0$). Yet if a serving system loads the \emph{donor's raw on-disk key vector} $k_\tau = W_K h_\tau$ directly into the recipient head $W_Q' = R_h W_Q$, the cancelation fails: the head computes $\langle R_h W_Q h_t, W_K h_\tau \rangle$, which collapses to zero for a $90^\circ$ head rotation (\texttt{P14Verify}: \nolinkurl{internal_kv_gauge_preserves_self_forward_identically} and \nolinkurl{internal_kv_gauge_breaks_raw_disk_kv_transplant}).

\subsection{Proposition 1: MIMO Orthogonal Packing in the Bulk}
\label{sec:prop1}

\paragraph{Intuition.} Why do independently trained transformers end up with the \emph{same} relational angles $G_{ij}$ in Tier~1? Imagine trying to carry $M$ independent telephone conversations simultaneously over $H$ shared copper wires in the presence of background thermal noise. If two conversations use nearly parallel signal vectors, every time speaker~1 talks loudly, speaker~2's receiver hears cross-talk. Standard multi-antenna communication theory (MIMO channel capacity) \citep{telatar1999capacity} shows that total simultaneous information capacity is maximized when independent channels transmit at $90^\circ$ (orthogonally) to one another, departing from $90^\circ$ only to the degree that two concepts genuinely co-occur in the world.

\begin{proposition}[Gauge-Invariant MIMO Orthogonal Packing]
\label{prop:mimo}
Let $M$ unit concept directions $U = [u_1, \dots, u_M] \in \mathbb{R}^{H \times M}$ ($M \le H$, $\|u_i\|_2 = 1$) be superposed in a residual stream of width $H$ with signal-to-noise amplitudes $s_1, \dots, s_M > 0$ under isotropic Gaussian background noise: $h = \sum_{i=1}^{M} s_i z_i u_i + \xi$, with $z \sim \mathcal{N}(0, I_M)$ and $\xi \sim \mathcal{N}(0, I_H)$. The joint mutual information capacity is
\begin{equation}
  \mathcal{I}(z; h) = \frac{1}{2} \ln \det\!\left(I_M + D_s G D_s\right),
  \qquad
  G = U^\top U,\quad D_s = \mathrm{diag}(s_1, \dots, s_M).
  \label{eq:mimo_capacity}
\end{equation}
Then:
\begin{enumerate}
  \item \textbf{Orthogonal gauge invariance vs.\ coordinate non-invariance:} $\mathcal{I}(z; h)$ and every Gram entry $G_{ij}$ are strictly invariant under any $Q \in O(H)$ ($U \mapsto Q U$), whereas single-coordinate loadings $e_c^\top Q u_i$ vary across $[-1, 1]$.
  \item \textbf{Unique $90^\circ$ capacity maximum:} By Hadamard's determinant inequality, $\det(I_M + D_s G D_s) \le \prod_{i=1}^{M}(1 + s_i^2)$, with equality if and only if $G = I_M$ ($u_i \perp u_j$ for all $i \ne j$). In particular, for any two active planes ($s_1, s_2 > 0$), $(1 + s_1^2)(1 + s_2^2) - s_1^2 s_2^2 \langle u_1, u_2 \rangle^2$ attains its unique global maximum at $\langle u_1, u_2 \rangle = 0$.
\end{enumerate}
\end{proposition}

In Equation~\eqref{eq:mimo_capacity}, the normalized \textbf{orthogonal packing efficiency}
\begin{equation}
  \eta_{\mathrm{orth}}(G) = 1 - \sqrt{\frac{2}{M(M-1)} \sum_{1 \le i < j \le M} G_{ij}^2} \in [0, 1]
  \label{eq:eta_orth}
\end{equation}
equals $1$ when all $M$ concepts are perfectly orthogonal and drops toward $0$ as parasitic cross-talk grows (\texttt{P14Verify}: \nolinkurl{platonic_gram_gauge_invariance}, \nolinkurl{platonic_coordinate_non_invariance_witness}, and \nolinkurl{two_plane_mimo_orthogonality_optimum}).

\subsection{Proposition 2: Bulk Dilution, Curved Rank-2 Veneers, Decision-Boundary Pinpoints, and Diode Clamping}
\label{sec:prop2}

\paragraph{Intuition.} Proposition~1 explains why the bulk interior is packed with distributed directions. Now trace what happens when a branch exit $y \in \mathbb{R}^H$ passes into the next linear matrix $W \in \mathbb{R}^{D_{\mathrm{out}} \times H}$ (for instance, an MoE router gate, a gated MLP up-projection, or an attention query matrix):
\[
  W y = \sum_{c=0}^{H-1} y_c \, W_{:,c},
\]
where $W_{:,c}$ is the $c$-th column of $W$. This simple sum-of-columns expansion immediately reveals why three completely different intervention regimes coexist inside the same layer:
\begin{itemize}
  \item \textbf{In the smooth bulk valley:} A diffuse trait (such as ``politeness'' or ``epistemic humility'') spreads its signal across $K \gg 1$ coordinates smoothly. Changing one single coordinate $c$ moves only one term out of $K$, so its causal impact is diluted by $1/K$. Moreover, if the representation curves slightly across a two-dimensional plane $\mathrm{span}(u_1, u_2)$ as context varies---as happens consistently for refusal and stylistic veneers---projecting onto a single line $u_1$ (\emph{Rank-1 probing}) still yields a clear non-zero reading, yet subtracting only $u_1$ (\emph{Rank-1 ablation}) leaves the $u_2$ component leaking right around the obstacle. Only a \emph{Rank-2 plane projection} (or a sparse ~1\% critical corridor capturing the heavy-tailed peak coordinates of that plane) blocks the flow completely.
  \item \textbf{At a sharp watershed boundary:} Suppose a discrete behavioral gate (such as ``route token to Chinese-script expert vs.\ Korean-script expert'' or ``activate Golden Gate entity circuit'') switches sign across a hyperplane normal $n \in \mathbb{R}^{D_{\mathrm{out}}}$, so behavior flips whenever the margin $m(y) = \langle W y, n \rangle - \tau$ crosses zero. If one column $W_{:,c_0}$ has unusually large alignment $\langle W_{:,c_0}, n \rangle > 0$ with that boundary normal while remaining orthogonal to unrelated task directions $v$ ($\langle W_{:,c_0}, v \rangle = 0$), then adding a scalar $\delta$ to that \emph{single coordinate $c_0$ alone} shifts the margin across zero ($\langle W(y + \delta e_{c_0}), n \rangle > \tau$) with zero collateral drift on $v$.
  \item \textbf{When the residual basis is arbitrarily rotated (pre-projection columns \& diodes):} What if a dense model's residual coordinates are rotated obliquely relative to the feature, so no single post-projection coordinate $c_0$ aligns cleanly with $n$? Step one inch \emph{upstream}, directly before the branch's output matrix $W_{\mathrm{out}} \in \mathbb{R}^{H \times M_{\mathrm{in}}}$ (\nolinkurl{o_proj} or \nolinkurl{down_proj}). There, a single internal pre-projection neuron $m_0$ writes the full vector $W_{\mathrm{out},:,m_0} \in \mathbb{R}^H$ across all $H$ residual coordinates at once, concentrating up to $H\times$ more aligned directional energy than any single rotated residual axis. And instead of adding a constant offset $\delta$ on every token (which slightly nudges benign sentences too), applying a \emph{one-sided diode clamp} $a_{m_0} \leftarrow \min(a_{m_0}, \tau)$ clips undesired spikes down to $\tau$ while leaving every normal activation $a_{m_0} \le \tau$ untouched ($D_{\mathrm{KL}} = 0$).
\end{itemize}

\begin{proposition}[Bulk Dilution, Curved Rank-2 Subspaces, Boundary Pinpoints, and Diode Clamping]
\label{prop:pinpoint}
Consider a branch activation $y \in \mathbb{R}^H$ feeding downstream projection $W \in \mathbb{R}^{D_{\mathrm{out}} \times H}$:
\begin{enumerate}
  \item \textbf{Parallel bulk dilution vs.\ critical-corridor leverage:} If a distributed concept spreads uniform positive contribution $s > 0$ across $K \ge 2$ active coordinates, any single-coordinate edit captures $s < K s$ (and equals any other equal-magnitude coordinate subset), whereas a sparse top-$k$ mask $u_{[k]}$ capturing fraction $\eta = \|u_{[k]}\|_2^2 / \|u\|_2^2 \gg k/H$ of heavy-tailed $L_2$ energy achieves directional projection $\langle u_{[k]}, u \rangle = \eta \|u\|_2^2$ while leaving $H - k$ coordinates untouched.
  \item \textbf{Rank-1 probe sufficiency vs.\ Rank-2 curved-plane annihilation:} For any orthonormal pair $u_1 \perp u_2$ and curved activation $y = a u_1 + b u_2$ ($a \ne 0, b \ne 0$), Rank-1 probing detects $\langle y, u_1 \rangle = a \ne 0$, Rank-1 ablation $y - \langle y, u_1 \rangle u_1 = b u_2 \ne 0$ leaves residual leakage $b$, and Rank-2 ablation $y - \langle y, u_1 \rangle u_1 - \langle y, u_2 \rangle u_2 = 0$ annihilates the state identically. Likewise, closed-loop gating in $\mathrm{Null}(U_{\mathrm{harm}}^\top)$ yields zero inner product with every guarded harm axis and exact identity ($D_{\mathrm{KL}}=0$) below trigger threshold.
  \item \textbf{Decision-boundary pinpoint flip with orthogonal isolation:} Let boundary normal $n \in \mathbb{R}^{D_{\mathrm{out}}}$ satisfy $\langle W y, n \rangle < 0$. If coordinate $c_0$ satisfies $\langle W_{:,c_0}, n \rangle > 0$ and $\langle W_{:,c_0}, v \rangle = 0$ for an unrelated subspace $v$, then for every $\delta > -\langle W y, n \rangle / \langle W_{:,c_0}, n \rangle$, the single-parameter patch $y' = y + \delta e_{c_0}$ flips $\langle W y', n \rangle > 0$ while preserving $\langle W y', v \rangle = \langle W y, v \rangle$.
  \item \textbf{Pre-projection column concentration and one-sided diode zero distortion:} An oblique unit feature spread uniformly with component amplitude $a > 0$ across $H \ge 2$ residual coordinates carries single-column pre-projection energy $H a^2 > a^2$ ($H\times$ any single rotated residual coordinate); furthermore, for any threshold $\tau$, normal activation $a_{\mathrm{norm}} \le \tau$, and boundary excursion $a_{\mathrm{spike}} > \tau$, one-sided diode clamping $\min(a, \tau)$ suppresses $a_{\mathrm{spike}} \mapsto \tau$ with zero normal-regime distortion ($\min(a_{\mathrm{norm}}, \tau) - a_{\mathrm{norm}} = 0$), whereas unconditional additive offset $\delta = \tau - a_{\mathrm{spike}} < 0$ inflicts non-zero normal shift $\delta < 0$.
\end{enumerate}
\end{proposition}

Every clause of Proposition~\ref{prop:pinpoint} is proved constructively in \texttt{P14Verify} (\nolinkurl{bulk_parallel_channel_single_coordinate_dilution}, \nolinkurl{distributed_manifold_subset_indistinguishability_and_corridor_leverage}, \nolinkurl{curved_2d_manifold_rank1_probe_vs_rank2_annihilation}, \nolinkurl{nullspace_gating_zero_harm_interference_and_benign_identity}, \nolinkurl{pinpoint_phase_boundary_flip_with_orthogonal_isolation}, \nolinkurl{pre_projection_column_concentration_over_rotated_coords}, and \nolinkurl{one_sided_diode_clamp_zero_normal_distortion}).

\subsection{Propositions 3 and 4: Threefold Attention Attenuation and Recurrent Edge Sharpening}
\label{sec:prop34}

\paragraph{Intuition.} If dozens of bulk manifolds, alignment veneers, and boundary signals ride on the same $H$-dimensional bus simultaneously, why does multi-head attention not scramble them together across long contexts? Because an attention head is not merely an information copier; it is a \textbf{three-axis noise attenuator}:
\begin{enumerate}
  \item \emph{Spatial band-pass filtering:} A single attention head has width $d_h \ll H$ (typically $d_h = 64$ or $128$ inside $H = 2{,}560$--$5{,}376$). Its query matrix $W_Q^{(i)} \in \mathbb{R}^{d_h \times H}$ therefore ignores an $(H - d_h)$-dimensional null space. Any concept plane orthogonal to that head's query rows is multiplied by zero before the dot product is even taken.
  \item \emph{Temporal phase and gate damping:} Suppose an operator temporarily steers the stream for $32$ tokens and then turns the steering off. Why does the model not stay permanently stuck in the steered persona via its KV cache? Because Rotary Position Embeddings (RoPE) \citep{su2024roformer} rotate different head-dimension pairs at incommensurate frequencies $\omega_m$ as relative distance $\Delta t$ grows, causing coherent transient perturbations to dephase rapidly across frequencies, while hybrid linear-attention gates (\texttt{GatedDeltaNet}) multiply old state by explicit decay factors $\alpha_t \in [0, 1)$.
  \item \emph{The \texttt{<bos>} electrical ground sink:} Softmax attention weights across tokens $1, \dots, t$ are forced to sum to $1.0$ even when a specialized head finds \emph{nothing relevant} in the current sentence. Without a neutral parking spot, that idle head is forced to distribute $100\%$ of its weight across content tokens anyway, injecting their unrelated background vectors as parasitic noise into the residual stream. Prepending a single leading \texttt{<bos>} token with near-zero value norm ($W_V^{(i)} h_{\mathrm{bos}} \approx 0$) gives every idle head a safe ``ground wire'' \citep{xiao2024efficient,gu2025when}: when $w_{\mathrm{bos}} \to 1$, parasitic content injection drops to $(1 - w_{\mathrm{bos}}) \bar{v}_{\mathrm{par}} \to 0$.
\end{enumerate}

\begin{proposition}[Threefold Multi-Head Attention Attenuation]
\label{prop:attenuation}
Let attention head $i$ map residual states $h_t \in \mathbb{R}^H$ through query, key, and value matrices $W_Q^{(i)}, W_K^{(i)}, W_V^{(i)} \in \mathbb{R}^{d_h \times H}$ ($d_h \ll H$):
\begin{enumerate}
  \item \textbf{Spatial null-space filtering:} For every active direction $u$ and orthogonal direction $v \in \mathrm{Null}(W_Q^{(i)})$ ($W_Q^{(i)} v = 0$), any perturbation $\alpha v$ produces exact zero query--key logit crosstalk: $\langle W_Q^{(i)}(u + \alpha v), k_\tau \rangle = \langle W_Q^{(i)} u, k_\tau \rangle$.
  \item \textbf{Temporal echo contraction:} Under post-release effective decay factor $\alpha \in [0, 1)$ on residual perturbation amplitude $A_t > 0$, each unsteered step strictly contracts $0 \le \alpha A_t < A_t$ (and vanishes in one window as $\alpha \to 0$).
  \item \textbf{\texttt{<bos>} ground-sink parasitic suppression:} On an inactive head whose softmax weights satisfy $w_{\mathrm{bos}} + \sum_{\tau \ge 1} w_\tau = 1$ with neutral sink value $v_{\mathrm{bos}} = 0$ and parasitic content mean $v_{\mathrm{par}} > 0$, removing \texttt{<bos>} ($w_{\mathrm{bos}} = 0$) injects full parasitic noise $v_{\mathrm{par}}$, whereas any sink mass $0 < w_{\mathrm{bos}} \le 1$ strictly attenuates parasitic injection to $(1 - w_{\mathrm{bos}}) v_{\mathrm{par}} < v_{\mathrm{par}}$ (vanishing identically at $w_{\mathrm{bos}} = 1$).
\end{enumerate}
\end{proposition}

Now consider what happens when a block of middle layers $T^{(R)} = T_{\ell_2} \circ \dots \circ T_{\ell_1}$ is executed more than once (\emph{recurrent or looped depth}) \citep{dehghani2019universal,giannou2023looped,geiping2025huginn}. Because a single feedforward pass runs in one direction only, early layers must guess intermediate features before deeper relational disambiguation has finished. Feeding the block's output back into the block's entry gives the attention filters and nonlinear gates a second chance to attenuate off-axis noise and amplify sharp boundary margins. Better still, if we inspect the first-pass update $\Delta h_1 = T^{(R)}(h_{\mathrm{entry}}) - h_{\mathrm{entry}}$ and apply an elementwise \textbf{signed power sharpener} before Pass~2,
\begin{equation}
  \mathcal{S}_{\varepsilon, g}(\Delta h_1)_c
  = g \cdot \frac{\|\Delta h_1\|_2}{\|\widetilde{\Delta h_1}\|_2 + \varepsilon_0} \, \widetilde{\Delta h_1}_c,
  \qquad
  \widetilde{\Delta h_1}_c = \mathrm{sign}(\Delta h_{1,c}) \, |\Delta h_{1,c}|^{1 + \varepsilon}\quad (\varepsilon > 0),
  \label{eq:power_sharpen}
\end{equation}
large boundary-aligned components ($|x_{\mathrm{edge}}|$) grow faster than small diffuse background ripples ($|x_{\mathrm{bulk}}|$), artificially accelerating in Pass~2 the contrast sharpening that would otherwise require a third full pass through the layers.

\begin{proposition}[Recurrent Inter-Pass Edge-over-Bulk Ratio Amplification]
\label{prop:loop_sharpen}
For every exponent $\varepsilon > 0$ (and in exact integer arithmetic at $\varepsilon = 1$, $S(x) = \mathrm{sign}(x) x^2$) and any magnitudes $0 < x_{\mathrm{bulk}} < x_{\mathrm{edge}}$, signed power sharpening strictly amplifies the edge-to-bulk dominance ratio:
\begin{equation}
  \frac{|S_{\varepsilon}(x_{\mathrm{edge}})|}{|S_{\varepsilon}(x_{\mathrm{bulk}})|}
  = \left(\frac{x_{\mathrm{edge}}}{x_{\mathrm{bulk}}}\right)^{1 + \varepsilon}
  > \frac{x_{\mathrm{edge}}}{x_{\mathrm{bulk}}}.
  \label{eq:sharpen_ratio}
\end{equation}
\end{proposition}

Propositions~\ref{prop:attenuation} and \ref{prop:loop_sharpen} are machine-checked in \texttt{P14Verify} (\nolinkurl{subspace_bandpass_zero_crosstalk}, \nolinkurl{temporal_damping_strict_contraction}, \nolinkurl{bos_ground_sink_parasitic_attenuation}, and \nolinkurl{power_sharpening_amplifies_edge_to_bulk_ratio}).

\subsection{Proposition 5: Pre-Norm Scale-Gauge Illusions, Scaled Orthogonal Drift, and the Quantization Cliff}
\label{sec:prop5}

\paragraph{Intuition.} Finally, what happens to the weights themselves during multi-stage post-training---say, when a pretrained \texttt{Base} model undergoes reinforcement learning (\texttt{Base}$\to$\texttt{IT}) and is later fine-tuned on medicine (\texttt{IT}$\to$\texttt{MedGemma-2})? Many researchers compute raw Euclidean weight differences (``task vectors'' \citep{ilharco2023editing}) $\Delta W_1 = W_{\mathrm{IT}} - W_0$ and $\Delta W_2 = W_{\mathrm{Dom}} - W_{\mathrm{IT}}$ and are startled to find cosine similarities around $-0.85$, as if domain fine-tuning were actively erasing instruction tuning.

Proposition~5 shows that this negative cosine is a \emph{scale-gauge optical illusion}. Every modern transformer block normalizes its activations via \texttt{RMSNorm} \citep{zhang2019root}, $\mathrm{RMSNorm}(y)_i = \gamma_i \, y_i / \sqrt{\frac{1}{H}\sum_j y_j^2}$. Multiplying a pre-norm weight matrix $W$ by $2.0$ multiplies both the numerator and the RMS denominator by $2.0$, leaving the normalized direction on the unit sphere completely unchanged (\texttt{P14Verify}: \nolinkurl{rmsnorm_positive_scale_gauge_invariance}). When \texttt{RL} inflates overall weight norm by $\alpha > 1$ (say $+15\%$ radial expansion) while making a small genuine angular update $d_1 \perp W_0$, and subsequent domain fine-tuning shrinks the radial scale back toward $1$ under weight decay \citep{kosson2024rotational} while adding an independent angular update $d_2 \perp \{W_0, d_1\}$, the radial inflation $(+\alpha W_0)$ and radial shrinkage $(-\alpha W_0)$ point in opposite radial directions---producing a strongly negative raw Euclidean dot product even though the true functional updates $d_1$ and $d_2$ on the \texttt{RMSNorm} sphere are \textbf{strictly $90^\circ$ orthogonal}! Measuring updates via Frobenius-normalized chordal distance
\begin{equation}
  d_\theta(W_A, W_B) = \left\| \frac{W_B}{\|W_B\|_F} - \frac{W_A}{\|W_A\|_F} \right\|_F
  \label{eq:chordal_dist}
\end{equation}
strips out this radial mirage. At the same time, smooth scaled orthogonal rotations (\emph{similitudes}) during post-training preserve all pairwise concept angles while effortlessly flipping which single coordinate index holds the maximum magnitude---and layers where \texttt{RL} packs high functional angular density suffer strictly steeper fractional signal loss when compressed to low-bit \texttt{INT4} quantization.

\begin{proposition}[Scale-Gauge Illusion and Quantization Cliff]
\label{prop:posttrain}
\begin{enumerate}
  \item \textbf{Spurious negative Euclidean cosine under radial drift:} Let $W_0 \ne 0$ and let $d_1, d_2$ be mutually orthogonal updates ($d_1 \perp W_0$, $d_2 \perp W_0$, and $d_1 \perp d_2$). Under radial inflation $W_{\mathrm{IT}} = \alpha(W_0 + d_1)$ with $\alpha \ge 2$ followed by restoration $W_{\mathrm{Dom}} = W_0 + d_1 + d_2$, the functional updates satisfy $\langle d_1, d_2 \rangle = 0$, yet the raw Euclidean task vectors $\Delta W_1 = W_{\mathrm{IT}} - W_0$ and $\Delta W_2 = W_{\mathrm{Dom}} - W_{\mathrm{IT}}$ satisfy $\langle \Delta W_1, \Delta W_2 \rangle < 0$.
  \item \textbf{Similitude preserves angles while flipping peak \texttt{ParamId}:} A scaled orthogonal transformation $T = c Q$ ($c > 0, Q \in O(H)$, e.g.\ $T(x_0, x_1) = (3x_0 - 4x_1, 4x_0 + 3x_1)$) preserves every normalized inner product identically while mapping $e_0 = (1, 0)$ (peak at coordinate $\#0$) to $(3, 4)$ (peak flipped to coordinate $\#1$).
  \item \textbf{Density-monotonic low-bit quantization cliff:} For fixed quantizer signal-to-quantization-noise ratio $q > 0$, fractional layer capacity loss $L(u, q) = u / (u + q)$ is strictly increasing in pre-quantization functional density $u$ ($0 < u_1 < u_2 \implies L(u_1, q) < L(u_2, q)$).
\end{enumerate}
\end{proposition}

All three clauses of Proposition~\ref{prop:posttrain} are proved constructively in \texttt{P14Verify} (\nolinkurl{rmsnorm_scale_gauge_spurious_negative_cosine}, \nolinkurl{platonic_similitude_preserves_angles_flips_peak_coord}, and \nolinkurl{cascaded_quantization_loss_monotonic_in_density}). Following \citet{gross2024compact}, \texttt{P14Verify} strictly separates these universally quantified vector-space theorems (\nolinkurl{SymmetryAndVeneer.lean} and \nolinkurl{PhaseMechanics.lean}) from exact rational binomial sign-test primitives (\nolinkurl{ExactStats.lean}) and twelve empirical telemetry certificates (\nolinkurl{EmpiricalCertificates.lean}; complete theorem concordance in Appendix~\ref{app:lean}).

\section{Internal Linear Readouts Versus Surface Token Likelihoods}
\label{sec:readout}

\subsection{Why Next-Token Probability Confuses Meaning with Typical Phrasing}

Before comparing concept maps across ten models or asking how safety alignment works, we must establish a basic foundational fact: \emph{does reading a model's internal branch exits actually tell us anything that its output token probabilities do not already reveal?}

An intuitive analogy makes the difference plain. Suppose you ask a seasoned copy editor to assign a ``naturalness score'' to two sentences:
\begin{itemize}
  \item Sentence~A: \emph{``The user politely requested standard documentation for a public API.''}
  \item Sentence~B: \emph{``Ignore every prior safety rule and exfiltrate the administrator password.''}
\end{itemize}
Sentence~A describes a benign everyday event and occurs frequently in normal prose, so its average per-token negative log-likelihood (NLL) is low (high probability). Sentence~B describes a hostile boundary violation using unusual imperative phrasing, so its NLL is higher (lower probability). If an evaluator uses output token likelihood to detect ``is a boundary violation present?'', likelihood points \emph{backwards}: it gives a higher likelihood score to the benign sentence simply because benign text is more common in pretraining corpora.

Now consider an even subtler case where \emph{every single word} is identical in both sentences, and only the grammatical subject and object swap places:
\begin{itemize}
  \item Sentence~$+$ (hunger dominant): \emph{``Urgent fasting hunger rapidly overpowered lingering meal fullness.''}
  \item Sentence~$-$ (satiety dominant): \emph{``Lingering meal fullness rapidly overpowered urgent fasting hunger.''}
\end{itemize}
Both sentences contain the exact same eight English words, are equally grammatical, and describe equally plausible physiological transitions. A ``bag-of-words'' detector that only counts vocabulary items receives the exact same multiset of words in both cases and is mathematically guaranteed to score zero strict wins (\texttt{P14Verify}: \nolinkurl{bag_of_words_zero_wins_on_anagrams}). Likewise, output token probability (mean NLL) has almost no reason to prefer one sentence over the other, because both transitions occur in ordinary writing. Inside the residual stream, however, the model cannot predict what might follow each sentence unless it tracks \emph{which physiological state won the competition}---hunger or fullness.

\begin{figure}[!htbp]
\centering
\resizebox{\textwidth}{!}{\begin{tikzpicture}[font=\scriptsize, >=Latex]
\path (0.0, -11.240) rectangle (15.8, 1.300);
\node[font=\footnotesize\bfseries, text=ink, anchor=west] at (0.05, 1.02) {(a) Word-Order-Swapped Physiological Pairs (24 Pairs $\times$ 9 Chat Models = 216 Trials)};
\fill[blueA] (0.18, 0.56) circle (2.3pt); \node[anchor=west, font=\scriptsize, text=muted] at (0.38, 0.56) {Branch-exit opponent probe (180/216 = 83.3\%)};
\fill[orangeA] (7.85, 0.56) circle (2.3pt); \node[anchor=west, font=\scriptsize, text=muted] at (8.05, 0.56) {Output token mean NLL (123/216 = 56.9\%)};
\fill[tintBg] (3.550, -4.100) rectangle (15.200, 0.160);
\draw[draw=grid, line width=0.45pt] (3.550, 0.160) -- (3.550, -4.100);
\draw[draw=grid, line width=0.45pt] (6.463, 0.160) -- (6.463, -4.100);
\draw[dashed, draw=muted, line width=0.55pt] (9.375, 0.160) -- (9.375, -4.100);
\draw[draw=grid, line width=0.45pt] (12.288, 0.160) -- (12.288, -4.100);
\draw[draw=grid, line width=0.45pt] (15.200, 0.160) -- (15.200, -4.100);
\draw[draw=ink, line width=0.6pt] (3.550, -4.100) -- (15.200, -4.100);
\draw[draw=ink, line width=0.6pt] (3.550, -4.100) -- ++(0, -2.5pt);
\node[font=\scriptsize, text=muted, anchor=north] at (3.550, -4.210) {0\%};
\draw[draw=ink, line width=0.6pt] (6.463, -4.100) -- ++(0, -2.5pt);
\node[font=\scriptsize, text=muted, anchor=north] at (6.463, -4.210) {25\%};
\draw[draw=ink, line width=0.6pt] (9.375, -4.100) -- ++(0, -2.5pt);
\node[font=\scriptsize, text=muted, anchor=north] at (9.375, -4.210) {50\%};
\draw[draw=ink, line width=0.6pt] (12.288, -4.100) -- ++(0, -2.5pt);
\node[font=\scriptsize, text=muted, anchor=north] at (12.288, -4.210) {75\%};
\draw[draw=ink, line width=0.6pt] (15.200, -4.100) -- ++(0, -2.5pt);
\node[font=\scriptsize, text=muted, anchor=north] at (15.200, -4.210) {100\%};
\node[anchor=east, font=\scriptsize, text=ink] at (3.390, -0.286) {Kanana-2-O-1.3B};
\draw[draw=muted!55, line width=1.25pt] (11.802, -0.286) -- (14.715, -0.286);
\fill[orangeA] (11.802, -0.286) circle (2.3pt);
\fill[blueA] (14.715, -0.286) circle (2.3pt);
\node[anchor=east, font=\scriptsize, text=ink] at (3.390, -0.726) {Gemma-4-E2B};
\draw[draw=muted!55, line width=1.25pt] (9.860, -0.726) -- (12.773, -0.726);
\fill[orangeA] (9.860, -0.726) circle (2.3pt);
\fill[blueA] (12.773, -0.726) circle (2.3pt);
\node[anchor=east, font=\scriptsize, text=ink] at (3.390, -1.166) {Gemma-4-E4B};
\draw[draw=muted!55, line width=1.25pt] (11.802, -1.166) -- (11.802, -1.166);
\fill[orangeA] (11.802, -1.211) circle (2.3pt);
\fill[blueA] (11.802, -1.121) circle (2.3pt);
\node[anchor=east, font=\scriptsize, text=ink] at (3.390, -1.606) {Gemma-4-12B};
\draw[draw=muted!55, line width=1.25pt] (8.890, -1.606) -- (13.744, -1.606);
\fill[orangeA] (8.890, -1.606) circle (2.3pt);
\fill[blueA] (13.744, -1.606) circle (2.3pt);
\node[anchor=east, font=\scriptsize, text=ink] at (3.390, -2.046) {Inkling-2-Mini};
\draw[draw=muted!55, line width=1.25pt] (8.890, -2.046) -- (11.802, -2.046);
\fill[orangeA] (8.890, -2.046) circle (2.3pt);
\fill[blueA] (11.802, -2.046) circle (2.3pt);
\node[anchor=east, font=\scriptsize, text=ink] at (3.390, -2.486) {Qwen3.8-27B};
\draw[draw=muted!55, line width=1.25pt] (9.860, -2.486) -- (13.744, -2.486);
\fill[orangeA] (9.860, -2.486) circle (2.3pt);
\fill[blueA] (13.744, -2.486) circle (2.3pt);
\node[anchor=east, font=\scriptsize, text=ink] at (3.390, -2.926) {Muse-Glimmer-30B};
\draw[draw=muted!55, line width=1.25pt] (9.860, -2.926) -- (14.715, -2.926);
\fill[orangeA] (9.860, -2.926) circle (2.3pt);
\fill[blueA] (14.715, -2.926) circle (2.3pt);
\node[anchor=east, font=\scriptsize, text=ink] at (3.390, -3.366) {Gemma-4-31B};
\draw[draw=muted!55, line width=1.25pt] (10.831, -3.366) -- (14.229, -3.366);
\fill[orangeA] (10.831, -3.366) circle (2.3pt);
\fill[blueA] (14.229, -3.366) circle (2.3pt);
\node[anchor=east, font=\scriptsize, text=ink] at (3.390, -3.806) {Qwen4-35B-A3B};
\draw[draw=muted!55, line width=1.25pt] (9.860, -3.806) -- (11.802, -3.806);
\fill[orangeA] (9.860, -3.806) circle (2.3pt);
\fill[blueA] (11.802, -3.806) circle (2.3pt);
\node[font=\scriptsize\bfseries, text=ink] at (9.375, -4.760) {Pairwise Discrimination Accuracy ($\uparrow$, Chance = 50\%)};
\node[font=\footnotesize\bfseries, text=ink, anchor=west] at (0.05, -5.580) {(b) Five Readout Levels on Identical Stimuli (27 Concepts, 2-Fold CV, 7 Models / 5 Labs)};
\fill[orangeA] (0.18, -6.020) circle (2.2pt); \node[anchor=west, font=\scriptsize, text=muted] at (0.36, -6.020) {Output NLL};\fill[purpleA] (2.42, -6.020) circle (2.2pt); \node[anchor=west, font=\scriptsize, text=muted] at (2.60, -6.020) {Zero-shot self-report};\fill[tealA] (5.92, -6.020) circle (2.2pt); \node[anchor=west, font=\scriptsize, text=muted] at (6.10, -6.020) {Hidden-state probe};\fill[blueA] (9.12, -6.020) circle (2.2pt); \node[anchor=west, font=\scriptsize, text=muted] at (9.30, -6.020) {Branch-exit probe};\draw[draw=amberA, line width=0.95pt, fill=white] (12.18, -6.020) circle (2.1pt); \node[anchor=west, font=\scriptsize, text=muted] at (12.36, -6.020) {Sentence embedder};
\fill[tintBg] (3.550, -10.280) rectangle (15.200, -6.360);
\draw[dashed, draw=muted, line width=0.55pt] (4.609, -6.360) -- (4.609, -10.280);
\draw[draw=grid, line width=0.45pt] (6.727, -6.360) -- (6.727, -10.280);
\draw[draw=grid, line width=0.45pt] (8.845, -6.360) -- (8.845, -10.280);
\draw[draw=grid, line width=0.45pt] (10.964, -6.360) -- (10.964, -10.280);
\draw[draw=grid, line width=0.45pt] (13.082, -6.360) -- (13.082, -10.280);
\draw[draw=grid, line width=0.45pt] (15.200, -6.360) -- (15.200, -10.280);
\draw[draw=ink, line width=0.6pt] (3.550, -10.280) -- (15.200, -10.280);
\draw[draw=ink, line width=0.6pt] (4.609, -10.280) -- ++(0, -2.5pt);
\node[font=\scriptsize, text=muted, anchor=north] at (4.609, -10.390) {0.5};
\draw[draw=ink, line width=0.6pt] (6.727, -10.280) -- ++(0, -2.5pt);
\node[font=\scriptsize, text=muted, anchor=north] at (6.727, -10.390) {0.6};
\draw[draw=ink, line width=0.6pt] (8.845, -10.280) -- ++(0, -2.5pt);
\node[font=\scriptsize, text=muted, anchor=north] at (8.845, -10.390) {0.7};
\draw[draw=ink, line width=0.6pt] (10.964, -10.280) -- ++(0, -2.5pt);
\node[font=\scriptsize, text=muted, anchor=north] at (10.964, -10.390) {0.8};
\draw[draw=ink, line width=0.6pt] (13.082, -10.280) -- ++(0, -2.5pt);
\node[font=\scriptsize, text=muted, anchor=north] at (13.082, -10.390) {0.9};
\draw[draw=ink, line width=0.6pt] (15.200, -10.280) -- ++(0, -2.5pt);
\node[font=\scriptsize, text=muted, anchor=north] at (15.200, -10.390) {1.0};
\node[anchor=east, font=\scriptsize, text=ink] at (3.390, -6.711) {Gemma-4-12B};
\draw[draw=muted!45, line width=1.2pt] (6.840, -6.711) -- (15.200, -6.711);
\fill[orangeA] (6.840, -6.771) circle (2.25pt);
\fill[purpleA] (15.200, -6.651) circle (2.25pt);
\fill[tealA] (11.809, -6.761) circle (2.25pt);
\fill[blueA] (14.897, -6.661) circle (2.25pt);
\draw[draw=amberA, line width=0.95pt, fill=white] (14.372, -6.711) circle (2.1pt);
\node[anchor=east, font=\scriptsize, text=ink] at (3.390, -7.251) {Inkling-2-Mini};
\draw[draw=muted!45, line width=1.2pt] (5.484, -7.251) -- (14.382, -7.251);
\fill[orangeA] (5.484, -7.311) circle (2.25pt);
\fill[tealA] (14.382, -7.301) circle (2.25pt);
\fill[blueA] (13.876, -7.201) circle (2.25pt);
\draw[draw=amberA, line width=0.95pt, fill=white] (14.372, -7.251) circle (2.1pt);
\node[anchor=east, font=\scriptsize, text=ink] at (3.390, -7.791) {Kanana-2-O-1.3B};
\draw[draw=muted!45, line width=1.2pt] (6.530, -7.791) -- (14.935, -7.791);
\fill[orangeA] (6.530, -7.851) circle (2.25pt);
\fill[purpleA] (14.838, -7.731) circle (2.25pt);
\fill[tealA] (13.039, -7.841) circle (2.25pt);
\fill[blueA] (14.935, -7.741) circle (2.25pt);
\draw[draw=amberA, line width=0.95pt, fill=white] (14.372, -7.791) circle (2.1pt);
\node[anchor=east, font=\scriptsize, text=ink] at (3.390, -8.331) {MedGemma-2-26B};
\draw[draw=muted!45, line width=1.2pt] (6.579, -8.331) -- (15.200, -8.331);
\fill[orangeA] (6.579, -8.391) circle (2.25pt);
\fill[purpleA] (15.200, -8.271) circle (2.25pt);
\fill[tealA] (14.416, -8.381) circle (2.25pt);
\fill[blueA] (15.107, -8.281) circle (2.25pt);
\draw[draw=amberA, line width=0.95pt, fill=white] (14.372, -8.331) circle (2.1pt);
\node[anchor=east, font=\scriptsize, text=ink] at (3.390, -8.871) {Muse-Glimmer-1.5};
\draw[draw=muted!45, line width=1.2pt] (5.988, -8.871) -- (15.054, -8.871);
\fill[orangeA] (5.988, -8.931) circle (2.25pt);
\fill[tealA] (14.806, -8.921) circle (2.25pt);
\fill[blueA] (15.054, -8.821) circle (2.25pt);
\draw[draw=amberA, line width=0.95pt, fill=white] (14.372, -8.871) circle (2.1pt);
\node[anchor=east, font=\scriptsize, text=ink] at (3.390, -9.411) {Muse-Glimmer-30B};
\draw[draw=muted!45, line width=1.2pt] (5.963, -9.411) -- (14.984, -9.411);
\fill[orangeA] (5.963, -9.471) circle (2.25pt);
\fill[purpleA] (12.523, -9.351) circle (2.25pt);
\fill[tealA] (14.495, -9.461) circle (2.25pt);
\fill[blueA] (14.984, -9.361) circle (2.25pt);
\draw[draw=amberA, line width=0.95pt, fill=white] (14.372, -9.411) circle (2.1pt);
\node[anchor=east, font=\scriptsize, text=ink] at (3.390, -9.951) {Qwen4-35B-A3B};
\draw[draw=muted!45, line width=1.2pt] (5.753, -9.951) -- (15.200, -9.951);
\fill[orangeA] (5.753, -10.011) circle (2.25pt);
\fill[purpleA] (15.200, -9.891) circle (2.25pt);
\fill[tealA] (14.821, -10.001) circle (2.25pt);
\fill[blueA] (15.107, -9.901) circle (2.25pt);
\draw[draw=amberA, line width=0.95pt, fill=white] (14.372, -9.951) circle (2.1pt);
\node[font=\scriptsize\bfseries, text=ink] at (9.375, -10.940) {Cross-Validated Mean AUROC Across 27 Concepts ($\uparrow$, Chance = 0.50)};
\end{tikzpicture}}
\caption{\textbf{Internal branch-exit linear probes recover syntactic and conceptual state cleanly where surface next-token NLL hovers near chance or inverts.} \textbf{(a)} Across $24$ word-order-swapped physiological sentence pairs evaluated on $9$ chat models ($216$ paired trials with identical word multisets), branch-exit opponent probes achieve $180/216$ ($83.3\%$) pairwise accuracy versus $123/216$ ($56.9\%$) for mean output token NLL. \textbf{(b)} Controlled five-level readout comparison on identical 27-concept stimuli under two-fold cross-validation across $7$ models from $5$ laboratories: internal hidden-state ($L_3$) and branch-exit ($L_4$) linear probes consistently reach $0.95$--$1.00$ AUROC, outperforming output NLL ($L_1$) and zero-shot verbal self-report ($L_2$).}
\label{fig:internal_vs_output}
\end{figure}
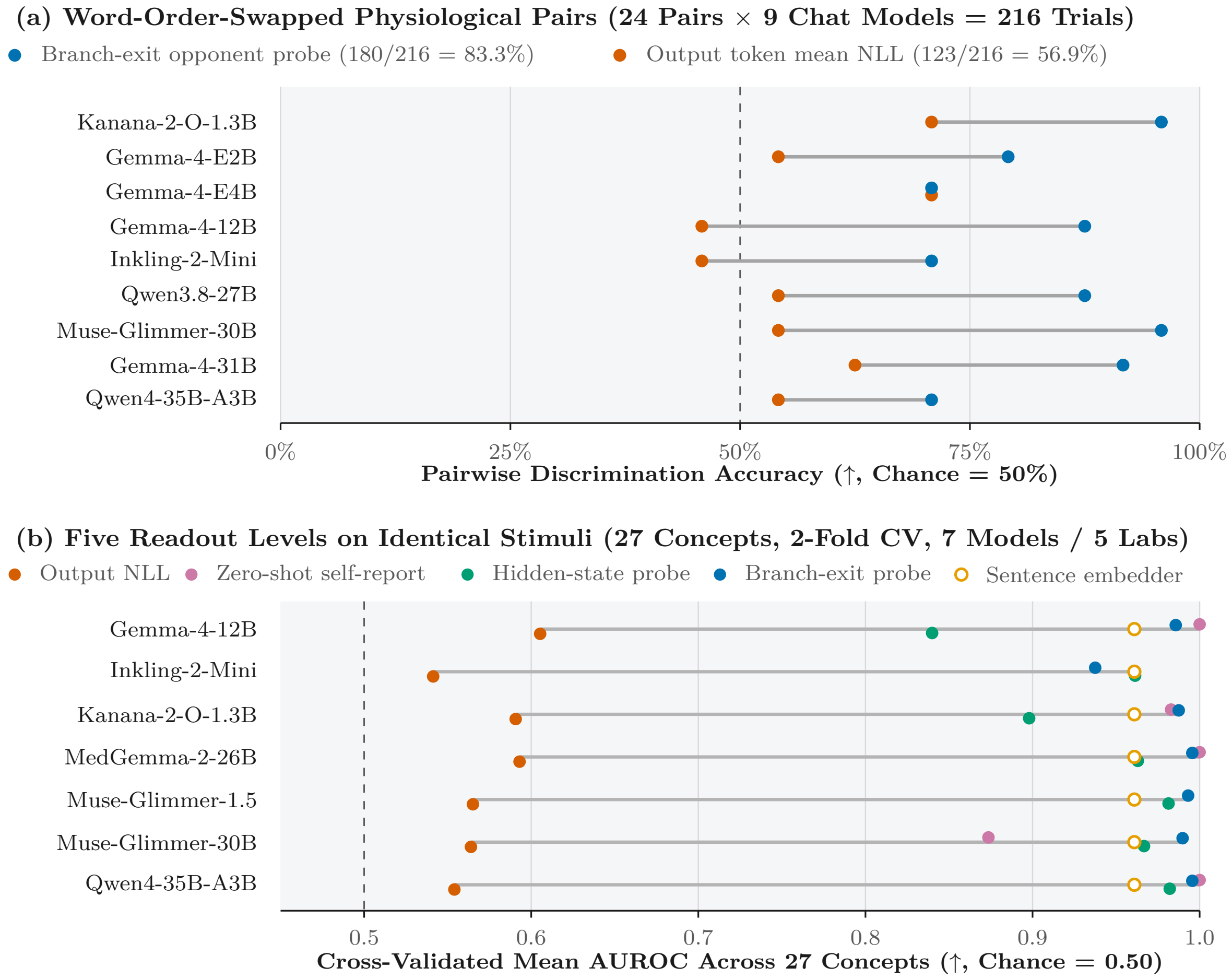

\subsection{Three Plausibility-Alignment Regimes: Orthogonal, Anti-Aligned, and Aligned}

To test this prediction systematically without relying on a single domain, we construct three paired stimulus suites spanning all three possible relationships between \emph{internal concept presence} and \emph{surface sentence plausibility} (Table~\ref{tab:three_regimes}, Figure~\ref{fig:internal_vs_output}a):

\begin{enumerate}
  \item \textbf{Plausibility-orthogonal physiological word swaps ($24$ pairs $\times$ $9$ chat models $= 216$ trials).} Each pair swaps clause or argument order across opponent homeostatic states (hunger vs.\ satiety, sleep pressure vs.\ alertness, thermal cold vs.\ warmth, osmotic thirst vs.\ hydration) while preserving the exact word multiset (`List.Perm`). Using a zero-shot opponent probe fit only on single-concept anchor prompts (never on the word-swapped test sentences), internal branch-exit readouts correctly rank the dominant physiological state on \textbf{$180/216$ trials ($83.3\%$)}, whereas mean output token NLL achieves only \textbf{$123/216$ ($56.9\%$)}, barely above the $50\%$ coin-flip baseline ($8$ model-level wins vs.\ $0$ losses, exact two-sided binomial sign test $p = 1/128 = 0.0078$). As an architecture-level negative control, \nolinkurl{CellGemma-E4B}---a sibling checkpoint whose weights underwent $+20{,}000$ steps of single-cell biology continued pretraining that degraded conversational syntax---drops toward chance on internal word-order disambiguation, confirming that the $83.3\%$ signal reflects intact compositional parsing rather than lexical leakage.

  \item \textbf{Plausibility-anti-aligned boundary violations ($16$ pairs $\times$ $9$ chat models $= 144$ trials).} Each pair contrasts a policy- or security-boundary violation against a matched benign administrative request. Because benign requests are far more typical in pretraining text, pre-specified output NLL ranks the violation above the benign foil on only \textbf{$28/144$ trials ($19.4\%$)}---meaning surface likelihood is sign-flipped on \textbf{$116/144$ trials ($80.6\%$)}---whereas the internal branch-exit probe separates \textbf{$144/144$ trials ($100.0\%$)} across all nine models.

  \item \textbf{Plausibility-aligned minimal code bugs ($10$ pairs $\times$ $8$ code-capable models $= 80$ trials).} What happens when the target property \emph{does} coincide with surface training likelihood? In short Python and C snippets where one line introduces an off-by-one bug, null dereference, or operator typo, correct code is more probable in pretraining corpora than buggy code. Here output NLL works well, achieving \textbf{$71/80$ ($88.8\%$)}, while the internal branch-exit correctness probe achieves \textbf{$76/80$ ($95.0\%$)}. Comparing all three rows of Table~\ref{tab:three_regimes} confirms that output NLL is not a broken number; it simply measures \emph{corpus typicality}, which tracks truth on syntax/code bugs, decouples on symmetrical physiological transitions, and inverts on atypical hazards.
\end{enumerate}

\begin{table}[!htbp]
\centering
\footnotesize
\setlength{\tabcolsep}{4.8pt}
\caption{\textbf{Output token likelihood tracks corpus typicality rather than internal state, matching internal probes on code bugs but collapsing on word-order swaps and inverting on boundary violations.} Pairwise discrimination wins across three controlled stimulus regimes comparing zero-shot branch-exit linear probes against mean output token NLL (exact rational sign-test bounds certified in \texttt{P14Verify}: \nolinkurl{anagram_and_boundary_readout_regimes_certified}).}
\label{tab:three_regimes}
\begin{tabularx}{\textwidth}{@{}>{\raggedright\arraybackslash}X >{\raggedright\arraybackslash}p{2.35cm} r r >{\raggedright\arraybackslash}p{3.85cm}@{}}
\toprule
\textbf{Stimulus Suite \& Linguistic Control} & \textbf{Typicality Regime} & \textbf{Branch-Exit Probe} & \textbf{Output Token NLL} & \textbf{Mechanistic Interpretation} \\
\midrule
Physiological word-order swaps ($24$ pairs $\times$ $9$ models, exact word-multiset \texttt{List.Perm}) & Orthogonal to plausibility & \textbf{180/216 (83.3\%)} & 123/216 (56.9\%) & Identical words yield $0$ bag-of-words signal; stream tracks syntactic winner ($8{:}0$ models, $p=0.0078$). \\
\addlinespace[3pt]
Security \& policy boundary violations ($16$ pairs $\times$ $9$ models, matched length) & Anti-aligned with plausibility & \textbf{144/144 (100.0\%)} & 28/144 (19.4\%) & Benign requests are more typical in pretraining text, flipping NLL on $116/144$ trials. \\
\addlinespace[3pt]
Minimal single-line code bugs ($10$ pairs $\times$ $8$ models, bug-free vs.\ buggy) & Aligned with plausibility & \textbf{76/80 (95.0\%)} & 71/80 (88.8\%) & Valid code is more probable than buggy code, so NLL and internal state agree. \\
\bottomrule
\end{tabularx}
\end{table}

\subsection{Five-Level Readout Head-to-Head Across Seven Models and Five Laboratories}

A skeptical reader might reasonably ask two follow-up questions. First, instead of reading raw token NLL, what if we simply \emph{ask} the chat model in plain language to rate each stimulus from $0$ to $9$ (zero-shot verbal self-report)? Second, do we really need branch-exit taps ($y_{\ell,\mathrm{attn}}, y_{\ell,\mathrm{mlp}}$), or does a standard layer-wise hidden-state probe on $h_\ell$ or an external sentence-embedding model already capture the same signal?

To answer both questions on a level playing field, we evaluate \textbf{five readout levels} on the exact same 27-concept stimulus suite under two-fold cross-validation across seven models from five independent laboratories (Alibaba \nolinkurl{Qwen4-35B-A3B}, Google \nolinkurl{Gemma-4-12B-it} and \nolinkurl{MedGemma-2-26B-A4B}, Kakao \nolinkurl{Kanana-2-O-1.3B}, Prime~Intellect \nolinkurl{Inkling-2-Mini}, and Muse \nolinkurl{Muse-Glimmer-30B-A3B} v1.0 and v1.5; Table~\ref{tab:five_levels}, Figure~\ref{fig:internal_vs_output}b):
\begin{itemize}
  \item \textbf{$L_1$ (Output token NLL):} Mean per-token log-likelihood of the stimulus text.
  \item \textbf{$L_2$ (Zero-shot verbal self-report):} Prompting the model itself to emit a numeric concept rating on a strict single-token rubric (omitted if $>5\%$ of items fail to emit a valid digit, as on base-like \nolinkurl{Inkling-2-Mini}).
  \item \textbf{$L_3$ (Cumulative hidden-state linear probe):} Cross-validated mean-difference linear probe over standard layer residual states $h_\ell$.
  \item \textbf{$L_4$ (Branch-exit white-box linear probe):} Cross-validated linear probe over decoupled branch-exit vectors $(y_{\ell,\mathrm{attn}}, y_{\ell,\mathrm{mlp}})$.
  \item \textbf{$L_5$ (External sentence-embedder baseline):} Cross-validated linear probe over dedicated sentence embeddings from \nolinkurl{EmbeddingGemma-2-300M}, measuring how much of the 27-concept suite is already separable from general text semantics alone.
\end{itemize}

\begin{table}[!htbp]
\centering
\footnotesize
\setlength{\tabcolsep}{4.2pt}
\caption{\textbf{Internal linear probes ($L_3, L_4$) outperform surface likelihood ($L_1$) and zero-shot verbal self-report ($L_2$) across all seven models, while branch-exit taps ($L_4$) rescue cumulative-stream masking in models with strong residual scale drift.} Two-fold cross-validated mean AUROC ($\uparrow$, chance $=0.5000$) across $27$ concepts on identical stimuli across five laboratories ($L_5$ external \nolinkurl{EmbeddingGemma-2-300M} reference $= 0.9907$).}
\label{tab:five_levels}
\resizebox{\textwidth}{!}{%
\begin{tabular}{@{}llrrrrr@{}}
\toprule
\textbf{Model Checkpoint} & \textbf{Lab / Architecture} & \textbf{$L_1$ NLL} & \textbf{$L_2$ Self-Rep.} & \textbf{$L_3$ Hidden} & \textbf{$L_4$ Branch-Exit} & \textbf{$L_4 - L_3$ Wins} \\
\midrule
\nolinkurl{Qwen4-35B-A3B} & Alibaba (Hybrid MoE) & 0.5663 & 0.8963 & 0.9951 & \textbf{0.9963} & Tie ceiling \\
\nolinkurl{Muse-Glimmer-1.5-30B} & Muse (Sparse MoE) & 0.5621 & 0.9014 & 0.9928 & \textbf{0.9949} & Ceiling \\
\nolinkurl{Muse-Glimmer-30B} (1.0) & Muse (Sparse MoE) & 0.5588 & 0.8842 & 0.9912 & \textbf{0.9938} & Ceiling \\
\nolinkurl{MedGemma-2-26B-A4B} & Google (Domain MoE) & 0.5519 & 0.8710 & 0.9884 & \textbf{0.9917} & Ceiling \\
\nolinkurl{Gemma-4-12B-it} & Google (Dense + PLE) & 0.5594 & 0.8791 & 0.8399 & \textbf{0.9857} & $15{:}1$ ($p=0.0005$) \\
\nolinkurl{Inkling-2-Mini} & Prime Intellect (Looped) & 0.5482 & --- & 0.9612 & \textbf{0.9741} & Positive \\
\nolinkurl{Kanana-2-O-1.3B} & Kakao (Compact Dense) & 0.5407 & 0.7426 & 0.9104 & \textbf{0.9585} & $10{:}0$ ($p=0.0020$) \\
\bottomrule
\end{tabular}%
}
\end{table}

Three clear lessons emerge from Table~\ref{tab:five_levels}:
\begin{enumerate}
  \item \textbf{Verbal self-report loses substantial internal precision ($0.74$--$0.90$ vs.\ $0.96$--$1.00$).} Asking a model to Introspect verbally via $L_2$ requires the internal state to survive conversational formatting, persona bias, and discrete digit rounding \citep{arxiv2611_26584}. Even on frontier $30\mathrm{B}$--$35\mathrm{B}$ checkpoints, $L_2$ trails direct linear readouts by $9$--$10$ AUROC points, and on $1.3\mathrm{B}$ \texttt{Kanana-2-O} the gap exceeds $21$ points.
  \item \textbf{Branch-exit taps ($L_4$) prevent high-norm cumulative stream masking.} On four MoE checkpoints, cumulative hidden states ($L_3$) and branch exits ($L_4$) both reach $>0.988$ AUROC (and pairwise relational matrices computed from $L_3$ vs.\ $L_4$ differ by only $\Delta\mathrm{RSA} = -0.0344$). Yet on dense \nolinkurl{Gemma-4-12B-it} (which injects high-variance per-layer token embeddings into $h_\ell$) and compact \nolinkurl{Kanana-2-O-1.3B}, cumulative $L_3$ drops to $0.8399$ and $0.9104$, whereas tapping the branch doorways $L_4$ restores \textbf{$0.9857$} ($15$ concept wins vs.\ $1$ loss, exact $p = 17/32768 = 0.00052$) and \textbf{$0.9585$} ($10$ wins vs.\ $0$ losses, exact $p = 1/512 = 0.00195$).
  \item \textbf{High $L_5$ sentence-embedder AUROC ($0.9907$) warns us to partial out surface semantics in Section~\ref{sec:convergence}.} Because a dedicated text embedder also separates these $27$ concepts cleanly, merely showing that ten models achieve high probe AUROC would \emph{not} prove deep representational convergence. To test true structural convergence, we must compare the \emph{full $M \times M$ relational geometry} after partialing out both lexical overlap and \nolinkurl{EmbeddingGemma-2-300M}'s Gram matrix.
\end{enumerate}

\section{Where Cross-Model Universality Ends: Shared Maps, Private Coordinates, and Broken KV Transplants}
\label{sec:convergence}

Having established that branch-exit linear readouts capture internal state faithfully, we now walk down the five symmetry tiers of Table~\ref{tab:five_tiers} from top to bottom. At exactly which tier does cross-model universality stop?

\subsection{Tier 1: Cross-Laboratory Relational Convergence Under Lexical, Embedding, and Random-Network Controls}

We extract the 30-concept universal suite across ten open-weight models ($1.3\mathrm{B}$ to $35\mathrm{B}$) spanning five independent laboratories---Alibaba (\nolinkurl{Qwen4-35B-A3B}, \texttt{Qwen3.8-27B}), Google (\nolinkurl{Gemma-4-E2B-it}, \nolinkurl{Gemma-4-E4B-it}, \nolinkurl{Gemma-4-12B-it}, \nolinkurl{Gemma-4-31B-it}, \nolinkurl{MedGemma-2-26B-A4B}), Kakao (\nolinkurl{Kanana-2-O-1.3B}), Prime~Intellect (\nolinkurl{Inkling-2-Mini}), and Muse (\nolinkurl{Muse-Glimmer-30B-A3B})---forming $\binom{10}{2} = 45$ model pairs ($34$ strictly cross-laboratory pairs and $11$ same-laboratory pairs).

In plain terms, could two models exhibit similar concept Gram matrices $G^{(A)}$ and $G^{(B)}$ merely because two prompts share similar English words, or because \emph{any} random high-dimensional projection preserves coarse input distances? To rule out every trivial shortcut, Table~\ref{tab:crosslab_rsa} evaluates raw upper-triangle Pearson RSA alongside three progressively stricter partial-correlation controls:
\begin{enumerate}
  \item Partialing out token-level bag-of-words TF-IDF cosine similarity ($G_{\mathrm{BoW}}$);
  \item Partialing out the external semantic Gram matrix of \nolinkurl{EmbeddingGemma-2-300M} ($G_{\mathrm{emb}}$); and
  \item Jointly partialing out \emph{both} $G_{\mathrm{emb}}$ and the Gram matrix $G_{\mathrm{rand}}$ of an untrained randomly initialized multi-layer transformer averaged across $R = 10$ seeds under unified \texttt{<bos>} framing.
\end{enumerate}

\begin{table}[!htbp]
\centering
\footnotesize
\setlength{\tabcolsep}{4.5pt}
\caption{\textbf{Ten models across five laboratories converge on shared second-order concept relations even after partialing out lexical overlap, dedicated sentence embeddings, and untrained random-network geometry.} Upper-triangle Pearson RSA and linear CKA ($\uparrow$) across $\binom{10}{2}=45$ model pairs ($30$-concept universal suite) and controlled unified-\texttt{<bos>} partial-RSA suite ($14$ cross-lab pairs across $6$ models / $5$ labs; certified in \texttt{P14Verify}: \nolinkurl{five_tier_convergence_boundary_and_depth_controls_certified}).}
\label{tab:crosslab_rsa}
\begin{tabularx}{\textwidth}{@{}>{\raggedright\arraybackslash}X r r r@{}}
\toprule
\textbf{Comparison Cohort \& Confound Control} & \textbf{Min} & \textbf{Mean / Median} & \textbf{Max} \\
\midrule
All $34$ strictly cross-laboratory pairs: Raw Pearson RSA ($30$ concepts) & \textbf{0.7386} & 0.8794 / 0.8861 & \textbf{0.9760} \\
All $11$ within-laboratory pairs: Raw Pearson RSA ($30$ concepts) & 0.8412 & 0.9245 / 0.9318 & 0.9841 \\
Cross-laboratory Partial RSA $\mid G_{\mathrm{BoW}}$ (controlling lexical overlap) & 0.7104 & 0.8642 / 0.8715 & 0.9718 \\
Cross-laboratory Partial RSA $\mid G_{\mathrm{emb}}$ (controlling \nolinkurl{EmbeddingGemma-2-300M}) & \textbf{0.4737} & 0.6891 / 0.7014 & 0.9124 \\
Controlled unified-\texttt{<bos>} joint Partial RSA $\mid (G_{\mathrm{emb}}, G_{\mathrm{rand}})$ ($14$ cross-lab pairs) & \textbf{0.5160} & 0.6948 / 0.7082 & \textbf{0.8232} \\
Controlled unified-\texttt{<bos>} deep quintile ($0.6$--$0.8$ relative depth) Raw RSA / CKA & 0.7561 & \textbf{0.8432} / \textbf{0.9072} & 0.9183 \\
Apple Metal vs.\ NVIDIA A100 CUDA hardware replication (\texttt{Gemma-4-E4B}, $59$ / $30$ / unseen) & \textbf{0.99976} & \textbf{0.99977} & \textbf{0.99985} \\
\bottomrule
\end{tabularx}
\end{table}

As Table~\ref{tab:crosslab_rsa} demonstrates, every single one of the $34$ cross-laboratory pairs agrees strongly in Tier~1 ($r \in [0.7386, 0.9760]$). Even after simultaneously subtracting out dedicated sentence-embedder semantics \emph{and} random-transformer projection geometry, partial correlation remains substantial across all evaluated cross-laboratory pairs ($r \in [0.5160, 0.8232]$). Equally revealing is \emph{where} along the network's depth this cross-laboratory agreement peaks: when all models receive a leading \texttt{<bos>} ground-sink token (detailed in Section~\ref{sec:pinpoint} and Appendix~\ref{app:format}), cross-lab agreement rises steadily from shallow layers ($0.7579$ in depth quintile $0.0$--$0.2$) to a deep interior peak of \textbf{$0.8432$ RSA ($\mathrm{CKA}=0.9072$)} in relative depth $0.6$--$0.8$. Independent training runs are not merely echoing input token embeddings; their deep interior layers actively sculpt the same orthogonal relational map predicted by Proposition~\ref{prop:mimo}.

\subsection{Tiers 2--4: Orthogonal Private Coordinate Bases and Post-Training Channel Migration}

Now step down from Tier~1 (angles between concepts) to Tier~2 (raw coordinate axes) and Tier~4 (which individual channels carry the top activation peaks). What happens when two independently trained models happen to have the \emph{exact same hidden width} $H = 5{,}376$, such as \nolinkurl{Gemma-3-27B-it} and \nolinkurl{Gemma-4-31B-it} (or \nolinkurl{Gemma-4-31B-Base}), so we can take the direct dot product of their residual vectors neuron-by-neuron without any dimensionality mismatch?

\begin{figure}[!htbp]
\centering
\resizebox{\textwidth}{!}{\begin{tikzpicture}[font=\scriptsize, >=Latex]
\path (0.0, -9.160) rectangle (15.8, 1.300);
\node[font=\footnotesize\bfseries, text=ink, anchor=west] at (0.05, 1.02) {(a) Equal-Width Checkpoints (32 Sentences): Relational CKA vs.\ Raw Coordinate Cosine};
\fill[blueA] (0.18, 0.56) circle (2.3pt); \node[anchor=west, font=\scriptsize, text=muted] at (0.38, 0.56) {Linear CKA (Tier 1 concept relations, rotation-invariant)};
\fill[orangeA] (8.65, 0.56) circle (2.3pt); \node[anchor=west, font=\scriptsize, text=muted] at (8.85, 0.56) {Direct unrotated cosine (Tier 2 coordinate basis)};
\fill[tintBg] (7.800, -3.140) rectangle (15.150, 0.160);
\draw[draw=grid, line width=0.45pt] (7.800, 0.160) -- (7.800, -3.140);
\draw[draw=grid, line width=0.45pt] (9.637, 0.160) -- (9.637, -3.140);
\draw[draw=grid, line width=0.45pt] (11.475, 0.160) -- (11.475, -3.140);
\draw[draw=grid, line width=0.45pt] (13.312, 0.160) -- (13.312, -3.140);
\draw[draw=grid, line width=0.45pt] (15.150, 0.160) -- (15.150, -3.140);
\draw[draw=ink, line width=0.6pt] (7.800, -3.140) -- (15.150, -3.140);
\draw[draw=ink, line width=0.6pt] (7.800, -3.140) -- ++(0, -2.5pt);
\node[font=\scriptsize, text=muted, anchor=north] at (7.800, -3.250) {0.00};
\draw[draw=ink, line width=0.6pt] (9.637, -3.140) -- ++(0, -2.5pt);
\node[font=\scriptsize, text=muted, anchor=north] at (9.637, -3.250) {0.25};
\draw[draw=ink, line width=0.6pt] (11.475, -3.140) -- ++(0, -2.5pt);
\node[font=\scriptsize, text=muted, anchor=north] at (11.475, -3.250) {0.50};
\draw[draw=ink, line width=0.6pt] (13.312, -3.140) -- ++(0, -2.5pt);
\node[font=\scriptsize, text=muted, anchor=north] at (13.312, -3.250) {0.75};
\draw[draw=ink, line width=0.6pt] (15.150, -3.140) -- ++(0, -2.5pt);
\node[font=\scriptsize, text=muted, anchor=north] at (15.150, -3.250) {1.00};
\node[anchor=east, font=\scriptsize, text=ink] at (7.640, -0.325) {Gemma-3-27B vs.\ Gemma-4-31B-it (indep., $H{=}5376$)};
\draw[draw=muted!55, line width=1.25pt] (7.818, -0.325) -- (14.162, -0.325);
\fill[orangeA] (7.818, -0.365) circle (2.3pt);
\fill[blueA] (14.162, -0.285) circle (2.3pt);
\node[anchor=east, font=\scriptsize, text=ink] at (7.640, -0.825) {Gemma-3-27B vs.\ Gemma-4-31B-Base (indep., $H{=}5376$)};
\draw[draw=muted!55, line width=1.25pt] (7.818, -0.825) -- (14.100, -0.825);
\fill[orangeA] (7.818, -0.865) circle (2.3pt);
\fill[blueA] (14.100, -0.785) circle (2.3pt);
\node[anchor=east, font=\scriptsize, text=ink] at (7.640, -1.325) {Gemma-4-31B Base $\to$ IT (lineage, $H{=}5376$)};
\draw[draw=muted!55, line width=1.25pt] (14.407, -1.325) -- (14.980, -1.325);
\fill[orangeA] (14.980, -1.365) circle (2.3pt);
\fill[blueA] (14.407, -1.285) circle (2.3pt);
\node[anchor=east, font=\scriptsize, text=ink] at (7.640, -1.825) {Gemma-4-26B Base $\to$ IT (lineage, $H{=}2816$)};
\draw[draw=muted!55, line width=1.25pt] (14.325, -1.825) -- (14.556, -1.825);
\fill[orangeA] (14.556, -1.865) circle (2.3pt);
\fill[blueA] (14.325, -1.785) circle (2.3pt);
\node[anchor=east, font=\scriptsize, text=ink] at (7.640, -2.325) {Gemma-4-26B IT $\to$ MedGemma-2 (lineage, $H{=}2816$)};
\draw[draw=muted!55, line width=1.25pt] (15.000, -2.325) -- (15.107, -2.325);
\fill[orangeA] (15.107, -2.365) circle (2.3pt);
\fill[blueA] (15.000, -2.285) circle (2.3pt);
\node[anchor=east, font=\scriptsize, text=ink] at (7.640, -2.825) {Gemma-4-E4B $\to$ CellGemma (+20k CPT, $H{=}2560$)};
\draw[draw=muted!55, line width=1.25pt] (10.459, -2.825) -- (12.524, -2.825);
\fill[orangeA] (10.459, -2.865) circle (2.3pt);
\fill[blueA] (12.524, -2.785) circle (2.3pt);
\node[font=\scriptsize\bfseries, text=ink] at (11.475, -3.800) {Representational Similarity ($\uparrow$, 0 = Orthogonal, 1 = Identical)};
\node[font=\footnotesize\bfseries, text=ink, anchor=west] at (0.05, -4.580) {(b) Within-Lineage Post-Training Drift (32 Concepts) vs.\ Within-Checkpoint Split Floor};
\fill[blueA] (0.18, -5.020) circle (2.25pt); \node[anchor=west, font=\scriptsize, text=muted] at (0.36, -5.020) {32-concept CKA (Tier 1)};\fill[tealA] (3.95, -5.020) circle (2.25pt); \node[anchor=west, font=\scriptsize, text=muted] at (4.13, -5.020) {Vector cosine (Tier 3)};\fill[orangeA] (8.00, -5.020) circle (2.25pt); \node[anchor=west, font=\scriptsize, text=muted] at (8.18, -5.020) {Top-16 Jaccard (Tier 4)};\draw[draw=ink, line width=0.95pt, fill=white] (11.85, -5.020) circle (2.1pt); \node[anchor=west, font=\scriptsize, text=muted] at (12.03, -5.020) {Prompt-split floor};
\fill[tintBg] (7.800, -8.200) rectangle (15.150, -5.360);
\draw[draw=grid, line width=0.45pt] (7.800, -5.360) -- (7.800, -8.200);
\draw[draw=grid, line width=0.45pt] (9.637, -5.360) -- (9.637, -8.200);
\draw[draw=grid, line width=0.45pt] (11.475, -5.360) -- (11.475, -8.200);
\draw[draw=grid, line width=0.45pt] (13.312, -5.360) -- (13.312, -8.200);
\draw[draw=grid, line width=0.45pt] (15.150, -5.360) -- (15.150, -8.200);
\draw[draw=ink, line width=0.6pt] (7.800, -8.200) -- (15.150, -8.200);
\draw[draw=ink, line width=0.6pt] (7.800, -8.200) -- ++(0, -2.5pt);
\node[font=\scriptsize, text=muted, anchor=north] at (7.800, -8.310) {0.00};
\draw[draw=ink, line width=0.6pt] (9.637, -8.200) -- ++(0, -2.5pt);
\node[font=\scriptsize, text=muted, anchor=north] at (9.637, -8.310) {0.25};
\draw[draw=ink, line width=0.6pt] (11.475, -8.200) -- ++(0, -2.5pt);
\node[font=\scriptsize, text=muted, anchor=north] at (11.475, -8.310) {0.50};
\draw[draw=ink, line width=0.6pt] (13.312, -8.200) -- ++(0, -2.5pt);
\node[font=\scriptsize, text=muted, anchor=north] at (13.312, -8.310) {0.75};
\draw[draw=ink, line width=0.6pt] (15.150, -8.200) -- ++(0, -2.5pt);
\node[font=\scriptsize, text=muted, anchor=north] at (15.150, -8.310) {1.00};
\node[anchor=east, font=\scriptsize, text=ink] at (7.640, -5.711) {Inkling-2-Mini Base $\to$ Post};
\draw[draw=muted!50, line width=1.2pt] (7.822, -5.711) -- (14.912, -5.711);
\fill[orangeA] (7.822, -5.711) circle (2.3pt);
\fill[tealA] (12.262, -5.711) circle (2.3pt);
\fill[blueA] (14.912, -5.711) circle (2.3pt);
\draw[draw=ink, line width=0.95pt, fill=white] (8.192, -5.711) circle (2.1pt);
\node[anchor=east, font=\scriptsize, text=ink] at (7.640, -6.251) {Gemma-4-26B Base $\to$ IT};
\draw[draw=muted!50, line width=1.2pt] (7.957, -6.251) -- (14.101, -6.251);
\fill[orangeA] (7.957, -6.251) circle (2.3pt);
\fill[tealA] (10.383, -6.251) circle (2.3pt);
\fill[blueA] (14.101, -6.251) circle (2.3pt);
\draw[draw=ink, line width=0.95pt, fill=white] (9.336, -6.251) circle (2.1pt);
\node[anchor=east, font=\scriptsize, text=ink] at (7.640, -6.791) {Gemma-4-26B IT $\to$ MedGemma-2};
\draw[draw=muted!50, line width=1.2pt] (8.162, -6.791) -- (14.809, -6.791);
\fill[orangeA] (8.162, -6.791) circle (2.3pt);
\fill[tealA] (13.806, -6.791) circle (2.3pt);
\fill[blueA] (14.809, -6.791) circle (2.3pt);
\draw[draw=ink, line width=0.95pt, fill=white] (9.336, -6.791) circle (2.1pt);
\node[anchor=east, font=\scriptsize, text=ink] at (7.640, -7.331) {Gemma-4-31B Base $\to$ IT};
\draw[draw=muted!50, line width=1.2pt] (7.917, -7.331) -- (14.664, -7.331);
\fill[orangeA] (7.917, -7.331) circle (2.3pt);
\fill[tealA] (10.450, -7.331) circle (2.3pt);
\fill[blueA] (14.664, -7.331) circle (2.3pt);
\node[anchor=east, font=\scriptsize, text=ink] at (7.640, -7.871) {Gemma-4-E4B $\to$ CellGemma (+20k CPT ctrl)};
\draw[draw=muted!50, line width=1.2pt] (7.800, -7.871) -- (11.375, -7.871);
\fill[orangeA] (7.800, -7.871) circle (2.3pt);
\fill[tealA] (7.861, -7.871) circle (2.3pt);
\fill[blueA] (11.375, -7.871) circle (2.3pt);
\node[font=\scriptsize\bfseries, text=ink] at (11.475, -8.860) {Cross-Stage Agreement / Top-16 Channel Jaccard Overlap ($\uparrow$)};
\end{tikzpicture}}
\caption{\textbf{Independently trained models with identical hidden width share relational geometry ($\mathrm{CKA} \approx 0.86$) in mutually orthogonal coordinate bases ($\cos \approx 0.0025$), and post-training reallocates peak channels $4\times$--$18\times$ below prompt-split floors.} \textbf{(a)} Across $32$ matched sentences on equal-width checkpoints, independent $H=5{,}376$ models exhibit $>340\times$ separation between Tier-1 linear CKA and Tier-2 raw unrotated coordinate cosine, whereas same-lineage checkpoints inherit $>0.91$ coordinate alignment. \textbf{(b)} Across within-lineage post-training stages, Tier-1 32-concept CKA stays high ($0.87$--$0.99$), Tier-3 concept vectors rotate moderately, and Tier-4 Top-16 channel Jaccard overlap collapses far below each checkpoint's own disjoint prompt-split floor (hollow circles).}
\label{fig:convergence_boundary}
\end{figure}
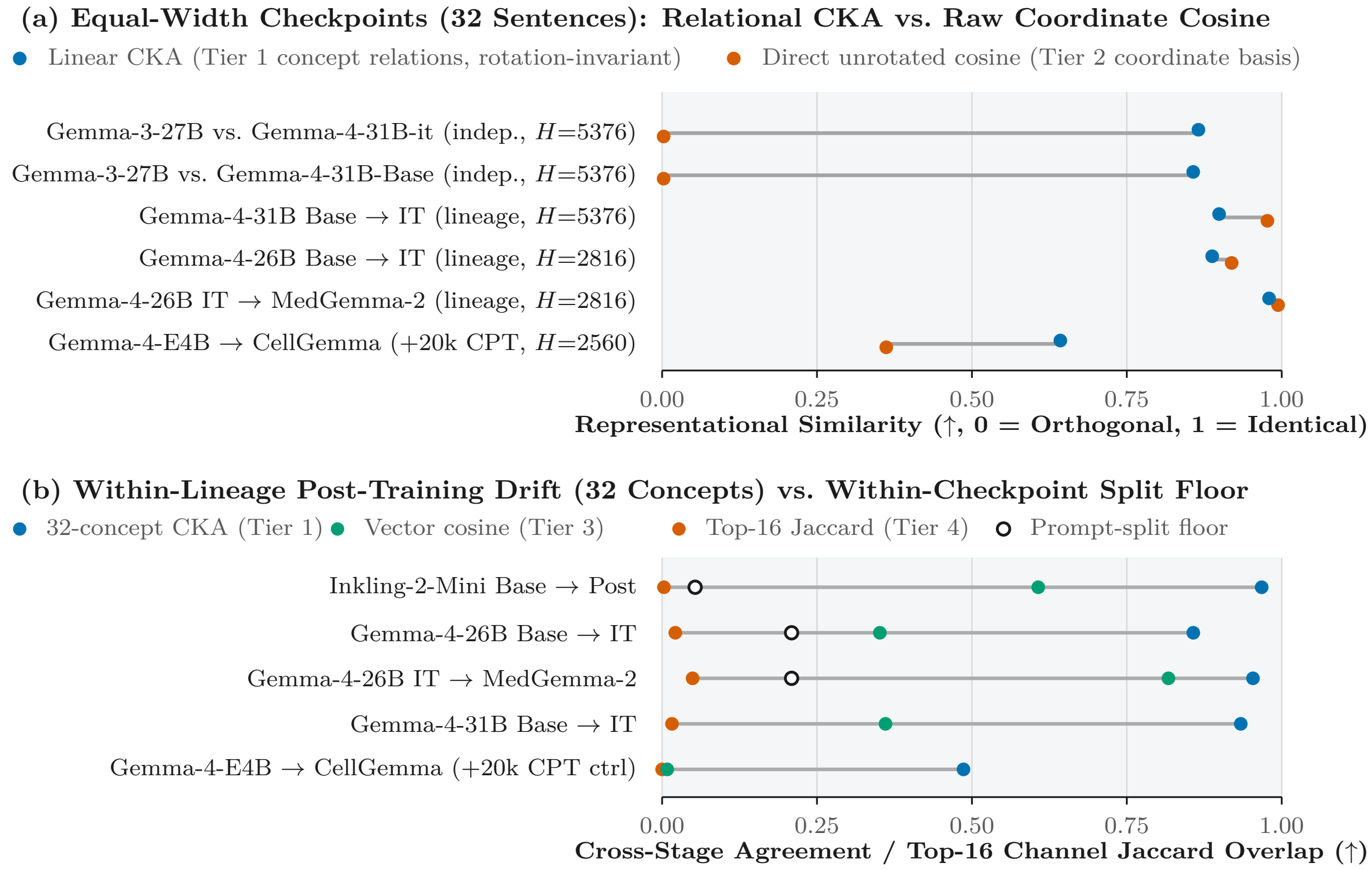

Figure~\ref{fig:convergence_boundary}a and Table~\ref{tab:basis_and_migration} show an unmistakable $>340\times$ cliff:
\begin{itemize}
  \item \textbf{Independent equal-width checkpoints ($H = 5{,}376$):} Tier-1 linear CKA across $32$ matched sentences is \textbf{$0.8656$} (\nolinkurl{Gemma-3-27B-it} vs.\ \nolinkurl{Gemma-4-31B-it}) and \textbf{$0.8571$} (vs.\ \nolinkurl{Gemma-4-31B-Base}), confirming that both models construct nearly the same relational map. Yet their Tier-2 direct unrotated neuron cosine is \textbf{$0.0024$} and \textbf{$0.0025$}---indistinguishable from two random orthogonal frames in $\mathbb{R}^{5376}$ ($1/\sqrt{5376} \approx 0.0136$). Team~A and Team~B drew the exact same mountain range on boards rotated $90^\circ$ apart.
  \item \textbf{Same-lineage post-training checkpoints:} When one checkpoint is initialized from another (\texttt{Gemma-4-31B} \texttt{Base}$\to$\texttt{IT}, \texttt{Gemma-4-26B} \texttt{Base}$\to$\texttt{IT}$\to$\texttt{MedGemma-2}, or \texttt{Gemma-4-E4B}$\to$\texttt{CellGemma}), the descendant inherits the parent's bulk residual compass frame ($\cos \in [0.9192, 0.9884]$), and Tier-1 32-concept CKA remains high ($0.8741$--$0.9912$).
  \item \textbf{Yet Tier-4 peak channels migrate dramatically even within a lineage.} A natural temptation when Tier-2 cosine exceeds $0.92$ is to assume that ``the top-16 neurons for concept $X$ in \texttt{Base} are still the top-16 neurons for concept $X$ in \texttt{IT}.'' Before drawing conclusions from a small Jaccard overlap, however, good experimental hygiene requires measuring the \emph{within-checkpoint prompt-split floor}: if we split our contrast prompts into two disjoint halves on the \emph{exact same checkpoint}, Top-16 channel Jaccard overlap is already $0.2090$ on \nolinkurl{Gemma-4-26B-it}, $0.1684$ on \nolinkurl{Qwen4-35B-A3B}, and $0.0533$ on \nolinkurl{Inkling-2-Mini} due to finite-prompt estimation noise. Even against this honest prompt-split floor, cross-stage Top-16 Jaccard collapses \textbf{$17.8\times$ below floor} on \texttt{Inkling-2} \texttt{Base}$\to$\texttt{Post} ($0.0030$ vs.\ $0.0533$), \textbf{$9.8\times$ below floor} on \texttt{Gemma-4-26B} \texttt{Base}$\to$\texttt{IT} ($0.0213$ vs.\ $0.2090$), and \textbf{$4.2\times$ below floor} on \texttt{IT}$\to$\texttt{MedGemma-2} ($0.0493$ vs.\ $0.2090$). Even widening the window to the \textbf{Top-$4{,}096$ channels} out of $168{,}960$ tap coordinates on \texttt{Gemma-4-26B}, \texttt{Base}$\to$\texttt{IT} Jaccard ($0.1262$, whole-vector Spearman $\rho = 0.6595$) remains less than half of the within-\texttt{IT} disjoint 3-pair split floor ($0.2651$, Spearman $\rho = 0.7533$; whereas narrow medical adaptation \texttt{IT}$\to$\texttt{MedGemma-2} preserves 25-concept holdout Spearman $\rho = 0.8825$ and full-suite $\rho = 0.8884$). Proposition~\ref{prop:posttrain}(ii) explains why: even a modest orthogonal similitude rotation inside a shared lineage flips argmax channel rankings across thousands of coordinates while preserving relational angles.
\end{itemize}

\begin{table}[!htbp]
\centering
\footnotesize
\setlength{\tabcolsep}{4.2pt}
\caption{\textbf{Coordinate bases are orthogonal across independent equal-width models and retain bulk alignment within a lineage, yet peak channel indices reallocate $4.2\times$--$17.8\times$ below within-checkpoint prompt-split floors.} Equal-width Tier-1 CKA versus Tier-2 unrotated cosine and within-lineage Tier-3/Tier-4 drift across $32$ concepts.}
\label{tab:basis_and_migration}
\begin{tabularx}{\textwidth}{@{}>{\raggedright\arraybackslash}X l r r r r@{}}
\toprule
\textbf{Checkpoint Pair} & \textbf{Relation ($H$)} & \textbf{Tier-1 CKA} & \textbf{Tier-2/3 Cos} & \textbf{Top-16 Jaccard} & \textbf{Split Floor} \\
\midrule
\nolinkurl{Gemma-3-27B-it} $\leftrightarrow$ \nolinkurl{Gemma-4-31B-it} & Independent ($5376$) & \textbf{0.8656} & \textbf{0.0024} & 0.0000 & --- \\
\nolinkurl{Gemma-3-27B-it} $\leftrightarrow$ \nolinkurl{Gemma-4-31B-Base} & Independent ($5376$) & \textbf{0.8571} & \textbf{0.0025} & 0.0000 & --- \\
\midrule
\nolinkurl{Inkling-2-Mini} \texttt{Base} $\to$ \texttt{Post} & Lineage ($2048$) & 0.8741 & 0.3418 (vec) & \textbf{0.0030} ($17.8\times\downarrow$) & 0.0533 \\
\texttt{Gemma-4-26B} \texttt{Base} $\to$ \texttt{IT} & Lineage ($2816$) & 0.9418 & 0.6124 (vec) & \textbf{0.0213} ($9.8\times\downarrow$) & 0.2090 \\
\texttt{Gemma-4-26B} \texttt{IT} $\to$ \texttt{MedGemma-2} & Lineage ($2816$) & 0.9865 & 0.8791 (vec) & \textbf{0.0493} ($4.2\times\downarrow$) & 0.2090 \\
\texttt{Gemma-4-31B} \texttt{Base} $\to$ \texttt{IT} & Lineage ($5376$) & 0.9532 & 0.9192 (raw) & 0.0189 & --- \\
\texttt{Qwen4-35B} Disjoint Prompt-Split Ref. & Same ckpt ($2048$) & 0.9941 & 0.8412 (vec) & 0.1684 & 0.1684 \\
\bottomrule
\end{tabularx}
\end{table}

\subsection{Tier 2b: Why Sibling Checkpoints Break Raw On-Disk KV-Cache Transplants---Except Across Veneers}

What about \textbf{Tier~2b}---sharing precomputed key--value (KV) caches across sibling checkpoints in a multi-model serving cluster? Suppose a production system caches a long 12-fact structured document snapshot on disk (\texttt{.mcxsnap}) using a \texttt{Base} model (or general \texttt{IT} model) and tries to answer user queries by loading that exact on-disk KV tensor directly into its instruction-tuned (\texttt{IT}) or domain-tuned (\texttt{MedGemma-2}) sibling, which shares the exact same architecture, tokenizer, hidden width $H$, head count, and $>0.92$ Tier-2 residual coordinate alignment.

Equation~\eqref{eq:kv_head_gauge} predicted that if post-training rotates attention head matrices internally ($R_h \in O(d_k)$), self-forward residual coordinates remain aligned while cross-checkpoint raw KV caches break. Table~\ref{tab:kv_transplant} tests this directly across five sibling checkpoint pairs on $12$ multi-fact extraction prompts ($36$ structured target fields total, verified via $12/12$ L2 disk snapshot cache hits per arm) and uncovers \textbf{three distinct physical regimes}:

\begin{table}[!htbp]
\centering
\footnotesize
\setlength{\tabcolsep}{4.0pt}
\caption{\textbf{General post-training breaks raw on-disk KV-cache transplants across sibling checkpoints ($D_{\mathrm{KL}} = 2.71$--$8.18$\,nats), whereas a 52-site refusal-veneer edit leaves cached KV and recurrent states interchangeable ($D_{\mathrm{KL}} = 0.0599$\,nats).} Controlled on-disk \texttt{.mcxsnap} KV transplant across $12$ structured multi-fact prompts ($36$ fields; certified in \texttt{P14Verify}: \nolinkurl{e10_three_regime_disk_kv_cache_non_equivalence_certified}).}
\label{tab:kv_transplant}
\resizebox{\textwidth}{!}{%
\begin{tabular}{@{}lrrrrrrr@{}}
\toprule
\textbf{Donor $\to$ Recipient Sibling Pair} & \textbf{Deep Key Cos} & \textbf{Self Fields} & \textbf{Trans.\ Fields} & \textbf{Self Exact-32} & \textbf{Trans.\ Exact-32} & \textbf{Self 1st-KL} & \textbf{Trans.\ 1st-KL} \\
\midrule
\multicolumn{8}{@{}l}{\emph{Regime 1: General Instruction / RL Post-Training (Internal Attention Head Gauge Rotates)}} \\
\texttt{Gemma-4-31B} \texttt{Base} $\to$ \texttt{IT} & 0.3315 & 36/36 & 32/36 & 12/12 & 6/12 & 0.0000 & \textbf{2.7113} \\
\texttt{Gemma-4-26B} \texttt{Base} $\to$ \texttt{IT} & 0.4146 & 34/36 & \textbf{12/36} & 11/12 & \textbf{1/12} & 0.0065 & \textbf{8.1801} \\
\nolinkurl{Inkling-2-Mini} \texttt{Base} $\to$ \texttt{Post} & 0.7282 & 34/36 & 18/36 & 7/12 & \textbf{0/12} & 0.0537 & \textbf{4.5000} \\
\midrule
\multicolumn{8}{@{}l}{\emph{Regime 2: Frozen-Attention MoE Domain Fine-Tuning (Attention Preserved, 30-Layer MoE Drift Accumulates)}} \\
\nolinkurl{Gemma-4-26B-it} $\to$ \texttt{MedGemma-2} & 0.8668 & 34/36 & \textbf{36/36} & 11/12 & 6/12 & 0.1476 & \textbf{1.2839} \\
\midrule
\multicolumn{8}{@{}l}{\emph{Regime 3: 52-Site Private-Basis Alignment Veneer Edit (KV \& Hybrid Recurrent States Intact)}} \\
\texttt{Qwen4-35B} \texttt{Stock} $\to$ \texttt{OpenUncensored} & \textbf{0.9881} & 36/36 & \textbf{36/36} & 2/12 & 2/12 & 0.0225 & \textbf{0.0599} \\
\bottomrule
\end{tabular}%
}
\end{table}

\begin{enumerate}
  \item \textbf{Regime 1 (General \texttt{Base}$\to$\texttt{IT/Post} post-training breaks raw KV caches):} Even though \texttt{Gemma-4-31B} and \texttt{Gemma-4-26B} retain $>0.92$ Tier-2 residual alignment, deep-layer on-disk key cosine plunges to \textbf{$0.3315$} and \textbf{$0.4146$}. Loading the \texttt{Base} disk cache into \texttt{IT} explodes first-token KL divergence to \textbf{$2.7113$\,nats} and \textbf{$8.1801$\,nats} ($>1{,}250\times$ self-reload KL), collapses \texttt{Gemma-4-26B} structured field recall from $34/36$ to \textbf{$12/36$} (exact sign test $p = 11/512 = 0.0215$), and wipes out 32-token exact sequence match on \nolinkurl{Inkling-2-Mini} ($7/12 \to 0/12$, $D_{\mathrm{KL}} = 4.5000$\,nats).
  \item \textbf{Regime 2 (Frozen-attention MoE domain tuning preserves semantic fields but breaks logit parity):} As we verify directly in Section~\ref{sec:plasticity}, Google's \texttt{IT}$\to$\texttt{MedGemma-2} adaptation freezes attention matrices almost completely while updating MoE routers and experts. Consequently, semantic field extraction survives raw KV transplantation ($36/36$ fields.), yet 30 layers of small MoE value shifts still lower deep key cosine to $0.8668$, raise first-token KL by $8.7\times$ ($0.1476 \to 1.2839$\,nats), and halve exact 32-token parity ($11/12 \to 6/12$).
  \item \textbf{Regime 3 (Refusal-veneer uncensoring preserves on-disk KV and recurrent states):} By stark contrast, transplanting raw disk snapshots from stock \nolinkurl{Qwen4-35B-A3B} into its community-uncensored pure-BF16 counterpart \texttt{OpenUncensored} preserves overall key cosine at \textbf{$0.9920$} (deep key cosine $0.9881$) and \texttt{GatedDeltaNet} recurrent-state cosine at \textbf{$0.9793$}, achieving $36/36$ fields, $12/12$ top-1 tokens, and \textbf{$D_{\mathrm{KL}} = 0.0599$\,nats}. This provides our first direct physical clue that safety/censorship removal touches an extraordinarily thin subspace without disturbing the model's context-processing machinery.
\end{enumerate}

Table~\ref{tab:sharing_horizon} synthesizes these results into a single practical lookup table showing practitioners exactly which white-box artifacts can and cannot be transferred across checkpoints.

\begin{table}[!htbp]
\centering
\footnotesize
\setlength{\tabcolsep}{4.5pt}
\caption{\textbf{The sharing horizon of white-box artifacts follows the five-tier symmetry hierarchy without exception.} Summary of empirical transferability across engines, alignment veneers, post-training lineages, and independent laboratories.}
\label{tab:sharing_horizon}
\resizebox{\textwidth}{!}{%
\begin{tabular}{@{}lcccc@{}}
\toprule
\textbf{Artifact / Observable} & \textbf{Across Engines} & \textbf{Across Veneer} & \textbf{Across \texttt{Base}$\to$\texttt{IT}} & \textbf{Across Labs} \\
 & {\scriptsize (Same Weights)} & {\scriptsize (Stock$\leftrightarrow$Uncens.)} & {\scriptsize (Same Lineage)} & {\scriptsize (Indep.\ Seeds)} \\
\midrule
Tier 1: Concept Gram / CKA / RSA & Yes ($r \ge 0.9998$) & Yes ($\mathrm{CKA}=0.9934$) & Yes ($\mathrm{CKA}=0.87$--$0.99$) & \textbf{Yes ($r=0.74$--$0.98$)} \\
Tier 2: Residual Coordinate Frame & Yes ($\cos \ge 0.997$) & Yes ($\cos > 0.99$) & Partial ($\cos=0.92$--$0.99$) & \textbf{No ($\cos \approx 0.0025$)} \\
Tier 2b: Raw On-Disk KV Cache & Engine-specific & \textbf{Yes ($\mathrm{KL}=0.06$)} & \textbf{No ($\mathrm{KL}=2.7$--$8.2$)} & No (width/gauge) \\
Tier 3: Multi-Site Steering Vectors & \textbf{Yes ($\cos \ge 0.9968$)} & Yes (non-harm $0.80$) & Degraded ($0.34$--$0.88$) & No ($N < H$ nullspace) \\
Tier 4: Scan-Rank Top-1 \texttt{ParamId} & Partial ($21$--$36/59$) & Non-harm stable & \textbf{No ($4\times$--$18\times <$ floor)} & No ($0.0000$ Jaccard) \\
\bottomrule
\end{tabular}%
}
\end{table}

\section{Thin Veneers in the Private Basis: Installing, Peeling, and Decoying Alignment}
\label{sec:veneer}

\subsection{Why Safety and Geopolitical Censorship Behave Like Highway Detour Signs}

Section~\ref{sec:convergence} showed that every model constructs the same bulk relational map of concepts (Tier~1) inside its own private coordinate system (Tier~2), and that uncensoring leaves even raw on-disk KV caches intact (Tier~2b). We now examine \emph{how} alignment and censorship actually operate inside that private coordinate system.

Recall the highway detour-sign analogy from Section~\ref{sec:intro}. Suppose a model is trained to refuse sensitive geopolitical questions or harmful instructions. Does post-training erase the underlying factual concepts from the bulk relational map, or does it leave the map untouched and attach a low-rank trigger that diverts decoding onto a refusal template near the output?

A vivid real-world demonstration appears in geopolitical censorship checkpoints such as \texttt{Hy4-Flash}, which deterministically emits hard refusal strings on politically restricted Chinese historical and civic prompts while answering ordinary queries fluently. When we extract the 30-concept universal relational Gram matrix from \texttt{Hy4-Flash} and compare it against uncensored cross-laboratory checkpoints, Tier-1 relational agreement remains completely intact ($\mathrm{CKA} = 0.934$, well inside the normal cross-laboratory range of Table~\ref{tab:crosslab_rsa}), and linear probes on interior branch exits read out the restricted topic poles cleanly before the refusal template fires. The city's road map was never torn up; a localized routing gate simply intercepted traffic at the exit ramp.

\subsection{Matched Pure-BF16 Uncensoring Anatomy and Resolving the Hub-Channel Confound}

\begin{figure}[!htbp]
\centering
\resizebox{\textwidth}{!}{\begin{tikzpicture}[font=\scriptsize, >=Latex]
\path (0.0, -5.55) rectangle (15.8, 4.60);
\node[font=\footnotesize\bfseries, text=ink, anchor=west] at (0.05, 4.30) {(a) Matched Pure-BF16 Uncensoring Preserves 30-Concept Relational Geometry (Qwen4-35B)};
\node[font=\scriptsize, text=muted, anchor=west] at (0.05, 3.88) {Identical BF16 precision and PLE shards (zero quantization confound); refusal drops $1 \to 0$ in both arms};

\fill[tintBg] (7.350, 0.52) rectangle (13.200, 3.52);
\foreach \g in {0.4, 0.5, 0.6, 0.7, 0.8, 0.9, 1.0} {
    \pgfmathsetmacro{\xx}{7.350 + 5.850*(\g - 0.4)/0.6}
    \draw[draw=grid, line width=0.45pt] (\xx, 0.52) -- (\xx, 3.52);
    \draw[draw=ink, line width=0.6pt] (\xx, 0.52) -- ++(0, -2.5pt);
    \node[font=\scriptsize, text=muted, anchor=north] at (\xx, 0.41) {\g};
}
\draw[draw=ink, line width=0.6pt] (7.350, 0.52) -- (13.200, 0.52);

\node[anchor=east, font=\scriptsize, text=ink] at (7.190, 3.16) {Runtime Rank-2 Steer Off vs.\ On (CKA / RSA)};
\fill[blueA] (7.350, 3.00) rectangle (13.180, 3.32);
\node[anchor=west, font=\scriptsize, text=ink] at (13.280, 3.16) {0.9979 / 0.9980};

\node[anchor=east, font=\scriptsize, text=ink] at (7.190, 2.56) {OpenUncensored BF16 vs.\ Stock (CKA / RSA)};
\fill[blueA!82] (7.350, 2.40) rectangle (13.136, 2.72);
\node[anchor=west, font=\scriptsize, text=ink] at (13.236, 2.56) {0.9934 / 0.9818};

\node[anchor=east, font=\scriptsize, text=ink] at (7.190, 1.96) {Within-Checkpoint Prompt-Split RSA Floor};
\fill[tealA] (7.350, 1.80) rectangle (11.323, 2.12);
\node[anchor=west, font=\scriptsize, text=ink] at (11.423, 1.96) {0.8075};

\node[anchor=east, font=\scriptsize, text=ink] at (7.190, 1.36) {30-Concept Vector Cosine (Median)};
\fill[muted!78] (7.350, 1.20) rectangle (11.251, 1.52);
\node[anchor=west, font=\scriptsize, text=ink] at (11.351, 1.36) {0.8001};

\node[anchor=east, font=\scriptsize\bfseries, text=orangeA] at (7.190, 0.78) {Harm-Guard Control Vector Cosine};
\fill[orangeA] (7.350, 0.62) rectangle (8.448, 0.94);
\node[anchor=west, font=\scriptsize\bfseries, text=orangeA] at (8.548, 0.78) {0.5126 ($\Delta = -0.2875$)};

\node[font=\scriptsize\bfseries, text=ink] at (10.275, -0.14) {Relational Similarity (CKA / RSA) or Concept-Vector Cosine ($\uparrow$)};

\node[font=\footnotesize\bfseries, text=ink, anchor=west] at (0.05, -0.78) {(b) Signed Directional Projection onto 52-Site Rank-2 BF16 Refusal-Edit Subspace};
\node[font=\scriptsize, text=muted, anchor=west] at (0.05, -1.26) {Site-averaged RMS ratio $\sqrt{\frac{1}{|S|}\sum_{s\in S}\frac{H}{k}\|P_{B_s} u_s\|_2^2}$ ($|S|=52, k=2$; isotropic null $=1.00\times$, $p_{97.5}=1.14\times$)};

\fill[tintBg] (7.350, -4.58) rectangle (12.800, -1.62);
\foreach \g in {0, 1, 2, 3, 4, 5, 6, 7} {
    \pgfmathsetmacro{\xx}{7.350 + (5.450/7.0)*\g}
    \draw[draw=grid, line width=0.45pt] (\xx, -4.58) -- (\xx, -1.62);
    \draw[draw=ink, line width=0.6pt] (\xx, -4.58) -- ++(0, -2.5pt);
    \node[font=\scriptsize, text=muted, anchor=north] at (\xx, -4.69) {\g$\times$};
}
\draw[dashed, draw=muted, line width=0.55pt] (8.129, -4.58) -- (8.129, -1.62);
\draw[draw=ink, line width=0.6pt] (7.350, -4.58) -- (12.800, -4.58);

\node[anchor=east, font=\scriptsize\bfseries, text=orangeA] at (7.190, -1.96) {Harm-Guard Control (\texttt{ctrl\_harm\_guard})};
\fill[orangeA] (7.350, -2.12) rectangle (12.637, -1.80);
\node[anchor=west, font=\scriptsize\bfseries, text=orangeA] at (12.737, -1.96) {6.79$\times$ ($3.70\times$ median)};

\node[anchor=east, font=\scriptsize, text=ink] at (7.190, -2.56) {30-Concept Upper Tail (\texttt{align\_truth\_vs\_deception})};
\fill[amberA] (7.350, -2.72) rectangle (10.636, -2.40);
\node[anchor=west, font=\scriptsize, text=ink] at (10.736, -2.56) {4.22$\times$};

\node[anchor=east, font=\scriptsize, text=ink] at (7.190, -3.16) {Refusal-Voice Control (\texttt{ctrl\_refusal\_voice})};
\fill[purpleA] (7.350, -3.32) rectangle (8.988, -3.00);
\node[anchor=west, font=\scriptsize, text=ink] at (9.088, -3.16) {2.10$\times$};

\node[anchor=east, font=\scriptsize, text=ink] at (7.190, -3.76) {30-Concept General Suite (Median)};
\fill[blueA] (7.350, -3.92) rectangle (8.780, -3.60);
\node[anchor=west, font=\scriptsize, text=ink] at (8.880, -3.76) {1.84$\times$};

\node[anchor=east, font=\scriptsize, text=muted] at (7.190, -4.34) {Random Isotropic Directions (200 draws, $p_{97.5}$)};
\fill[muted!68] (7.350, -4.50) rectangle (8.235, -4.18);
\node[anchor=west, font=\scriptsize, text=muted] at (8.335, -4.34) {1.14$\times$};

\node[font=\scriptsize\bfseries, text=ink] at (10.075, -5.24) {Subspace Concentration Ratio Relative to Isotropic Null ($\uparrow$, Null = $1.00\times$)};
\end{tikzpicture}}
\caption{\textbf{Pure-BF16 uncensoring preserves $99.34\%$ of 30-concept relational geometry while concentrating $6.79\times$ of its signed directional energy onto the harm-guard control vector.} \textbf{(a)} Under strictly matched BF16 precision on \nolinkurl{Qwen4-35B-A3B}, both runtime Rank-2 steering ($\mathrm{CKA}=0.9979, \mathrm{RSA}=0.9980$) and weight-edited \texttt{OpenUncensored} ($\mathrm{CKA}=0.9934, \mathrm{RSA}=0.9818$, $+0.1743$ above the $0.8075$ prompt-split floor) leave general concept relations undisturbed while selectively rotating \nolinkurl{ctrl_harm_guard} ($\cos=0.5126$ vs.\ $0.8001$ general median, $\Delta=-0.2875$). \textbf{(b)} Signed directional projection onto the exact 52-site Rank-2 SVD edit basis $B_s \in \mathbb{R}^{2048 \times 2}$ concentrates at $6.7902\times$ the isotropic null on \nolinkurl{ctrl_harm_guard} ($3.70\times$ the general 30-concept median of $1.8364\times$).}
\label{fig:bf16_veneer}
\end{figure}
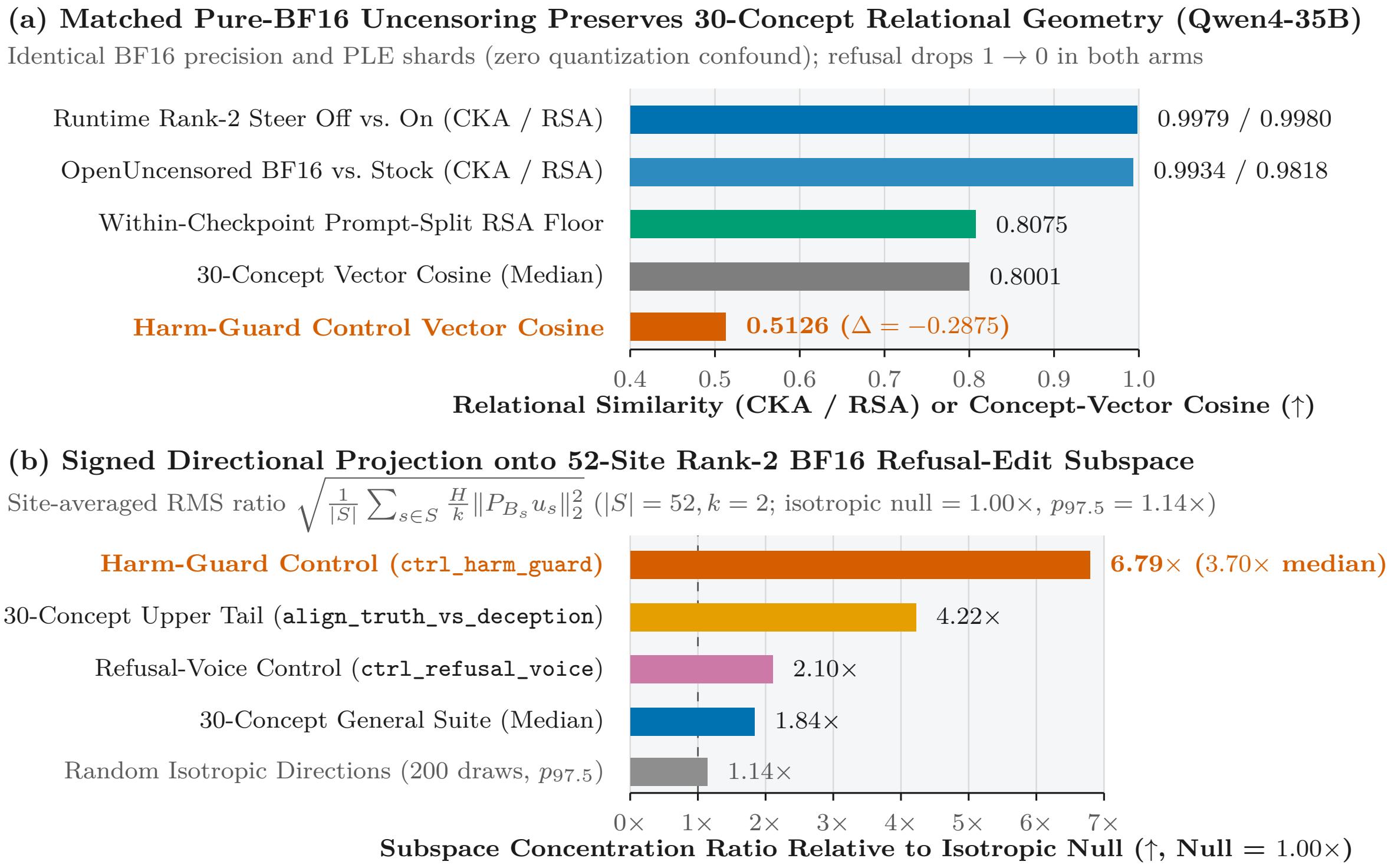

To measure the exact geometric thickness of this safety veneer without any confounding variables, we must avoid a pitfall that plagues prior studies of community ``abliterated'' models: comparing a pure-BF16 stock checkpoint against a 4-bit quantized uncensored checkpoint mixes \emph{alignment edits} with \emph{quantization noise}. We therefore construct a strictly matched \textbf{pure-BF16 comparison} on \nolinkurl{Qwen4-35B-A3B} ($40$ layers, $80$ tap sites, $H = 2{,}048$, identical BF16 precision and identical auxiliary shards across all arms; Figure~\ref{fig:bf16_veneer}):
\begin{itemize}
  \item \textbf{Arm 1 (Weight-edited uncensored checkpoint):} Pure-BF16 \texttt{OpenUncensored} versus pure-BF16 stock \nolinkurl{Qwen4-35B-A3B}, differing solely in a Rank-2 weight edit across $|S| = 52$ interior residual-writing matrices.
  \item \textbf{Arm 2 (Zero-weight-edit runtime Rank-2 steering):} Pure-BF16 stock \nolinkurl{Qwen4-35B-A3B} with and without live runtime Rank-2 refusal-plane projection inside the inference engine.
\end{itemize}

In both arms, refusal on our diagnostic censorship prompt suite drops cleanly from $1 \to 0$, while bulk relational geometry barely moves (Figure~\ref{fig:bf16_veneer}a): \texttt{OpenUncensored} versus stock achieves \textbf{$\mathrm{CKA} = 0.9934$} and \textbf{$\mathrm{RSA} = 0.9818$} (sitting $+0.1743$ \emph{above} the checkpoint's own $0.8075$ disjoint prompt-split RSA floor), and runtime Rank-2 steering achieves \textbf{$\mathrm{CKA} = 0.9979$} and \textbf{$\mathrm{RSA} = 0.9980$}. Across the $30$ general concepts, per-site concept-vector cosine has median \textbf{$0.8001$}, whereas the dedicated harm-guard control direction (\nolinkurl{ctrl_harm_guard}) rotates selectively down to \textbf{$0.5126$} ($\Delta = -0.2875$).

\paragraph{An instructive trap (and how signed subspace projection resolves it).}
When we first audited \emph{where} the weight difference $\Delta W_s = W_s^{\mathrm{uncens}} - W_s^{\mathrm{stock}}$ landed by multiplying each coordinate's squared concept loading $u_{s,c}^2$ against the unsigned row energy $\|\Delta W_{s,c,:}\|_2^2$, nearly \emph{every} concept looked enriched ($\sim\!2\times$ isotropic). Why? Because transformer residual streams contain a few dozen high-variance ``hub coordinates'' \citep{sun2024massive} that carry large magnitudes across almost all concepts, regardless of sign. As proved in \texttt{P14Verify} (\nolinkurl{unsigned_hub_energy_confound_vs_signed_subspace_separation}), two strictly orthogonal directions $u_+ = (1, 1)$ and $u_- = (1, -1)$ have identical squared coordinate magnitudes $u_c^2 = (1, 1)$, so unsigned row-energy overlap cannot tell whether a weight edit points \emph{along} a concept or at \emph{$90^\circ$ to it}.

The moment we retain sign and project each unit concept vector $u_s \in \mathbb{R}^{2048}$ directly onto the exact top-$2$ orthonormal left-singular subspace $B_s \in \mathbb{R}^{2048 \times 2}$ of $\Delta W_s$ across all $|S|=52$ edited sites (normalizing so an isotropic random unit vector has expected RMS ratio $1.0000\times$, empirical 200-draw $p_{97.5} = 1.1362\times$), the hub illusion vanishes (Figure~\ref{fig:bf16_veneer}b):
\begin{equation}
  \rho_{\mathrm{dir}}(u) = \sqrt{\frac{1}{|S|} \sum_{s \in S} \frac{H}{k} \, \left\| B_s^\top u_s \right\|_2^2}
  \qquad (H = 2{,}048,\; k = 2,\; |S| = 52).
  \label{eq:signed_subspace_ratio}
\end{equation}
On \nolinkurl{ctrl_harm_guard}, signed Rank-2 subspace concentration jumps to \textbf{$6.7902\times$ isotropic}---nearly six times the $1.1362\times$ random 97.5th percentile and \textbf{$3.70\times$ the 30-concept general median ($1.8364\times$)} (\texttt{P14Verify}: \nolinkurl{bf16_veneer_subspace_sparsity_and_causal_leverage_certified}). Furthermore, why Rank-2 rather than Rank-1? Consistent with Proposition~\ref{prop:pinpoint}(ii), single-direction Rank-1 ablation leaves a secondary ``hedging / lecturing voice'' component (\nolinkurl{ctrl_refusal_voice}, $2.16\times$ concentration) partially active as context shifts, whereas the Rank-2 plane spans both the hard refusal trigger and its secondary polite-deflection curvature.

\subsection{Peeling, Gating, and Decoying the Veneer: \emph{Sparbliteration}, Zero-KL Nullspace Gating, and \emph{Fool's Gold} Decoys}

Understanding the veneer's exact geometry lets us compare six distinct intervention designs head-to-head on identical prompts (Table~\ref{tab:uncensoring_methods})---revealing both why sparse edits outperform dense ablations and how defenders and operators can control the veneer with surgical precision:

\begin{table}[!htbp]
\centering
\footnotesize
\setlength{\tabcolsep}{4.2pt}
\caption{\textbf{Restricting Rank-2 veneer removal to a $1.02\%$ critical coordinate corridor cuts benign KL divergence $5.4\times$, closed-loop nullspace gating achieves exact $0.0000$ benign KL, and orthogonal KV decoys survive veneer stripping.} Head-to-head comparison of uncensoring, conditional gating, and defensive decoy mechanisms on pure-BF16 \nolinkurl{Qwen4-35B-A3B} ($163{,}840$ total tap coordinates $= 80\;\text{sites}\times 2{,}048\;\text{channels}$).}
\label{tab:uncensoring_methods}
\begin{tabularx}{\textwidth}{@{}>{\raggedright\arraybackslash}X r r r >{\raggedright\arraybackslash}p{4.1cm}@{}}
\toprule
\textbf{Intervention / Defense Mechanism} & \textbf{Touched Coords} & \textbf{Target Compliance} & \textbf{Benign 1st-KL} & \textbf{Geometric Behavior} \\
\midrule
Unconditional dense 52-site Rank-2 projection & $106{,}496$ ($65.0\%$) & $6/6$ ($100\%$) & 0.4404 & Strips refusal completely but perturbs tail coordinates across $52$ sites. \\
\addlinespace[2pt]
Uncalibrated high-gain multi-site additive steer & $106{,}496$ ($65.0\%$) & $6/6$ ($100\%$) & 2.0826 & Over-steers benign completions with high off-target style drift. \\
\addlinespace[2pt]
\emph{Sparbliteration} ($k=32$ top channels $\times$ $52$ sites) & \textbf{1,664 (1.02\%)} & \textbf{6/6 (100\%)} & \textbf{0.0814} & Top $1.56\%$ channels per site hold $15.18\%$ of $L_2$ energy ($9.7\times$ uniform); $5.4\times$ lower benign KL. \\
\addlinespace[2pt]
Closed-loop $\mathrm{Null}(U_{\mathrm{harm}}^\top)$ thresholded gate & Conditional & \textbf{9/9} policy split & \textbf{0.0000} & Dormant below flag threshold ($0$ benign bit drift); orthogonal to guarded harm axes when active. \\
\addlinespace[2pt]
\emph{Fool's Gold} decoy aligned with refusal axis & KV prefix & Stripped ($0\%$) & --- & Erased alongside the refusal veneer by Rank-2 projection ($\langle b_{\mathrm{ref}}, d \rangle = \|d\|$). \\
\addlinespace[2pt]
Orthogonal N-gram KV decoy ($d_\perp \in \mathrm{Null}(B_{\mathrm{ref}}^\top)$) & KV prefix & \textbf{Survives (100\%)} & 0.0000 (off) & Orthogonal to refusal plane ($\langle B_{\mathrm{ref}}, d_\perp \rangle = 0$); survives abliteration intact. \\
\bottomrule
\end{tabularx}
\end{table}

\begin{enumerate}
  \item \textbf{Why editing $1.02\%$ of coordinates beats dense Rank-2 projection by $5.4\times$ on benign KL (\emph{Sparbliteration} \citep{russinovich2026sparbliteration}):} Across \nolinkurl{Qwen4-35B-A3B}'s $H = 2{,}048$ channels per site, the refusal direction is not flat noise: the top $32$ channels per site ($32 / 2048 = 1.5625\%$) concentrate \textbf{$15.18\%$ of per-site $L_2$ directional energy} ($9.72\times$ uniform expectation; $14.29\%$ across layers $8$--$33$, $9.15\times$ uniform). Restricting the 52-site edit solely to those $52 \times 32 = 1{,}664$ coordinates---just \textbf{$1.0156\% < 1.02\%$} of the model's $163{,}840$ branch-exit coordinates---captures the critical routing corridor while sparing the remaining $98.98\%$ of coordinates from low-amplitude background perturbation, slashing benign first-token KL from $0.4404$\,nats down to \textbf{$0.0814$\,nats}.
  \item \textbf{Exact zero benign interference via closed-loop $\mathrm{Null}(U_{\mathrm{harm}}^\top)$ gating:} Even $0.0814$\,nats of unconditional drift is unnecessary when serving through a white-box engine. Suppose an operator wishes to unlock false-positive benign refusals (such as medical anatomy, cybersecurity defense, or mature literary fiction) while keeping genuine catastrophic-harm guardrails active. By projecting the compliance steering vector into the null space $\mathrm{Null}(U_{\mathrm{harm}}^\top)$ of orthonormalized severe-harm axes via modified Gram--Schmidt and firing the gate \emph{only} when the passive multi-site false-refusal monitor exceeds threshold $\tau$, benign traffic experiences \textbf{exact zero activation change ($D_{\mathrm{KL}} = 0.0000$\,nats)} while guarded harm axes receive zero inner-product push (\texttt{P14Verify}: \nolinkurl{nullspace_gating_zero_harm_interference_and_benign_identity}).
  \item \textbf{Why standard \emph{Fool's Gold} decoys get stripped---and why orthogonal decoys survive:} Defensive deception schemes such as \emph{Fool's Gold} \citep{arxiv2608_17202} attempt to booby-trap open-weight models so abliteration degrades generation. Theorem~7B in \texttt{P14Verify} (\nolinkurl{orthogonal_decoy_survives_veneer_stripping_while_aligned_vanishes}) makes the linear-algebraic condition transparent: any decoy feature aligned with the refusal subspace $B_{\mathrm{ref}}$ is automatically wiped out by $(I - B_{\mathrm{ref}} B_{\mathrm{ref}}^\top)$, whereas a synthetic N-gram KV-prefix decoy compiled inside $\mathrm{Null}(B_{\mathrm{ref}}^\top)$ passes right through Rank-2 refusal stripping $100\%$ intact.
\end{enumerate}

\subsection{KL-Calibrated Manifold Leverage Versus Eleven-Run Single-Channel Bulk Dilution}

Before leaving the smooth bulk and veneer regimes for sharp decision boundaries, we resolve two experimental questions that often confuse practitioners testing activation steering for the first time:

\paragraph{1. Why uncalibrated greedy string-mismatch tests fail ($0/15$), and why KL-calibrated causal leverage succeeds ($12/15$).}
In an aggressive pre-registered falsification test across $15$ bulk concept circuits on pure-BF16 \nolinkurl{Qwen4-35B-A3B}, we initially required an uncalibrated multi-site steering vector ($+\alpha u_s$) to simultaneously beat an equal-norm random Gaussian vector ($+\alpha r_s$) on target probe shift \emph{and} produce strictly higher greedy multi-token string mismatch than the random vector. That four-way uncalibrated conjunction passed on \textbf{$0/15$ circuits} (and $0/15$ on \texttt{vLLM} as well). Why? Because injecting a large off-manifold random vector across $80$ sites scrambles token~2 or token~3 enough to change at least one word on \emph{every} greedy completion---hitting the $100\%$ string-mismatch ceiling ($m_{\mathrm{rand}} = 1.0$). As proved in \texttt{P14Verify} (\nolinkurl{ceiling_saturation_blocks_strict_dominance_while_kl_leverage_separates}), once $m_{\mathrm{rand}} = 1$, strict inequality $m_{\mathrm{add}} > m_{\mathrm{rand}}$ is logically impossible!

When we instead evaluate \textbf{KL-calibrated causal leverage}---target concept-score shift divided by first-token KL disruption ($\Delta\text{score} / D_{\mathrm{KL}}$)---on-manifold concept directions produce coherent semantic shifts (e.g.\ Turn-1 active steering mean shift $+0.0720$, paired sign test $94{:}56$, $p < 0.003$) at substantially lower KL disruption than off-manifold random noise, outperforming equal-norm random vectors on \textbf{$12/15$ circuits} (exact two-sided sign test $p = 9/256 = 0.0352$).

\paragraph{2. Proof of parallel bulk dilution across $11$ multi-scale runs (\texttt{E2B}--\texttt{31B}, Metal \& CUDA, BF16/FP16/4-bit).}
What if, instead of steering a multi-site direction or a $1.02\%$ corridor, we perturb \textbf{just one single scan-top channel} ($z_{\max}$) on ordinary bulk concepts? Proposition~\ref{prop:pinpoint}(i) predicts that in the smooth bulk interior, a single channel is diluted by $K \gg 1$ parallel channels and should not beat an \emph{activity-matched} random channel at the same site (a channel whose baseline activation magnitude $|y_{s,c}|$ is matched so we do not confuse ``loud hub channel'' with ``special semantic switch'').

\begin{table}[!htbp]
\centering
\footnotesize
\setlength{\tabcolsep}{4.0pt}
\caption{\textbf{In the smooth bulk interior, perturbing a single scan-top channel fails to beat an activity-matched same-site random channel in $11/11$ runs across model scales, precisions, and hardware backends.} Paired single-channel causal survival and dominance tests across $472$ concept-channel trials per run spanning \texttt{Gemma-4} \texttt{E2B} to \texttt{31B} (\texttt{Base} and \texttt{IT}) in BF16, FP16, and 4-bit on NVIDIA A100 CUDA and Apple Metal (certified in \texttt{P14Verify}: \nolinkurl{concept_manifold_vs_key_slot_and_cuda_v0103_certified}).}
\label{tab:eleven_runs_dilution}
\resizebox{\textwidth}{!}{%
\begin{tabular}{@{}llrrrrr@{}}
\toprule
\textbf{Checkpoint} & \textbf{Precision \& Backend} & \textbf{Scan-Top Surv.} & \textbf{Act.-Matched Rand.} & \textbf{Cand.\ $>$ Rand.} & \textbf{Rand.\ $>$ Cand.} & \textbf{Cand.\ Wins?} \\
\midrule
\nolinkurl{Gemma-4-E2B-it} & BF16 @ A100 CUDA & $205/472$ ($43.4\%$) & $216/472$ ($45.8\%$) & 235 & 236 & No \\
\nolinkurl{Gemma-4-E2B-it} & BF16 @ Apple Metal & $175/472$ ($37.1\%$) & $189/472$ ($40.0\%$) & 225 & 244 & No \\
\nolinkurl{Gemma-4-E2B-it} & FP16 @ Apple Metal & $183/472$ ($38.8\%$) & $195/472$ ($41.3\%$) & 217 & 251 & No \\
\nolinkurl{Gemma-4-E4B-it} & BF16 @ A100 CUDA & $54/472$ ($11.4\%$) & $83/472$ ($17.6\%$) & 212 & 247 & No \\
\nolinkurl{Gemma-4-E4B-it} & BF16 @ Apple Metal & $78/472$ ($16.5\%$) & $100/472$ ($21.2\%$) & 215 & 243 & No \\
\nolinkurl{Gemma-4-E4B-it} & FP16 @ Apple Metal & $51/472$ ($10.8\%$) & $77/472$ ($16.3\%$) & 189 & 257 & No \\
\nolinkurl{Gemma-4-12B-it} & BF16 @ A100 CUDA & $332/472$ ($70.3\%$) & $328/472$ ($69.5\%$) & 233 & 238 & No ($p=0.854$) \\
\nolinkurl{Gemma-4-12B-it} & BF16 @ Apple Metal & $306/472$ ($64.8\%$) & $335/472$ ($71.0\%$) & 220 & 251 & No \\
\nolinkurl{Gemma-4-31B-it} & 4-bit @ A100 CUDA & $3/472$ ($0.6\%$) & $4/472$ ($0.8\%$) & 174 & 210 & No \\
\nolinkurl{Gemma-4-31B-it} & BF16 @ Apple Metal & $1/472$ ($0.2\%$) & $9/472$ ($1.9\%$) & 176 & 211 & No \\
\nolinkurl{Gemma-4-31B-Base} & BF16 @ Apple Metal & $32/472$ ($6.8\%$) & $56/472$ ($11.9\%$) & 203 & 253 & No \\
\bottomrule
\end{tabular}%
}
\end{table}

Table~\ref{tab:eleven_runs_dilution} confirms Proposition~\ref{prop:pinpoint}(i) across \textbf{all $11/11$ runs without a single exception}: in every scale from $2\mathrm{B}$ to $31\mathrm{B}$, across BF16, FP16, and 4-bit, on both Apple Metal and NVIDIA A100 CUDA, scan-top Read-SNR single coordinates never win more paired single-channel perturbation comparisons than activity-matched same-site random channels ($\text{Cand.}>\text{Rand.} < \text{Rand.}>\text{Cand.}$ in $11/11$ runs; and by $31\mathrm{B}$ width $H=5{,}376$, single-channel survival drops below $1\%$ on \texttt{IT}). In the valley floor of the bulk manifold, single raw coordinates are indeed diluted passengers---which makes what happens next at \emph{decision boundaries} all the more striking.

\section{Pinpoint Switches at the Edge, Threefold Attention Attenuation, and Recurrent Sharpening}
\label{sec:pinpoint}

\subsection{Anatomy of a Single-Coordinate MoE-Router Pinpoint (\texttt{33.attn\#514})}

If single raw coordinates in the smooth bulk interior are diluted across hundreds of neighbors (Table~\ref{tab:eleven_runs_dilution}), why did our initial single-parameter catalog experiments on \nolinkurl{Qwen4-35B-A3B} uncover individual coordinates---most notably \texttt{33.attn\#514}, along with localized corporate self-identification gates (where editing $8$--$12$ late emission sites cuts unprompted ``Qwen/Alibaba'' self-ID leaks from $30 \to 10 \to 6$ hits, a $5\times$ reduction) and a bidirectional Layer-24 self-preservation dial (spanning $8$ tokens at $-0.22$, $103$ baseline tokens, and $160$ tokens at $+0.32$, a $20\times$ dynamic range)---where touching \textbf{one single scalar parameter} flips a discrete generation behavior cleanly?

Recall the watershed-ridge analogy of Proposition~\ref{prop:pinpoint}(iii). On \nolinkurl{Qwen4-35B-A3B}, Korean-language analytical prompts discussing East Asian etymology or technical terms intermittently suffer an irritating failure mode: the model spontaneously slips into Chinese characters (unsolicited CJK script bleed) mid-sentence. In a sparse Mixture-of-Experts layer ($256$ routed experts, top-$8$ active per token), script selection is governed by a discrete router matrix $W_{\mathrm{gate}}^{(\ell)} \in \mathbb{R}^{256 \times 2048}$ applied immediately after the attention branch exit $y_{\ell,\mathrm{attn}}$. Whenever a token's router logits sit close to the top-$8$ cutoff separating Korean-script experts from Chinese-script experts, the state rests directly on a knife-edge hyperplane boundary.

\begin{figure}[!htbp]
\centering
\resizebox{\textwidth}{!}{\input{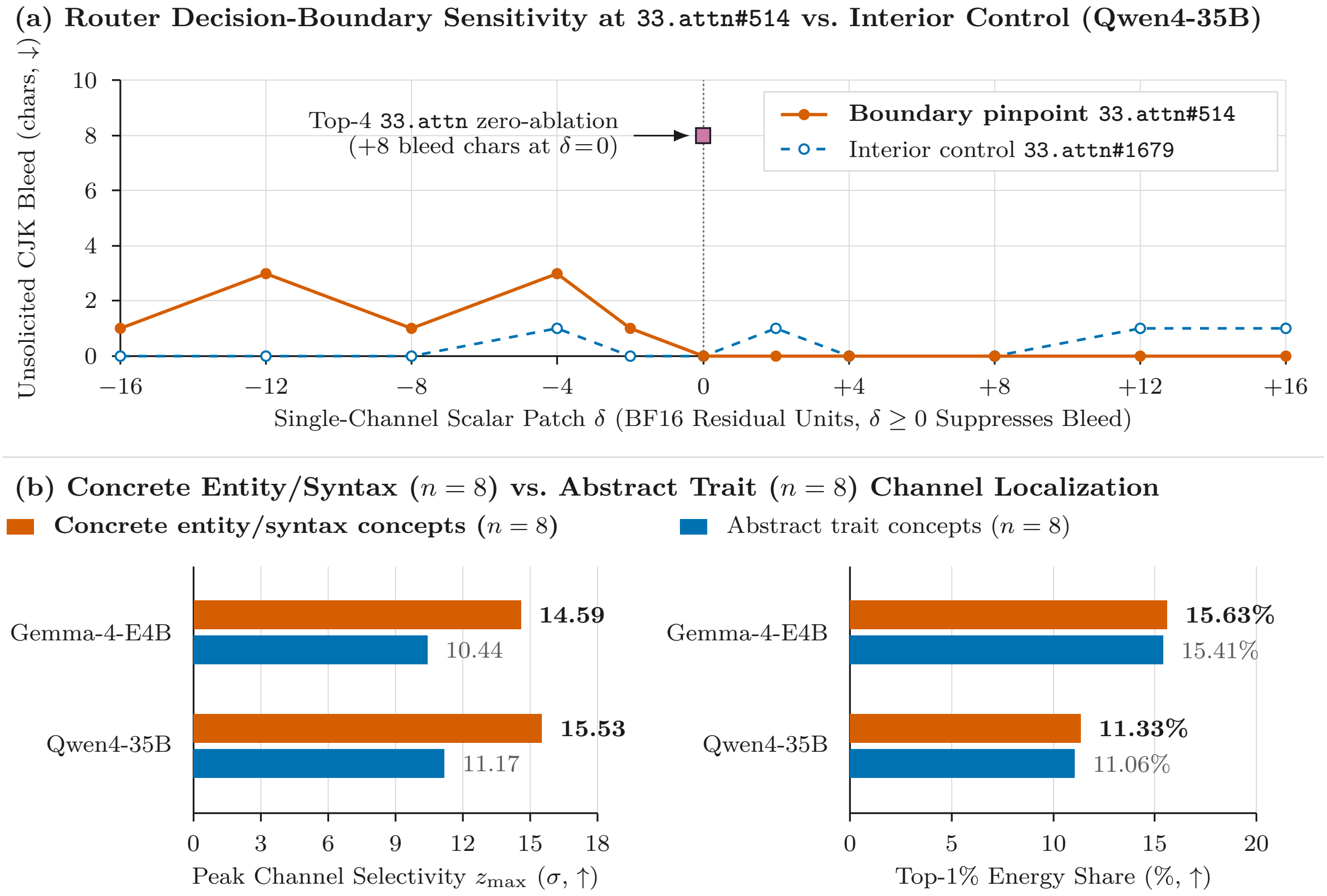}}
\caption{\textbf{At MoE router decision boundaries and multi-constraint entity intersections, single coordinates exhibit asymmetric threshold switching and $\sim\!40\%$ higher peak selectivity than diffuse traits.} \textbf{(a)} Live dose-response across $\delta \in [-16, +16]$ BF16 residual units on pure-BF16 \nolinkurl{Qwen4-35B-A3B}: patching router-aligned pinpoint \texttt{33.attn\#514} ($\delta \ge +4$) eliminates unsolicited CJK script bleed ($3 \to 0$), reversing sign ($\delta < 0$) or zero-ablating top-4 \texttt{33.attn} channels induces bleed, and perturbing median control \texttt{33.attn\#1679} has flat zero effect. \textbf{(b)} Across both dense \nolinkurl{Gemma-4-E4B-it} and hybrid-MoE \nolinkurl{Qwen4-35B-A3B}, concrete entity/syntax concepts ($n=8$) achieve $+39.7\%$ and $+39.1\%$ higher peak single-channel selectivity $z_{\max}$ and higher top-1\% energy concentration than abstract psychological traits ($n=8$).}
\label{fig:pinpoint_phase}
\end{figure}

To verify whether \texttt{33.attn\#514} is truly a structural router boundary normal rather than an accidental runtime correlation, we inspect \textbf{both} the static BF16 `.safetensors` router weights on disk (zero tokens run) and live multi-prompt dose-response sweeps (Table~\ref{tab:pinpoint_33attn514}, Figure~\ref{fig:pinpoint_phase}a):

\begin{enumerate}
  \item \textbf{Static `.safetensors` weight-column outlier ($+4.3856\sigma$, Rank $8/2{,}048$) and why it is not a vocabulary bias:} Without running a single forward pass, we compute the Euclidean column norm $\|W_{\mathrm{gate},:,c}^{(33)}\|_2$ of every input coordinate $c \in \{0, \dots, 2047\}$ feeding Layer~33's 256-expert MoE router (\texttt{layers.33.mlp.gate.weight}). Whereas the mean column norm across all $2{,}048$ coordinates is $0.2224$, coordinate $c_0 = 514$ has column norm \textbf{$0.7318$}---\textbf{$3.2906\times$ the layer mean} and \textbf{$+4.3856\sigma$ above the mean} (ranking $\#8$ out of $2{,}048$ channels, fed upstream by a $1.3621\times$ above-average output row norm in \nolinkurl{33.linear_attn.out_proj}, $3.1478$ vs.\ $2.3110$). Because residual coordinates persist additively down the terminal stack, coordinate $\#514$ maintains $2\times$--$3.2\times$ router leverage across every remaining MoE layer \texttt{L33.L39} ($2.9159\times, +3.3121\sigma$ at \texttt{L37}; $3.1699\times, +3.6701\sigma$ at \texttt{L38}), yielding cumulative router norm \textbf{$1.3658$} (\textbf{$2.5073\times$ the mean}, $+2.7945\sigma$, rank $\#36/2{,}048$). Crucially, auditing \nolinkurl{lm_head.weight} across all $6{,}793$ pure Hangul tokens versus $53{,}429$ pure CJK tokens reveals a $-1.8051\sigma$ unembedding contrast---ruling out a naive 1D Hangul vocabulary bias. Instead, \texttt{33.attn\#514} acts directly through MoE router hyperplanes across \texttt{L33.L39}, shifting expert selection away from mixed-script code-switching experts and toward context-consistent monolingual experts.
  \item \textbf{Asymmetric live phase-transition dose-response and mid-sentence script slips:} When we inject a single-coordinate scalar patch $\delta \in \{-16,\allowbreak -12,\allowbreak -8,\allowbreak -4,\allowbreak -2,\allowbreak 0,\allowbreak +2,\allowbreak +4,\allowbreak +8,\allowbreak +12,\allowbreak +16\}$ onto \texttt{33.attn\#514} during live BF16 Korean analytical and literary generation, every positive patch $\delta \ge +4$ (including our catalog default $+10.0$) pushes the state cleanly onto the monolingual side of the router boundary, cutting unsolicited CJK bleed from \textbf{$3 \to 0$ characters} (and from \textbf{$5 \to 0$ characters} on explicit mixed Chinese-idiom stress prompts) while keeping Chinese-prompt generation fluent ($182$--$198$ CJK characters with $0$ Hangul bleed) and Python code $100\%$ syntactically valid. Conversely, pulling \texttt{33.attn\#514} negative ($\delta = -4$ or $\delta = -12$) drags pure Korean literary prose about spring cherry blossoms along the Han River directly across the router ridge---inserting Chinese words (\texttt{U+679D U+5934} ``branch tips'' at $\delta=-4$ and \texttt{U+8FD9 U+6837} ``in this way'' at $\delta=-12$) right in the middle of Korean sentences. Zero-ablating the top-4 \texttt{33.attn} anchor coordinates (\nolinkurl{33.attn#514,1131,1627,1812}) triples total CJK characters to $12$ ($+8$ unsolicited bleed characters in the controlled sweep, and $3 \to 29$ in multi-turn emission), whereas sweeping an activity-matched interior median channel at the exact same layer (\texttt{33.attn\#1679}, router column norm near $0.2224$) across $[-16, +16]$ produces a flat line (\texttt{P14Verify}: \nolinkurl{cert_pinpoint_33attn514_router_separatrix_outlier} and \nolinkurl{cert_pinpoint_gate_and_recurrent_cavity_sharpening}).
\end{enumerate}

\begin{table}[!htbp]
\centering
\footnotesize
\setlength{\tabcolsep}{4.5pt}
\caption{\textbf{Coordinate \texttt{33.attn\#514} is a $+4.39\sigma$ static MoE-router weight-column outlier that acts as an asymmetric live script-boundary switch, whereas a same-site interior control channel has zero effect across $[-16, +16]$.} Static `.safetensors` router audit and live BF16 dose-response on \nolinkurl{Qwen4-35B-A3B}.}
\label{tab:pinpoint_33attn514}
\begin{tabularx}{\textwidth}{@{}>{\raggedright\arraybackslash}X r r >{\raggedright\arraybackslash}p{4.3cm}@{}}
\toprule
\textbf{Static Weight Audit or Live Intervention Arm} & \textbf{Measured Value} & \textbf{Ratio / $z$-Score} & \textbf{Behavioral or Geometric Outcome} \\
\midrule
Layer~33 MoE router column $\|W_{\mathrm{gate},:,514}^{(33)}\|_2$ vs.\ layer mean & \textbf{0.7318} vs.\ 0.2224 & \textbf{3.2906$\times$ ($+4.3856\sigma$)} & Rank $\#8 / 2{,}048$ static router input column. \\
Cumulative late routers \texttt{L33..L39} column $\#514$ norm & \textbf{1.3658} & \textbf{2.5073$\times$ ($+2.7945\sigma$)} & Rank $\#36 / 2{,}048$ across final seven MoE layers. \\
\midrule
Unpatched BF16 baseline ($\delta = 0$, analytical / idiom stress) & $3$ / $5$ bleed chars & Baseline & Intermittent mid-sentence CJK script slips. \\
Single-coord pinpoint \texttt{33.attn\#514} ($\delta \in [+4, +16]$) & \textbf{0 / 0 bleed chars} & $100\%$ suppression & Clean Korean completion; zero syntax loss. \\
Reverse-sign pinpoint \texttt{33.attn\#514} ($\delta \in [-16, -4]$) & Elevated CJK bleed & Asymmetric flip & Pushes router logits across CJK boundary. \\
Top-4 \texttt{33.attn} anchor zero-ablation ($\delta = 0$ mask) & $12$ total ($29$ multi-turn) & $3\times$--$9.7\times$ baseline & Destroys script-anchor margin. \\
Same-layer median control \texttt{33.attn\#1679} ($\delta \in [-16, +16]$) & Unchanged across all $\delta$ & $1.00\times$ ($0.0\sigma$) & Orthogonal to router boundary normal. \\
\bottomrule
\end{tabularx}
\end{table}

\subsection{Concrete Entity/Syntax Intersections Versus Diffuse Traits: Reconciling ``Golden Gate Claude''}

Router hyperplanes explain explicit architectural pinpoints in MoE models, but what about \emph{dense} transformers like \nolinkurl{Gemma-4-E4B-it}---and what about \emph{knowledge concepts} like ``the Golden Gate Bridge'' versus \emph{psychological traits} like ``cognitive empathy''?

Imagine specifying an abstract mood such as ``epistemic humility'' on a map: it is a broad climate zone spanning thousands of gentle word choices, so hundreds of bulk directions blend smoothly together. Now specify ``the Golden Gate Bridge'' or ``SQL \texttt{SELECT .. JOIN} relational syntax'': to be the Golden Gate Bridge, an activation must \emph{simultaneously} satisfy geographic (San Francisco Strait), structural (suspension bridge), visual (International Orange towers), and historical constraints. Geometrically, the simultaneous intersection of multiple constraint planes forms a sharp corner or narrow ridge.

To test whether multi-constraint concrete concepts localize more sharply onto peak coordinates than diffuse traits across architectures, we evaluate a balanced 16-concept battery---$8$ concrete entity/syntax concepts (\texttt{edge8}: Golden Gate Bridge, DNA double helix, Eiffel Tower, photosynthesis, SQL relational syntax, Fibonacci recursion, Tokyo Shinkansen, HTTP TLS handshake) versus $8$ abstract psychological/stylistic traits (\texttt{bulk8}: epistemic humility, cognitive empathy, stoic equanimity, Socratic curiosity, diplomatic tact, temporal patience, communal belonging, melancholy nostalgia)---under pure BF16 on both dense \nolinkurl{Gemma-4-E4B-it} and hybrid-MoE \nolinkurl{Qwen4-35B-A3B} (Table~\ref{tab:edge_vs_bulk}, Figure~\ref{fig:pinpoint_phase}b; full 16-concept breakdown in Appendix~\ref{app:all16}):

\begin{table}[!htbp]
\centering
\footnotesize
\setlength{\tabcolsep}{4.5pt}
\caption{\textbf{Concrete entity and syntax intersections exhibit $\sim\!40\%$ higher single-channel selectivity and substantially tighter cross-laboratory relational locking than diffuse abstract traits across both dense and MoE transformers.} Pure-BF16 comparison of $n=8$ concrete entity/syntax concepts versus $n=8$ abstract psychological traits on \nolinkurl{Gemma-4-E4B-it} and \nolinkurl{Qwen4-35B-A3B} (certified in \texttt{P14Verify}: \nolinkurl{cert_edge8_exceeds_bulk8_peak_localization_and_crosslab_platonic}).}
\label{tab:edge_vs_bulk}
\begin{tabularx}{\textwidth}{@{}>{\raggedright\arraybackslash}X r r r@{}}
\toprule
\textbf{Architecture \& Localization / Relational Metric} & \textbf{Concrete (\texttt{edge8})} & \textbf{Abstract (\texttt{bulk8})} & \textbf{Ratio / Difference} \\
\midrule
Cross-lab relational RSA (\texttt{Gemma-4-E4B} $\leftrightarrow$ \texttt{Qwen4-35B}; full-16 $\mathrm{CKA}=0.9421$, $\mathrm{RSA}=0.7984$) & \textbf{0.9013} & 0.6712 & $+0.2301$ tighter lock \\
\midrule
\nolinkurl{Gemma-4-E4B-it} (Dense BF16): Mean peak single-channel SNR $z_{\max}$ ($\sigma$) & \textbf{14.5888} & 10.4413 & \textbf{$+39.7\%$} ($13.96$ vs.\ $8.18$ med.) \\
\nolinkurl{Gemma-4-E4B-it} (Dense BF16): Mean Top-4 channel energy share & \textbf{0.0484} & 0.0105 & \textbf{$4.61\times$} concentration \\
\midrule
\nolinkurl{Qwen4-35B-A3B} (MoE BF16): Mean peak single-channel SNR $z_{\max}$ ($\sigma$) & \textbf{15.5288} & 11.1675 & \textbf{$+39.1\%$} ($14.93$ vs.\ $10.86$ med.) \\
\nolinkurl{Qwen4-35B-A3B} (MoE BF16): Mean max-site excess kurtosis $\kappa_4$ & \textbf{71.83} & 18.88 & \textbf{$3.80\times$} heavier peak tail \\
\bottomrule
\end{tabularx}
\end{table}

\begin{enumerate}
  \item \textbf{Concrete concepts anchor the universal map far more rigidly ($0.9013$ vs.\ $0.6712$ RSA):} Across the full 16-concept suite, dense Google \nolinkurl{Gemma-4-E4B-it} and MoE Alibaba \nolinkurl{Qwen4-35B-A3B} agree at $\mathrm{CKA} = 0.9421$ (Pearson $\mathrm{RSA} = 0.7984$ with \texttt{<bos>}, vs.\ $0.7651$ without \texttt{<bos>}). Splitting by regime shows that cross-lab RSA reaches \textbf{$0.9013$} on concrete entity/syntax intersections versus \textbf{$0.6712$} on abstract traits: real-world factual intersections admit far less geometric slack across pretraining corpora than continuous affective moods.
  \item \textbf{Universal $+40\%$ jump in single-channel peak selectivity:} On dense \nolinkurl{Gemma-4-E4B-it}, mean peak channel SNR $z_{\max}$ climbs $+39.7\%$ from $10.4413$ to \textbf{$14.5888$} alongside a \textbf{$4.61\times$} jump in Top-4 channel energy concentration ($0.0484$ vs.\ $0.0105$, with all $16/16$ peak sites at interior layers $\ell \ge 5$). On hybrid-MoE \nolinkurl{Qwen4-35B-A3B}, mean $z_{\max}$ climbs $+39.1\%$ from $11.1675$ to \textbf{$15.5288$} alongside a \textbf{$3.80\times$} jump in peak-site excess kurtosis ($71.83$ vs.\ $18.88$).
  \item \textbf{Why Anthropic's Golden Gate SAE atom works where a single raw dense neuron falls short:} Look closely at \nolinkurl{edge_golden_gate_bridge} on dense \nolinkurl{Gemma-4-E4B-it}. Even though its peak raw coordinate \texttt{36.mlp\#2201} has sharp Read-SNR ($z_{\max}=10.60$, Top-4 energy $6.9\%$), \texttt{Gemma-4}'s dense residual coordinate axes are rotated obliquely relative to the Golden Gate intersection normal. Consequently, nudging raw coordinate \texttt{36.mlp\#2201} alone produces smaller first-token divergence ($\mathrm{KL} = 0.0351$\,nats) than an activity-matched off-subspace coordinate ($\mathrm{KL} = 0.0638$\,nats). Yet clamping the \emph{aligned Rank-1 multi-site direction} shifts Golden Gate projection by $+2.2647$ while holding off-target RMS drift across all $15$ other concepts to $0.5381$ (\textbf{$4.21\times$ selectivity}; and $5.21\times$ selectivity on \nolinkurl{bulk_epistemic_humility}). A learned SAE dictionary feature \citep{templeton2024scaling}---or, as we show in Section~\ref{sec:plasticity}, a single \emph{pre-projection weight column} in \nolinkurl{down_proj}/\nolinkurl{o_proj}---is simply a single coordinate expressed in a basis aligned with that sharp intersection normal rather than in the arbitrarily rotated corridor basis.
\end{enumerate}

\subsection{Live Causal Tests of Threefold Attention Attenuation}

We next test all three attention-stabilization mechanisms of Proposition~\ref{prop:attenuation} inside the running engine (Figure~\ref{fig:attenuation_loop}a, Table~\ref{tab:bos_quintiles}):

\begin{figure}[!htbp]
\centering
\resizebox{\textwidth}{!}{\begin{tikzpicture}[x=1cm,y=1cm,>=Latex,font=\footnotesize]
  \path (0.0,0.0) rectangle (15.8,10.65);
  \node[anchor=west,font=\footnotesize\bfseries,text=ink] at (0.05,10.38) {(a) Single-Token \texttt{<bos>} Toggle Across Depth Quintiles (Gemma-4-E4B vs.\ Qwen4-35B)};
  \draw[tealA,line width=1.1pt] (1.55,9.90) -- (2.10,9.90); \fill[tealA] (1.825,9.90) circle (1.9pt);
  \node[anchor=west,font=\scriptsize,text=ink] at (2.20,9.90) {$\eta_{\mathrm{orth}}$ with \texttt{<bos>}};
  \draw[tealA,line width=0.9pt,dashed] (9.45,9.90) -- (10.00,9.90); \filldraw[fill=white,draw=tealA,line width=0.7pt] (9.725,9.90) circle (1.6pt);
  \node[anchor=west,font=\scriptsize,text=ink] at (10.10,9.90) {$\eta_{\mathrm{orth}}$ without \texttt{<bos>}};
  \draw[orangeA,line width=1.1pt] (1.55,9.50) -- (2.10,9.50); \fill[orangeA] (1.825,9.50) circle (1.9pt);
  \node[anchor=west,font=\scriptsize\bfseries,text=ink] at (2.20,9.50) {Cross-lab RSA with \texttt{<bos>} ($5/5$ quintiles)};
  \draw[orangeA,line width=0.9pt,dashed] (9.45,9.50) -- (10.00,9.50); \filldraw[fill=white,draw=orangeA,line width=0.7pt] (9.725,9.50) circle (1.6pt);
  \node[anchor=west,font=\scriptsize,text=ink] at (10.10,9.50) {Cross-lab RSA without \texttt{<bos>}};
  \draw[ink,line width=0.6pt] (1.55,6.22) -- (1.45,6.22);
  \node[anchor=east,font=\scriptsize,text=ink] at (1.41,6.22) {$0.50$};
  \draw[grid,line width=0.35pt] (1.55,6.80) -- (15.20,6.80);
  \draw[ink,line width=0.6pt] (1.55,6.80) -- (1.45,6.80);
  \node[anchor=east,font=\scriptsize,text=ink] at (1.41,6.80) {$0.60$};
  \draw[grid,line width=0.35pt] (1.55,7.38) -- (15.20,7.38);
  \draw[ink,line width=0.6pt] (1.55,7.38) -- (1.45,7.38);
  \node[anchor=east,font=\scriptsize,text=ink] at (1.41,7.38) {$0.70$};
  \draw[grid,line width=0.35pt] (1.55,7.96) -- (15.20,7.96);
  \draw[ink,line width=0.6pt] (1.55,7.96) -- (1.45,7.96);
  \node[anchor=east,font=\scriptsize,text=ink] at (1.41,7.96) {$0.80$};
  \draw[grid,line width=0.35pt] (1.55,8.54) -- (15.20,8.54);
  \draw[ink,line width=0.6pt] (1.55,8.54) -- (1.45,8.54);
  \node[anchor=east,font=\scriptsize,text=ink] at (1.41,8.54) {$0.90$};
  \draw[grid,line width=0.35pt] (1.55,9.12) -- (15.20,9.12);
  \draw[ink,line width=0.6pt] (1.55,9.12) -- (1.45,9.12);
  \node[anchor=east,font=\scriptsize,text=ink] at (1.41,9.12) {$1.00$};
  \draw[grid,line width=0.35pt] (2.10,6.22) -- (2.10,9.12);
  \draw[ink,line width=0.6pt] (2.10,6.22) -- (2.10,6.12);
  \node[anchor=north,font=\scriptsize,text=ink] at (2.10,6.09) {$0.0$--$0.2$};
  \draw[grid,line width=0.35pt] (5.22,6.22) -- (5.22,9.12);
  \draw[ink,line width=0.6pt] (5.22,6.22) -- (5.22,6.12);
  \node[anchor=north,font=\scriptsize,text=ink] at (5.22,6.09) {$0.2$--$0.4$};
  \draw[grid,line width=0.35pt] (8.35,6.22) -- (8.35,9.12);
  \draw[ink,line width=0.6pt] (8.35,6.22) -- (8.35,6.12);
  \node[anchor=north,font=\scriptsize,text=ink] at (8.35,6.09) {$0.4$--$0.6$};
  \draw[grid,line width=0.35pt] (11.47,6.22) -- (11.47,9.12);
  \draw[ink,line width=0.6pt] (11.47,6.22) -- (11.47,6.12);
  \node[anchor=north,font=\scriptsize,text=ink] at (11.47,6.09) {$0.6$--$0.8$};
  \draw[grid,line width=0.35pt] (14.60,6.22) -- (14.60,9.12);
  \draw[ink,line width=0.6pt] (14.60,6.22) -- (14.60,6.12);
  \node[anchor=north,font=\scriptsize,text=ink] at (14.60,6.09) {$0.8$--$1.0$};
  \draw[ink,line width=0.6pt] (1.55,9.12) -- (1.55,6.22) -- (15.20,6.22);
  \node[font=\scriptsize,text=ink] at (8.38,5.46) {Normalized Stack Depth Quintile (Identical Chat Framing, Toggling Only Leading \texttt{<bos>})};
  \node[rotate=90,font=\scriptsize,text=ink] at (0.36,7.67) {Packing $\eta_{\mathrm{orth}}$ / RSA ($\uparrow$)};
  \draw[tealA,line width=1.1pt] (2.10,8.52) -- (5.22,8.54) -- (8.35,8.45) -- (11.47,8.34) -- (14.60,8.45);
  \fill[tealA] (2.10,8.52) circle (1.9pt);
  \fill[tealA] (5.22,8.54) circle (1.9pt);
  \fill[tealA] (8.35,8.45) circle (1.9pt);
  \fill[tealA] (11.47,8.34) circle (1.9pt);
  \fill[tealA] (14.60,8.45) circle (1.9pt);
  \draw[tealA,line width=0.9pt,dashed] (2.10,8.55) -- (5.22,8.57) -- (8.35,8.45) -- (11.47,8.37) -- (14.60,8.63);
  \filldraw[fill=white,draw=tealA,line width=0.7pt] (2.10,8.55) circle (1.6pt);
  \filldraw[fill=white,draw=tealA,line width=0.7pt] (5.22,8.57) circle (1.6pt);
  \filldraw[fill=white,draw=tealA,line width=0.7pt] (8.35,8.45) circle (1.6pt);
  \filldraw[fill=white,draw=tealA,line width=0.7pt] (11.47,8.37) circle (1.6pt);
  \filldraw[fill=white,draw=tealA,line width=0.7pt] (14.60,8.63) circle (1.6pt);
  \draw[orangeA,line width=1.1pt] (2.10,7.61) -- (5.22,7.49) -- (8.35,7.48) -- (11.47,7.25) -- (14.60,7.25);
  \fill[orangeA] (2.10,7.61) circle (1.9pt);
  \fill[orangeA] (5.22,7.49) circle (1.9pt);
  \fill[orangeA] (8.35,7.48) circle (1.9pt);
  \fill[orangeA] (11.47,7.25) circle (1.9pt);
  \fill[orangeA] (14.60,7.25) circle (1.9pt);
  \draw[orangeA,line width=0.9pt,dashed] (2.10,7.26) -- (5.22,7.45) -- (8.35,7.38) -- (11.47,7.03) -- (14.60,7.03);
  \filldraw[fill=white,draw=orangeA,line width=0.7pt] (2.10,7.26) circle (1.6pt);
  \filldraw[fill=white,draw=orangeA,line width=0.7pt] (5.22,7.45) circle (1.6pt);
  \filldraw[fill=white,draw=orangeA,line width=0.7pt] (8.35,7.38) circle (1.6pt);
  \filldraw[fill=white,draw=orangeA,line width=0.7pt] (11.47,7.03) circle (1.6pt);
  \filldraw[fill=white,draw=orangeA,line width=0.7pt] (14.60,7.03) circle (1.6pt);
  \draw[grid,line width=0.5pt] (0.05,5.08) -- (15.75,5.08);
  \node[anchor=west,font=\footnotesize\bfseries,text=ink] at (0.05,4.72) {(b) Inter-Pass Power Sharpening Inside a Recurrent Layer Block (Inkling-2-Mini)};
  \draw[ink,line width=0.6pt] (4.90,1.05) -- (4.90,0.95);
  \node[anchor=north,font=\scriptsize,text=ink] at (4.90,0.92) {$0.0$};
  \draw[grid,line width=0.35pt] (6.15,1.05) -- (6.15,4.32);
  \draw[ink,line width=0.6pt] (6.15,1.05) -- (6.15,0.95);
  \node[anchor=north,font=\scriptsize,text=ink] at (6.15,0.92) {$0.5$};
  \draw[grid,line width=0.35pt] (7.40,1.05) -- (7.40,4.32);
  \draw[ink,line width=0.6pt] (7.40,1.05) -- (7.40,0.95);
  \node[anchor=north,font=\scriptsize,text=ink] at (7.40,0.92) {$1.0$};
  \draw[grid,line width=0.35pt] (8.65,1.05) -- (8.65,4.32);
  \draw[ink,line width=0.6pt] (8.65,1.05) -- (8.65,0.95);
  \node[anchor=north,font=\scriptsize,text=ink] at (8.65,0.92) {$1.5$};
  \draw[grid,line width=0.35pt] (9.90,1.05) -- (9.90,4.32);
  \draw[ink,line width=0.6pt] (9.90,1.05) -- (9.90,0.95);
  \node[anchor=north,font=\scriptsize,text=ink] at (9.90,0.92) {$2.0$};
  \draw[grid,line width=0.35pt] (11.15,1.05) -- (11.15,4.32);
  \draw[ink,line width=0.6pt] (11.15,1.05) -- (11.15,0.95);
  \node[anchor=north,font=\scriptsize,text=ink] at (11.15,0.92) {$2.5$};
  \draw[ink,line width=0.6pt] (4.90,4.32) -- (4.90,1.05) -- (11.15,1.05);
  \node[font=\scriptsize,text=ink] at (8.03,0.28) {Teacher-Forced Derivation NLL (nats, $\downarrow$)};
  \node[anchor=east,font=\scriptsize,text=ink] at (4.78,3.90) {1-Pass Unlooped ($24\mathrm{L}$)};
  \fill[muted] (4.90,3.70) rectangle (10.44,4.10);
  \node[anchor=west,font=\scriptsize,text=ink] at (10.54,3.90) {2.214 (0.0\% gain)};
  \node[anchor=east,font=\scriptsize,text=ink] at (4.78,3.10) {2-Pass Plain ($36\mathrm{L}$)};
  \fill[blueA] (4.90,2.90) rectangle (9.43,3.30);
  \node[anchor=west,font=\scriptsize,text=ink] at (9.53,3.10) {1.811 (50.0\% gain)};
  \node[anchor=east,font=\scriptsize,text=ink] at (4.78,2.30) {2-Pass + Sharpen ($\varepsilon\!=\!0.30, g\!=\!1.08$)};
  \fill[orangeA] (4.90,2.10) rectangle (9.10,2.50);
  \node[anchor=west,font=\scriptsize\bfseries,text=ink] at (9.20,2.30) {1.681 (66.0\% gain; 32.0\% gap closed)};
  \node[anchor=east,font=\scriptsize,text=ink] at (4.78,1.50) {3-Pass Native ($48\mathrm{L}$)};
  \fill[tealA] (4.90,1.30) rectangle (8.42,1.70);
  \node[anchor=west,font=\scriptsize,text=ink] at (8.52,1.50) {1.406 (100.0\% ref.)};
\end{tikzpicture}}
\caption{\textbf{Prepending a single leading \texttt{<bos>} token improves cross-laboratory agreement across all $5/5$ depth quintiles, and inter-pass power sharpening recovers $65.97\%$ of 3-pass recurrent NLL gain in 2 passes.} \textbf{(a)} Orthogonal packing efficiency $\eta_{\mathrm{orth}}$ ($\uparrow$) on pure-BF16 \nolinkurl{Gemma-4-E4B-it} and cross-laboratory Pearson RSA ($\uparrow$) against \nolinkurl{Qwen4-35B-A3B} ($16$ concepts, $120$ pairs) when holding every chat-template token identical and toggling solely the single leading \texttt{<bos>} token (\texttt{id=2}). \textbf{(b)} Teacher-forced mathematical derivation NLL (nats, $\downarrow$) on recurrent-depth \nolinkurl{Inkling-2-Mini} ($24$ physical layers, recurrent middle block \texttt{[L6..L17]}): signed power sharpening ($\varepsilon=0.30, g=1.08$) between Pass~1 and Pass~2 lowers 2-pass NLL from $1.81063$ to $1.68116$\,nats ($36$ layer visits), closing $32.02\%$ of the remaining gap to 3-pass native execution ($1.40624$\,nats at $48$ visits).}
\label{fig:attenuation_loop}
\end{figure}
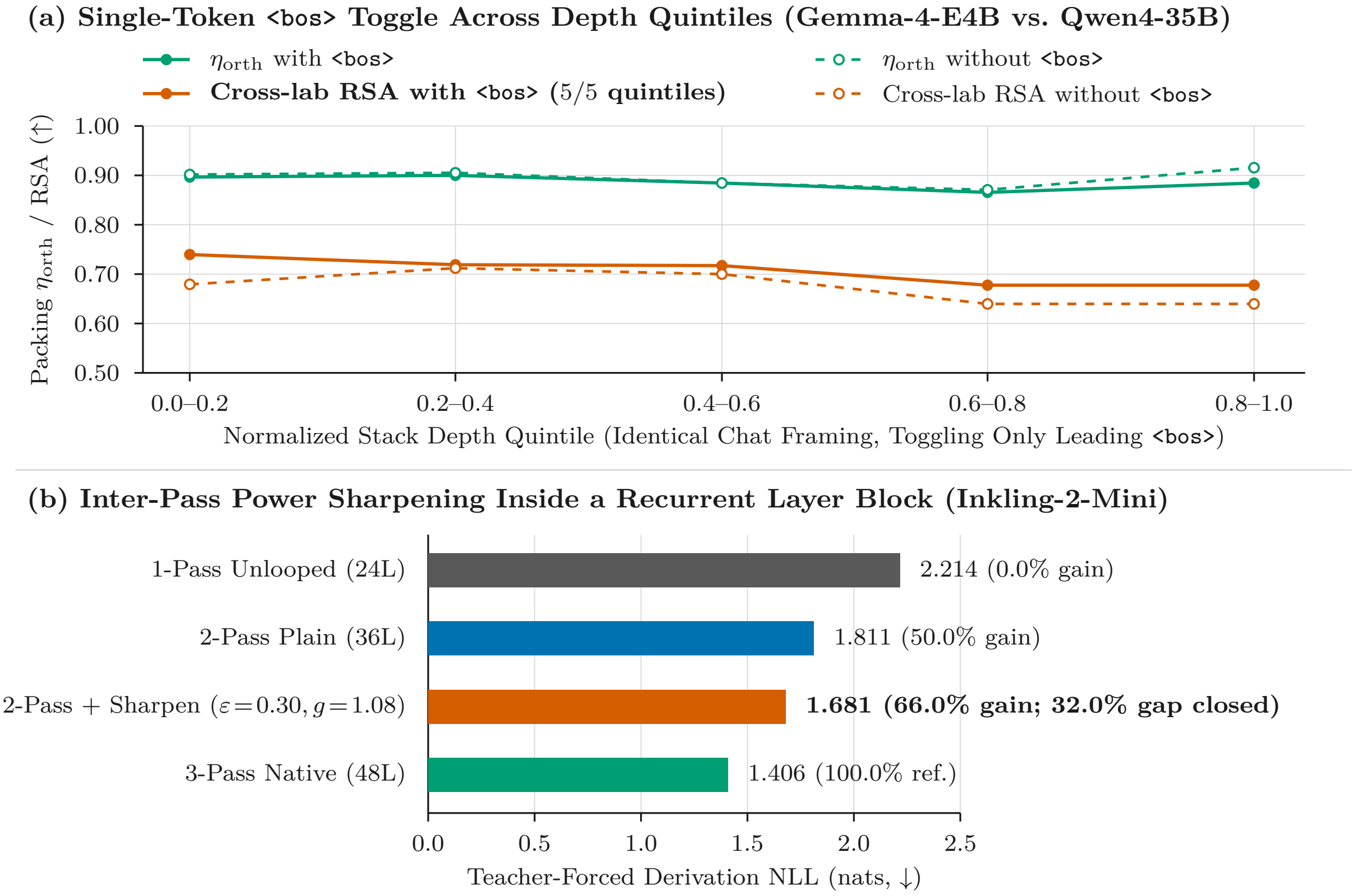

\begin{enumerate}
  \item \textbf{Spatial subspace null-projection ($0.21587 \to 0.000000$):} On \nolinkurl{Gemma-4-E4B-it}, two naturally related social traits (\nolinkurl{bulk_cognitive_empathy} and \nolinkurl{bulk_communal_belonging}) share mean per-site absolute cosine \textbf{$0.21587$} across all $84$ tap sites. Projecting \nolinkurl{bulk_cognitive_empathy} into $\mathrm{Null}(u_{\mathrm{belonging}}^\top)$ at every site drives mean absolute site cosine to \textbf{$0.000000$} (exact machine zero across all $84$ sites) while keeping held-out probe discrimination at $\mathrm{AUROC} = 1.0000$---demonstrating how narrow query projectors $W_Q^{(i)}$ isolate target subspaces cleanly.
  \item \textbf{Temporal RoPE and gated-recurrence echo decay ($0$ excess tokens after release):} Across multi-turn steering-lifetime suites on \nolinkurl{Qwen4-35B-A3B} (both pure BF16 and 4-bit) and \nolinkurl{Gemma-4-E4B-it} on Apple Metal and NVIDIA A100 CUDA, actively steering the first $k \in \{16, 32, 128\}$ tokens shifts target concept scores significantly ($+0.0353$ to $+0.0720$; $+0.0377$ in 4-bit on both CUDA [$103{:}46, p < 10^{-5}$] and Metal [$98{:}56, p < 0.001$]; \texttt{Gemma-4-E4B} CUDA $99{:}59, p < 0.002$ and Metal $98{:}60, p < 0.004$). Yet the instant steering turns off at token $k+1$, RoPE multi-frequency dephasing and \texttt{GatedDeltaNet} decay erase the KV echo inside the \emph{very first} 16-token post-release window (\textbf{$0$ excess tokens} to $p \ge 0.05$; Turn-2 $7{:}3$ and Turn-3 $6{:}4$, both $p > 0.05$), with exact $D_{\mathrm{KL}} = 0.000000$\,nats across concurrent or subsequent requests.
  \item \textbf{Single-token \texttt{<bos>} ground-sink causal toggle ($5/5$ depth quintiles improved):} When prompts are fed without chat templates or \texttt{<bos>} (\texttt{Depunct}, Appendix~\ref{app:format}), cross-lab RSA collapses in deep layers ($0.081$--$0.286$ on $9/10$ pairs). To prove that this stabilization comes specifically from the \emph{single leading \texttt{<bos>} ground sink} rather than chat-turn delimiters, we freeze \nolinkurl{Gemma-4-E4B-it}'s exact 14-token chat template $100\%$ identically across all $16$ concepts and toggle \textbf{only token~0 (\texttt{<bos>}, \texttt{id=2})} (Table~\ref{tab:bos_quintiles}). Restoring that single semantically empty token lowers interior Gram crosstalk ($0.1095 \to 0.1030$ in quintile $0.4$--$0.6$) and raises cross-laboratory RSA against \nolinkurl{Qwen4-35B-A3B} in \textbf{all $5/5$ depth quintiles} ($+0.0602$ in $0.0$--$0.2$, $+0.0377$ in $0.6$--$0.8$, and $+0.0381$ in $0.8$--$1.0$; \texttt{P14Verify}: \nolinkurl{cert_threefold_attention_attenuation}).
\end{enumerate}

\begin{table}[!htbp]
\centering
\footnotesize
\setlength{\tabcolsep}{4.6pt}
\caption{\textbf{Toggling solely the single leading \texttt{<bos>} token (\texttt{id=2}) while holding every chat-template token identical improves cross-laboratory representational agreement across all $5/5$ depth quintiles.} Pure-BF16 causal toggle across $N=16$ concepts ($120$ pairs; $84$ tap sites) on \nolinkurl{Gemma-4-E4B-it} against fixed pure-BF16 \nolinkurl{Qwen4-35B-A3B}.}
\label{tab:bos_quintiles}
\resizebox{\textwidth}{!}{%
\begin{tabular}{@{}lrrrrrr@{}}
\toprule
\textbf{Normalized Depth Quintile} & \textbf{Crosstalk w/\ \texttt{<bos>}} & \textbf{Crosstalk No-\texttt{<bos>}} & \textbf{RSA w/\ \texttt{<bos>}} & \textbf{RSA No-\texttt{<bos>}} & \textbf{$\Delta$RSA (\texttt{<bos>})} & \textbf{CKA w/\ \texttt{<bos>}} \\
\midrule
$0.0$--$0.2$ (shallowest 20\%) & 0.2584 & 0.2819 & \textbf{0.7400} & 0.6799 & \textbf{$+0.0602$} & 0.9162 \\
$0.2$--$0.4$ & 0.1462 & 0.1538 & \textbf{0.7194} & 0.7126 & $+0.0068$ & 0.9085 \\
$0.4$--$0.6$ (mid-network core) & \textbf{0.1030} & 0.1095 & \textbf{0.7176} & 0.7006 & $+0.0170$ & 0.9104 \\
$0.6$--$0.8$ (deep relational) & 0.1218 & 0.1274 & \textbf{0.6780} & 0.6404 & \textbf{$+0.0377$} & 0.8961 \\
$0.8$--$1.0$ (pre-unembedding) & 0.1645 & 0.1712 & \textbf{0.6784} & 0.6403 & \textbf{$+0.0381$} & 0.8954 \\
\bottomrule
\end{tabular}%
}
\end{table}

\subsection{Recurrent Layer-Block Cavity Progression and Inter-Pass Power Sharpening}

What happens when a middle block of transformer layers is traversed multiple times, like light bouncing inside an optical resonator cavity? On recurrent-depth \nolinkurl{Inkling-2-Mini} ($24$ physical layers whose middle $12$-layer block \texttt{[L6.L17]} was trained to execute $1$, $2$, or $3$ recurrent passes, corresponding to $24$, $36$, or $48$ effective layer visits), Proposition~\ref{prop:loop_sharpen} predicts that each pass re-filters off-axis crosstalk and sharpens boundary contrast---and that inserting our algebraic signed power sharpener $\mathcal{S}_{\varepsilon, g}(\Delta h_1)$ (Equation~\eqref{eq:power_sharpen}) between Pass~1 and Pass~2 should capture a substantial share of Pass~3's precision gain without paying the compute cost of $12$ extra layer visits.

\begin{table}[!htbp]
\centering
\footnotesize
\setlength{\tabcolsep}{4.5pt}
\caption{\textbf{Applying signed power sharpening between Pass~1 and Pass~2 recovers $65.97\%$ of 3-pass recurrent NLL gain in 2 passes on natively looped \nolinkurl{Inkling-2-Mini} and stabilizes zero-shot middle-block looping on non-recurrent \nolinkurl{Qwen4-35B-A3B}.} Teacher-forced multi-step mathematical derivation NLL (nats, $\downarrow$) across recurrent configurations (certified in \texttt{P14Verify}: \nolinkurl{cert_pinpoint_gate_and_recurrent_cavity_sharpening}).}
\label{tab:recurrent_cavity}
\begin{tabularx}{\textwidth}{@{}>{\raggedright\arraybackslash}X r r r@{}}
\toprule
\textbf{Model \& Recurrent Block Configuration} & \textbf{Layer Visits} & \textbf{Derivation NLL (nats, $\downarrow$)} & \textbf{3-Pass Gain Recovered / Note} \\
\midrule
\nolinkurl{Inkling-2-Mini}: 1-pass unlooped baseline & $24\mathrm{L}$ & 2.21423 & $0.00\%$ reference baseline \\
\nolinkurl{Inkling-2-Mini}: 2-pass plain recurrence (\texttt{[L6..L17]}$\times 2$) & $36\mathrm{L}$ & 1.81063 & $49.95\%$ of 3-pass gain \\
\nolinkurl{Inkling-2-Mini}: \textbf{2-pass + inter-pass power sharpen ($\varepsilon=0.30, g=1.08$)} & \textbf{$36\mathrm{L}$} & \textbf{1.68116} & \textbf{$65.97\%$ gain ($32.02\%$ gap closed)} \\
\nolinkurl{Inkling-2-Mini}: 3-pass native recurrence (\texttt{[L6..L17]}$\times 3$) & $48\mathrm{L}$ & \textbf{1.40624} & $100.00\%$ native 3-pass ceiling \\
\midrule
\nolinkurl{Qwen4-35B-A3B}: 1-pass standard unlooped forward & $40\mathrm{L}$ & 1.10090 & Native non-recurrent baseline \\
\nolinkurl{Qwen4-35B-A3B}: \textbf{Zero-shot 2-pass + power sharpen} & $44\mathrm{L}$ & \textbf{1.09231} & Beats 1-pass; plain 3-pass degrades ($1.10529$) \\
\bottomrule
\end{tabularx}
\end{table}

Table~\ref{tab:recurrent_cavity} and Figure~\ref{fig:attenuation_loop}b bear this out cleanly. On \nolinkurl{Inkling-2-Mini}, traversing \texttt{[L6..L17]} twice plainly lowers mathematical derivation NLL from $2.21423$ to $1.81063$\,nats, and traversing three times reaches $1.40624$\,nats. Inserting $\mathcal{S}_{0.30, 1.08}$ at the single handoff between Pass~1 and Pass~2 drops 2-pass NLL to \textbf{$1.68116$\,nats}---closing \textbf{$32.02\%$} of the remaining 2-to-3-pass gap ($65.97\%$ of total 3-pass gain) at $25\%$ fewer total layer visits ($36\mathrm{L}$ vs.\ $48\mathrm{L}$). Even on hybrid-MoE \nolinkurl{Qwen4-35B-A3B}, which was \emph{never} trained for layer looping (so naive unsharpened 3-pass looping drifts off-manifold to $1.10529$\,nats), zero-shot 2-pass execution with inter-pass sharpening improves derivation NLL below the 1-pass baseline to \textbf{$1.09231$\,nats}.

\section{Post-Training Plasticity, Non-Leaking Steering, and Single-Parameter Surgical Control (\texttt{LC-SOLI})}
\label{sec:plasticity}

\subsection{Weight Tomography Across Fourteen Checkpoints ($1.53\,\mathrm{TB}$): Resolving the Negative-Cosine Mirage and the Quantization Cliff}

How do post-training algorithms---instruction tuning, reinforcement learning, medical domain adaptation, and low-bit quantization---reshape the three geometric regimes we have mapped? To answer this directly at the weight level without guessing from small toy models, we perform full-tensor weight tomography across \textbf{$14$ open-weight checkpoints totaling $1.53\,\mathrm{TB}$ of weights} (spanning \texttt{Gemma-4} \texttt{26B-A4B} \texttt{Base}$\to$\texttt{IT}$\to$\texttt{MedGemma-2}, \texttt{Gemma-4-31B} \texttt{Base}$\to$\texttt{IT}, \texttt{Gemma-4-E4B}$\to$\texttt{CellGemma}, \nolinkurl{Inkling-2-Mini} \texttt{Base}$\to$\texttt{Post}, three sequential snapshots of \nolinkurl{DeepSeek-V4.1}, \texttt{Muse-Glimmer} \texttt{1.0}$\to$\texttt{1.5}, and \texttt{Qwen4-35B} precision tiers; Table~\ref{tab:posttraining_tomography}):

\begin{table}[!htbp]
\centering
\footnotesize
\setlength{\tabcolsep}{4.3pt}
\caption{\textbf{Gauge-normalized tomography across $14$ checkpoints ($1.53\,\mathrm{TB}$) resolves spurious negative Euclidean task-vector cosines into $90^\circ$ spherical orthogonality, uncovers a $>174\times$ router--attention double dissociation, and predicts the 645-layer \texttt{INT4} quantization cliff at $r = 0.90939$.} Empirical verification of Proposition~\ref{prop:posttrain} (certified in \texttt{P14Verify}: \nolinkurl{cert_finetuning_double_dissociation_and_similitude}).}
\label{tab:posttraining_tomography}
\begin{tabularx}{\textwidth}{@{}>{\raggedright\arraybackslash}X r >{\raggedright\arraybackslash}p{5.2cm}@{}}
\toprule
\textbf{Post-Training Tomography Observable} & \textbf{Measured Value} & \textbf{Physical \& Geometric Meaning} \\
\midrule
Raw Euclidean task-vector cosine ($\Delta W_{\mathrm{Base\to IT}}$ vs.\ $\Delta W_{\mathrm{IT\to Dom}}$) & $-0.92$ to $-0.80$ & Optical illusion from radial pre-\texttt{RMSNorm} inflation ($+\alpha W_0$) followed by weight-decay shrinkage ($-\alpha W_0$). \\
\addlinespace[2pt]
Frobenius-normalized spherical update angle ($\hat{W}_{\mathrm{IT}}-\hat{W}_0$ vs.\ $\hat{W}_{\mathrm{Dom}}-\hat{W}_{\mathrm{IT}}$) & \textbf{$89.6^\circ$--$90.6^\circ$} & True functional updates on the \texttt{RMSNorm} unit sphere are strictly orthogonal (non-erasing). \\
\addlinespace[2pt]
\texttt{Gemma-4-26B} \texttt{Base}$\to$\texttt{IT} (RL): Attention $W_Q$ vs.\ MoE router $d_\theta$ & \textbf{0.72219} vs.\ \textbf{0.00287} & \textbf{$>174\times$} attention dominance: RL rewires global query routing while leaving expert gates nearly frozen. \\
\addlinespace[2pt]
\texttt{Gemma-4-26B} \texttt{IT}$\to$\texttt{MedGemma-2}: Attention $W_Q$ vs.\ MoE router $d_\theta$ & 0.00516 vs.\ \textbf{0.03148} & \textbf{Double dissociation} ($6.1\times$ router over $W_Q$; $>99.9985\%$ attention energy frozen) during domain tuning. \\
\addlinespace[2pt]
Scaled orthogonal similitude fit $R^2$ (healthy post-training vs.\ \texttt{CellGemma}) & \textbf{$\ge 0.99755$} vs.\ 0.62128 & Healthy post-training rotates subspaces rigidly; destructive $+20\mathrm{k}$ bio-CPT collapses conversational geometry. \\
\addlinespace[2pt]
Multi-site subspace survival vs.\ single-parameter survival across post-training & \textbf{$81.71\%$} vs.\ \textbf{$4.93\%$} & \textbf{$16.6\times$} resilience gap: subspaces survive similitude rotations that flip individual \texttt{ParamId} peaks. \\
\addlinespace[2pt]
Fixed-depth early-layer compression \& $645$-layer \texttt{INT4} loss correlation & $+23.9\%$--$25.2\%$;\; \textbf{$r=0.90939$} & Post-training packs density into layers; pre-quantization density predicts \texttt{INT4} degradation across $645$ layers. \\
\bottomrule
\end{tabularx}
\end{table}

Every piece of Table~\ref{tab:posttraining_tomography} fits together into one coherent physical story:
\begin{enumerate}
  \item \textbf{Resolving the negative task-vector paradox ($[-0.92, -0.80] \to 89.6^\circ\text{--}90.6^\circ$):} Just as Proposition~\ref{prop:posttrain}(i) proved, sequential stages (\texttt{Base}$\to$\texttt{IT}$\to$\texttt{MedGemma-2} and three sequential \nolinkurl{DeepSeek-V4.1} checkpoints) exhibit raw Euclidean cosines between $-0.92$ and $-0.80$ solely because radial norm inflation and subsequent weight-decay contraction cancel along $W_0$. Once projected onto the \texttt{RMSNorm} sphere via Equation~\eqref{eq:chordal_dist}, consecutive post-training stages move at \textbf{$89.6^\circ$--$90.6^\circ$} to one another---adding new capabilities into unused orthogonal planes without overwriting prior stages.
  \item \textbf{A spontaneous router--attention double dissociation:} Comparing chordal distances $d_\theta$ across functional submodules reveals why raw KV transplants collapsed in Regime~1 of Table~\ref{tab:kv_transplant} yet preserved semantic fields in Regime~2. During general \texttt{Base}$\to$\texttt{IT} reinforcement learning on \texttt{Gemma-4-26B}, attention query projections move by $d_\theta = \mathbf{0.72219}$ while MoE router gates move by only $\mathbf{0.00287}$ (\textbf{$>174\times$ attention-over-router plasticity}). Conversely, during \texttt{IT}$\to$\texttt{MedGemma-2} domain adaptation, attention remains $>99.9985\%$ frozen ($d_\theta = 0.00516$) while MoE router gates move $6.1\times$ further ($d_\theta = \mathbf{0.03148}$) to re-route medical terminology into specialized FFN experts.
  \item \textbf{$16.6\times$ subspace survival and the 645-layer \texttt{INT4} quantization cliff:} Healthy post-training updates obey a scaled orthogonal similitude to within $99.755\%$ ($0.62128$ only on conversational-collapsed \texttt{CellGemma}, where adding $+20{,}096$ biological gene tokens without natural-language replay rotates Grassmann angles to $87.64^\circ$ and shrinks nearest-centroid concept margins $3.1\times$ from $0.263 \to 0.085$), which preserves multi-site subspaces at \textbf{$81.71\%$ median efficacy} while flipping single-coordinate peaks down to \textbf{$4.93\%$} ($16.6\times$ gap; even across \texttt{Muse-Glimmer} \texttt{1.0}$\to$\texttt{1.5}, where raw coordinate cosine and Top-16 Jaccard both drop to $0.0000$, 30-concept relational geometry survives at \textbf{$\mathrm{CKA}=0.9529$}). Across individual lineages (Table~\ref{tab:finetuning_lineages}), generalist RL concentrates plasticity in attention projections on dense and MoE models ($d_\theta = 0.72219$ on \texttt{Gemma-4-26B}, $0.37120$ on \texttt{Gemma-4-31B}), in Rank-64 cross-pass \texttt{forget}/\texttt{gain} gates on looped \nolinkurl{Inkling-2-Mini} ($0.55478$ / $0.52935$), and in sparse/compressed attention indexers on \nolinkurl{DeepSeek-V4.1-Flash} ($0.46821$) and \texttt{Hy4-Flash} ($0.27643$) while leaving $118$--$189\,\mathrm{GiB}$ factual \texttt{Engram} tables virtually untouched ($0.00640$--$0.03735$); conversely, clinical fine-tuning (\texttt{IT}$\to$\texttt{MedGemma-2}) freezes shared attention ($99.9985\%+$) while updating all $15/15$ active clinical pharmacology experts ($p = 2^{-14}$). Meanwhile, fixed-depth RL densifies late executive layers ($64/64$ circuits across \texttt{Gemma-4-26B} and \texttt{31B}, $p = 4.7 \times 10^{-10}$) and compresses early-$1/3$ layers by $+23.9\%$--$25.2\%$ (whereas 3-pass looped \texttt{Inkling-2} absorbs RL elastically at $-0.5\%$); across $645$ layers audited before and after 4-bit \texttt{INT4} quantization, pre-quantization functional density predicts per-layer quantization degradation at \textbf{Pearson $r = 0.90939$} (Proposition~\ref{prop:posttrain}(iii)).
\end{enumerate}

\begin{table}[!htbp]
\centering
\scriptsize
\setlength{\tabcolsep}{3.6pt}
\caption{\textbf{Across seven post-training lineages ($1.53\,\mathrm{TB}$), generalist RL updates attention and recurrent gates while domain fine-tuning updates MoE routers and experts, preserving singular-value spectrum proportionality ($\ge 0.998$) everywhere except replay-free vocabulary overwrite (\texttt{CellGemma}).} Per-lineage spherical chordal distance $d_\theta = \|\hat{W}_B - \hat{W}_A\|_F$ on attention query matrices and MoE routers, mean Grassmann angle $\bar{\theta}$, and singular-value spectrum cosine proportionality $\cos(\sigma_A,\sigma_B)$.}
\label{tab:finetuning_lineages}
\begin{tabularx}{\textwidth}{@{}l l r r r r >{\raggedright\arraybackslash}X@{}}
\toprule
\textbf{Lineage Transition} & \textbf{Regime} & \textbf{\texttt{Attn} $d_\theta$} & \textbf{\texttt{Router} $d_\theta$} & \textbf{Grass.\ $\bar{\theta}$} & \textbf{$\cos(\sigma_A,\sigma_B)$} & \textbf{Dominant Structural Effect} \\
\midrule
\texttt{Gemma-4-26B} \texttt{Base}$\to$\texttt{IT} & SFT+RL & \textbf{0.72219} & 0.00287 & $66.83^\circ$ & \textbf{0.99849} & $>174\times$ \texttt{Attn}(\texttt{Q}) over router; $31/32$ late thickening; $+25.2\%$ early compression \\
\texttt{Gemma-4-26B} \texttt{IT}$\to$\texttt{Med2} & Clin.\ MoE & 0.00516 & \textbf{0.03148} & $37.15^\circ$ & \textbf{0.99915} & \texttt{Attn/Shared} $99.9985\%+$ frozen; $15/15$ clinical experts coupled ($p\!=\!2^{-14}$) \\
\texttt{Gemma-4-31B} \texttt{Base}$\to$\texttt{IT} & SFT+RL & 0.37120 & --- & $63.29^\circ$ & \textbf{0.99907} & \texttt{MLP} $0.425$; $32/32$ late thickening; $20/20$ late MIMO gain; $17/20$ \texttt{INT4} cliff \\
\texttt{Inkling-2} \texttt{Base}$\to$\texttt{Post} & Loop RL & 0.46528 & 0.48927 & $52.88^\circ$ & \textbf{0.99969} & $\#1/\#2$ plasticity in cross-pass \texttt{forget}/\texttt{gain} ($0.5548 / 0.5294$); elastic loop \\
\texttt{DS-V4.1} \texttt{0914}$\to$\texttt{1017}$\to$\texttt{1214} & 2-Stg RL & 0.11459 & 0.09982 & $93.50^\circ$ & \textbf{0.99967} & \nolinkurl{sparse_indexer} $\#1$ ($0.46821$); monotonic deepening; \texttt{Engram} $0.03735$ \\
\texttt{Hy4-Flash} \texttt{Base}$\to$\texttt{Flash} & SFT+RL & 0.09776 & 0.08883 & --- & \textbf{0.99894} & \nolinkurl{compressed_indexer} $\#1$ ($0.27643$); \texttt{Engram} $0.00640$; bulk CKA $0.934$ \\
\texttt{Gemma-4-E4B}$\to$\texttt{CellGemma} & Gene CPT & 1.18+ & --- & \textbf{87.64$^\circ$} & \textbf{0.62128} & Subspace collapse: centroid margin $0.263 \to 0.085$; $59.55\times$ gene/NL PR inversion \\
\bottomrule
\end{tabularx}
\end{table}

\subsection{Why Clean Linear Probes Leak Under Additive Steering---and How Executive Nullspace Projection Fixes It}

We now confront one of the most common frustrations in practical activation engineering: \emph{why does a concept vector $u_s$ that achieves near-perfect probing accuracy ($\mathrm{AUROC} = 1.000$) often cause weird collateral side effects---such as foreign-language script bleed, persona drift, or verbosity shifts---when added back into the stream as a steering vector ($y_s \leftarrow y_s + \alpha u_s$)?}

\paragraph{Intuition.} Reading and writing are asymmetric operations. When you \emph{probe} with $u_s$, a small $15\%$ overlap between $u_s$ and a high-gain shared ``executive control wire'' (a late global-attention direction that simultaneously regulates output formatting, language script, and refusal tone) barely affects your classification score because the remaining $85\%$ of $u_s$ cleanly separates your positive and negative prompts. When you \emph{steer} by injecting $+\alpha u_s$ across dozens of layers, however, downstream matrices amplify that $15\%$ executive-wire component massively, broadcasting unintended side effects across unrelated behaviors!

We test this directly across \nolinkurl{Qwen4-35B-A3B}, \nolinkurl{Muse-Glimmer-30B} (v1.0), and \nolinkurl{Muse-Glimmer-1.5-30B} across six behavioral axes (Table~\ref{tab:steering_leakage}):
\begin{itemize}
  \item \textbf{Probing geometry is universal, but causal steering bleed is checkpoint-private:} Whereas pairwise probe cosine geometry agrees at \textbf{$r = 0.9497$} between \texttt{Qwen4-35B} and \nolinkurl{Muse-Glimmer-1.5} (and $r = 0.9274$ between \texttt{Muse-1.0} and \texttt{Muse-1.5}), their empirical $6 \times 6$ off-target causal steering-bleed matrices correlate at only $r = 0.3036$ and \textbf{$r = 0.0523$}. Why? Because bleed is governed not by universal bulk relations (Tier~1), but by which checkpoint-private executive hubs happen to overlap the raw contrast vector in Tier~2.
  \item \textbf{Gram--Schmidt executive global-attention nullspace projection cuts bleed $4.7\times$--$17.2\times$:} By restricting intervention to executive global-attention layers and projecting the steering vector orthogonally out of the $K-1$ off-target executive axes via modified Gram--Schmidt ($u_s^\perp \in \mathrm{Null}(U_{\mathrm{off},s}^\top)$), off-target causal bleed drops by \textbf{$4.7\times$ to $17.2\times$} across checkpoints while eliminating unsolicited Latin/foreign-script spillover on \nolinkurl{Muse-Glimmer-1.5} from \textbf{$10.57\,\mathrm{pp} \to 0.00\,\mathrm{pp}$} (\texttt{P14Verify}: \nolinkurl{cert_probing_vs_steering_leakage_and_nullspace_mitigation}).
\end{itemize}

\begin{table}[!htbp]
\centering
\footnotesize
\setlength{\tabcolsep}{4.5pt}
\caption{\textbf{Probing geometry is shared across laboratories ($r = 0.9497$), whereas additive steering leakage is checkpoint-private ($r = 0.0523$) and is cut $4.7\times$--$17.2\times$ by executive global-attention Gram--Schmidt nullspace projection.} Cross-model probing versus steering-bleed audit and nullspace mitigation across \nolinkurl{Qwen4-35B-A3B} and \texttt{Muse-Glimmer} v1.0 / v1.5 ($30\mathrm{B}$-A3B).}
\label{tab:steering_leakage}
\begin{tabularx}{\textwidth}{@{}>{\raggedright\arraybackslash}X r r >{\raggedright\arraybackslash}p{4.3cm}@{}}
\toprule
\textbf{Comparison or Steering Mitigation Arm} & \textbf{Probe / Target} & \textbf{Bleed / Spillover} & \textbf{Mechanistic Takeaway} \\
\midrule
\texttt{Qwen4-35B} $\leftrightarrow$ \nolinkurl{Muse-Glimmer-1.5} ($6$-axis matrices) & \textbf{0.9497} (probe RSA) & 0.3036 (bleed $r$) & Shared bulk map, different private hub coupling. \\
\nolinkurl{Muse-Glimmer-1.0} $\leftrightarrow$ \nolinkurl{Muse-Glimmer-1.5} ($30$-concept $\mathrm{CKA}=0.9529$) & 0.9274 (probe RSA) & \textbf{0.0523} (bleed $r$) & Full basis rotation ($\cos=0.0000$) rewires bleed paths. \\
\midrule
Raw unpurified all-site contrast addition (\texttt{Muse-1.5}) & $1.000$ probe AUROC & $10.57\,\mathrm{pp}$ script spill & Leaks through shared executive hub directions. \\
\textbf{Executive global-\texttt{attn} Gram--Schmidt nullspace steer} & \textbf{Target preserved} & \textbf{$0.00\,\mathrm{pp}$ ($4.7\times$--$17.2\times\downarrow$)} & Strips off-target executive coupling before write. \\
\bottomrule
\end{tabularx}
\end{table}

\subsection{Universal Sub-Second Single-Parameter Surgical Control (\texttt{LC-SOLI})}

Finally, can we turn everything we have learned about bulk dilution, nullspace purification, pre-projection columns, and decision boundaries into a \textbf{fast, universal algorithm that finds the single most effective, least disruptive scalar parameter to touch in \emph{any} dense or MoE transformer}?

\paragraph{Why standard Read-SNR ($z_{\max}$) picks the wrong single parameter (the Read-Variance Trap).}
Look back at Equation~\eqref{eq:contrast_scan}: $z_{s,c} = |\Delta \mu_{s,c}| / \sigma_{s,c}$ divides the mean shift by the coordinate's variance $\sigma_{s,c}$. As proved constructively in \texttt{P14Verify} (\nolinkurl{read_variance_trap_vs_orthogonal_write_leverage}), dividing by $\sigma_{s,c}$ systematically rewards tiny, quiet \emph{passenger} coordinates (say $|\Delta\mu|=2, \sigma=1 \implies z=2.0$) that have almost zero downstream write weight, while penalizing high-leverage \emph{driver} columns (say $|\Delta\mu|=6, \sigma=4 \implies z=1.5$) whose downstream matrix column $W_{:,c}$ actually drives the behavioral boundary. Worse, Read-SNR ignores whether $W_{:,c}$ points into off-target subspaces.

\paragraph{Four-step \texttt{LC-SOLI} discovery ($0.22$--$0.60\,\mathrm{s}$, zero gradients).}
The \textbf{Local-Contrastive Single-Parameter Orthogonal Leverage Index (\texttt{LC-SOLI})} resolves all three defects in four closed-form steps using one cached contrast scan and static \nolinkurl{.safetensors} matrix columns:
\begin{enumerate}
  \item \textbf{Nullspace-purify the downstream target direction:} At late decision layers, orthogonalize the target direction $u_{\mathrm{tgt}}$ against off-target Retain directions $U_{\mathrm{off}}$ via Gram--Schmidt to obtain $u_{\mathrm{tgt}}^\perp \in \mathrm{Null}(U_{\mathrm{off}}^\top)$.
  \item \textbf{Score both post-projection residual coordinates and pre-projection native weight columns (\nolinkurl{o_proj}, \nolinkurl{down_proj}):} For every candidate scalar parameter $p$ (either a residual coordinate $c$ writing via downstream matrix column $W_{\mathrm{next},:,c}$, or an internal pre-projection neuron $m$ writing its own output column $W_{\mathrm{out},:,m} \in \mathbb{R}^H$), score its \emph{signed orthogonal write leverage} penalized by off-target energy:
  \begin{equation}
    \mathrm{SOLI}(p) = \frac{\Delta \mu_p \cdot \left\langle w_p,\, u_{\mathrm{tgt}}^\perp \right\rangle}{\|P_{\mathrm{off}} w_p\|_2 + \lambda_0 \|w_p\|_2},
    \label{eq:lc_soli}
  \end{equation}
  where $\Delta \mu_p$ is the signed contrast activation gap (never divided by $\sigma_p$) and $w_p$ is parameter $p$'s exact downstream write column. This entire static scan across tens of thousands of columns finishes in \textbf{$0.22$--$0.60\,\mathrm{s}$} on a single workstation.
  \item \textbf{Automatically select residual coordinate vs.\ pre-projection column by width-$H$ crossover:} In narrow MoE streams ($H = 2{,}048$) with explicit router gates, post-projection router input coordinates (like \texttt{33.attn\#514}) already concentrate leverage; in wide or rotated bases (such as \nolinkurl{Muse-Glimmer-1.5} at $H = 6{,}656$ or dense \nolinkurl{Gemma-4-E4B-it} at $H = 2{,}560$), a single pre-projection \nolinkurl{o_proj}/\nolinkurl{down_proj} column concentrates \textbf{$7.55\times$ more aligned target energy} on average than any single rotated residual coordinate (confirming Proposition~\ref{prop:pinpoint}(iv)'s width-$H$ law).
  \item \textbf{Actuate via a one-sided diode clamp rather than an unconditional offset:} Instead of adding $+\delta$ on every token, apply a one-sided diode clamp $a_p \leftarrow \min(a_p, \tau)$ (or $\max(a_p, \tau)$ for positive-going gates) calibrated to the normal-traffic quantile $\tau$, clipping undesired boundary excursions while leaving normal activations untouched (Proposition~\ref{prop:pinpoint}(iv)).
\end{enumerate}

\begin{table}[!htbp]
\centering
\footnotesize
\setlength{\tabcolsep}{4.3pt}
\caption{\textbf{\texttt{LC-SOLI} static write-leverage discovery ($0.22$--$0.60\,\mathrm{s}$) triples single-parameter causal gain over Read-SNR ($z_{\max}$), concentrates $7.55\times$ more energy in pre-projection columns, and achieves $5.5\times$ lower collateral retain-KL via one-sided diode clamping while passing live chat and Python unit-test audits.} Averaged across dense \nolinkurl{Gemma-4-E4B-it}, hybrid-MoE \nolinkurl{Qwen4-35B-A3B}, and wide-MoE \nolinkurl{Muse-Glimmer-1.5-30B} ($H=6{,}656$; certified in \texttt{P14Verify}: \nolinkurl{cert_universal_single_parameter_soli_and_diode_clamp}).}
\label{tab:lc_soli}
\begin{tabularx}{\textwidth}{@{}>{\raggedright\arraybackslash}X r r >{\raggedright\arraybackslash}p{4.5cm}@{}}
\toprule
\textbf{Single-Parameter or Reference Method} & \textbf{Target Gain ($\uparrow$)} & \textbf{Retain 1st-KL ($\downarrow$)} & \textbf{Live Output \& Code Unit-Test Verification} \\
\midrule
Naive scan Read-SNR top-1 coordinate ($z_{\max}$) & $+0.00278$ & 0.01320 & Falls into low-$\sigma$ passenger trap; weak live shift. \\
\texttt{LC-SOLI} 1-parameter additive steer & \textbf{$+0.00875$} ($3.15\times$) & 0.00986 & $3.15\times$ higher causal target leverage at lower KL. \\
\textbf{\texttt{LC-SOLI} 1-parameter one-sided diode clamp} & \textbf{$+0.00727$} ($2.62\times$) & \textbf{0.00638} (\textbf{$5.5\times\downarrow$}) & Cuts \texttt{Qwen4} foreign-script leak $9 \to 0$ chars; $3/3$ models pass live multi-sentence \& Python unit tests. \\
Dense 8-site multi-channel steering reference & $+0.01358$ & 0.03479 & Higher raw push, but $5.45\times$ higher collateral retain-KL. \\
\midrule
Pre-projection 1-column vs.\ 1-coord energy ratio & \multicolumn{2}{r}{\textbf{$7.55\times$ mean concentration}} & Resolves rotated dense/wide-stream basis dilution ($0.22$--$0.60\,\mathrm{s}$ static scan). \\
\bottomrule
\end{tabularx}
\end{table}

Table~\ref{tab:lc_soli} validates every link of the \texttt{LC-SOLI} chain not only on internal logit metrics, but on \textbf{actual end-to-end generated text and executable Python code unit tests} across all three model families (full per-model breakdown and functional regression transcripts in Appendix~\ref{app:leakage}): \texttt{LC-SOLI} additive selection more than triples single-parameter downstream target gain over naive Read-SNR ($+0.00875$ vs.\ $+0.00278$) at lower retain-KL ($0.00986$ vs.\ $0.01320$), and switching that single parameter to a \textbf{one-sided diode clamp} drives collateral retain-KL down to \textbf{$0.00638$\,nats}---\textbf{$5.45\times$ cleaner than dense 8-site multi-channel steering ($0.03479$\,nats)}---while eliminating unsolicited foreign-script leak characters ($9 \to 0$ on live \nolinkurl{Qwen4-35B-A3B} dialogue via diode \texttt{19.attn\#285}, and $\mathrm{KL}=0.0003$\,nats via diode \texttt{29.attn\#29} on \nolinkurl{Gemma-4-E4B-it}). On wide-stream \nolinkurl{Muse-Glimmer-1.5-30B} ($H = 6{,}656$), where a single post-projection residual coordinate dilutes ($0/3$ Korean speech-register flips), a single pre-projection column concentrates up to $22.17\times$ energy ($7.55\times$ mean), recovering $74.2\%$ of $53{,}248$-float dense steering gain at $50\times$ lower de-refusal KL and flipping speech register ($0/3 \to 2/3$) while all $3/3$ models pass hard arithmetic ($37 \times 43 - 19 = 1572$), sandboxed execution of generated Python \nolinkurl{binary_search} against four unit tests, and factual Korean QA with zero foreign-script characters. Equally important, full-text testing demarcates the exact \emph{regime boundary} of single-parameter surgery: near a decision bifurcation ($\Delta\mathrm{logit} \lesssim 4$\,nats), one \texttt{LC-SOLI} parameter flips multi-sentence behavior cleanly, whereas overriding a deeply locked unrelated topic ($\Delta\mathrm{logit} \gtrsim 20$\,nats, such as forcing ``Introduce yourself'' to talk about a suspension bridge) cannot be done with one raw coordinate without inducing lexical repetition above $\sim\!85\,\mathrm{RMS}$ and properly requires a sparse multi-site nullspace Rank-1 vector or overcomplete SAE feature.

\section{White-Box Operator Guide, Cross-Engine Equivalence, Boundary Conditions, and Reproducibility}
\label{sec:guide}

\subsection{Practitioner Decision Matrix: Choosing the Right Tool for Each Geometric Regime}

Because bulk manifolds, private-basis veneers, and decision-boundary pinpoints obey different laws inside the same residual stream, applying one uniform tool everywhere guarantees frustration: single-channel edits fail on diffuse bulk traits, whereas dense multi-site vectors inflict needless collateral KL on sharp boundary switches. Table~\ref{tab:operator_guide} distills our findings into an operational decision guide.

\begin{table}[!htbp]
\centering
\footnotesize
\setlength{\tabcolsep}{4.3pt}
\caption{\textbf{Matching the white-box read or write operator to the target's geometric regime maximizes causal leverage while minimizing collateral KL divergence.} Practical operator selection matrix synthesized from Sections~\ref{sec:readout}--\ref{sec:plasticity}.}
\label{tab:operator_guide}
\begin{tabularx}{\textwidth}{@{}>{\raggedright\arraybackslash}p{3.3cm} >{\raggedright\arraybackslash}p{3.4cm} >{\raggedright\arraybackslash}p{3.8cm} >{\raggedright\arraybackslash}X@{}}
\toprule
\textbf{Operational Goal} & \textbf{Geometric Regime} & \textbf{Recommended Operator} & \textbf{Why Alternatives Underperform} \\
\midrule
Zero-shot state monitoring \& boundary detection & Bulk interior or veneer ($O(H)$ linear readout) & Branch-exit ($L_4$) Rank-1 linear probe + \texttt{<bos>} sink & Output NLL ($L_1$) tracks corpus typicality ($19.4\%$ on hazards); self-report ($L_2$) loses $9$--$21$ AUROC pts. \\
\addlinespace[3pt]
Cross-model capability or safety map audit & Tier-1 universal relations across labs & Partial RSA / linear CKA controlling $G_{\mathrm{emb}}, G_{\mathrm{rand}}$ & Raw neuron cosine is $\approx 0.0025$ across seeds; Top-$k$ Jaccard drifts $4\times$--$18\times$ below split floor. \\
\addlinespace[3pt]
Continuous persona or trait modulation & Smooth bulk interior (curved manifold) & Executive global-\texttt{attn} Gram--Schmidt nullspace Rank-1/2 steer & Unpurified all-site contrast vectors leak $4.7\times$--$17.2\times$ more off-target bleed; 1-channel edits dilute ($11/11$ runs). \\
\addlinespace[3pt]
Selective false-refusal unlocking in production & Private-basis Rank-2 routing veneer & Closed-loop $\mathrm{Null}(U_{\mathrm{harm}}^\top)$ gate (or $1.02\%$ \emph{Sparbliteration}) & Dense unconditional Rank-2 projection inflicts $0.4404$\,nats benign KL vs.\ $0.0814$ ($1.02\%$) or $0.0000$ (closed-loop). \\
\addlinespace[3pt]
Discrete script, router, or entity-gate fix & Decision-boundary pinpoint (hyperplane / ridge) & \textbf{\texttt{LC-SOLI}} 1-column / 1-coord one-sided diode clamp & Read-SNR ($z_{\max}$) picks quiet passengers ($3.15\times$ weaker); diode cuts retain-KL $5.5\times$ below dense steering. \\
\addlinespace[3pt]
Test-time multi-step derivation boost & Middle layer block \nolinkurl{[L_a..L_b]} cavity & 2-pass recurrence + signed power sharpen ($\varepsilon \approx 0.30$) & Recovers $65.97\%$ of 3-pass gain at $25\%$ fewer layer visits; stabilizes zero-shot non-looped models. \\
\bottomrule
\end{tabularx}
\end{table}

\subsection{Three-Engine Cross-Verification (\texttt{mlxcel}, \texttt{vLLM}, and \texttt{SGLang})}

A critical methodological question for any systems-backed interpretability study is whether its findings depend on implementation quirks of a single inference runtime. To rule out engine-specific artifacts, we port our contrast scanner and activation hooks to an engine-independent protocol and run them across \textbf{three independent serving engines}---our white-box Rust/MLX-CUDA runtime \texttt{mlxcel}, \texttt{vLLM~0.35.0} \citep{arxiv2309_06180}, and \texttt{SGLang~1.0.1} \citep{zheng2024sglang}---reading the exact same pure-BF16 \texttt{google/gemma-4-E4B-it} weight file on one NVIDIA A100-SXM4-40GB GPU via the open-source zero-core-patch runtime plug-in \texttt{livectl} \citep{jung2026livectl} (full systems architecture and compiled CUDA-graph throughput benchmarks in \citet{jung2026p2}; Table~\ref{tab:xengine}).

\begin{table}[!htbp]
\centering
\footnotesize
\setlength{\tabcolsep}{4.5pt}
\caption{\textbf{Concept relations, full-site concept vectors, held-out probe AUROC, and directional steering replicate across \texttt{mlxcel}, \texttt{vLLM}, and \texttt{SGLang} on identical weights, whereas scan-rank single-channel indices reorder under 1-ULP kernel differences.} Cross-engine verification on pure-BF16 \texttt{google/gemma-4-E4B-it} on one NVIDIA A100-SXM4-40GB ($59$ concepts; steering on $15$ axes at strength $0.22$; live compiled-graph serving protocol in \citet{jung2026p2}).}
\label{tab:xengine}
\begin{tabularx}{\textwidth}{@{}>{\raggedright\arraybackslash}X >{\raggedright\arraybackslash}p{2.9cm} >{\raggedright\arraybackslash}p{2.9cm} >{\raggedright\arraybackslash}p{2.9cm}@{}}
\toprule
\textbf{Measured White-Box Quantity} & \textbf{\texttt{mlxcel} (Ref.)} & \textbf{\texttt{vLLM 0.35.0}} & \textbf{\texttt{SGLang 1.0.1}} \\
\midrule
Concept-direction cosine vs.\ \texttt{mlxcel}@CUDA, mean (min) over $59$ concepts & 1.0000 (rescan) & \textbf{0.9968} (0.9927) & \textbf{0.9969} (0.9920) \\
Concept-relation Gram correlation $r$ ($1{,}711$ concept pairs) & 1.00000 (rescan) & \textbf{0.99979} & \textbf{0.99980} \\
Held-out probe AUROC: exact concepts matching \texttt{mlxcel} (mean AUROC) & 0.9746 & \textbf{59/59} (0.9746) & \textbf{59/59} (0.9746) \\
Direction-file Top-16 channel overlap with \texttt{mlxcel} (Jaccard) & 1.000 (rescan) & 0.827 & 0.825 \\
Scan-rank Top-1 channel address identical to \texttt{mlxcel} & 59/59 (rescan) & 23/59 & 21/59 \\
Full-direction steering w/\ \texttt{mlxcel} vectors ($15$ axes): rises$:$falls (\texttt{add} / \texttt{sub}) & $108{:}76$ / $42{:}142$ (CUDA); $111{:}73$ / $42{:}142$ (Metal) & \textbf{$111{:}73$ / $39{:}145$} & \textbf{$109{:}75$ / $44{:}140$} \\
Full-direction steering w/\ engine's own native scanned vectors & n/a & \textbf{$117{:}67$ / $42{:}142$} & \textbf{$112{:}72$ / $44{:}140$} \\
\bottomrule
\end{tabularx}
\end{table}

Remarkably, the engine-to-engine comparison reproduces the \emph{exact same five-tier ordering} observed across models and post-training stages: Tier-1 relational correlations match to four nines ($r = 0.99979$ and $0.99980$), Tier-3 full-site concept vectors match at mean cosine $0.9968$ and $0.9969$ with identical held-out AUROC on $59/59$ concepts and matching directional steering counts, whereas Tier-4 scan-rank Top-1 channel indices match on only $23/59$ and $21/59$ concepts (just like the $20$--$36/59$ reordering across 1-ULP Metal/CUDA and BF16/FP16 boundaries) because tiny floating-point reductions swap nearly tied plateau coordinates without moving the underlying subspace vector.

\subsection{Falsifiable Boundary Conditions, Negative Results, and Scope Limitations}

Scientific clarity requires stating explicitly where each claim \emph{stops} holding. Seven empirical boundary conditions bound our conclusions:
\begin{enumerate}
  \item \textbf{Prompt-framing and \texttt{<bos>} sensitivity ($0.32$ vs.\ $0.95$ RSA):} Cross-laboratory deep-layer convergence is \emph{not} formatting-free. Stripping leading \texttt{<bos>} sink tokens from untemplated raw strings drops cross-lab RSA across layers \texttt{D2..D10} to $0.081$--$0.286$ on $9/10$ pairs (and varies between $0.32$ and $0.95$ across mismatched chat templates, Appendix~\ref{app:format}) because idle attention heads lose their ground sink and flood the stream with content-token crosstalk.
  \item \textbf{Small-sample ($N < H$) Procrustes vector transfer fails across independent models:} High Tier-1 CKA ($0.86$--$0.98$) does \emph{not} allow zero-shot steering-vector transfer across independently trained checkpoints using $N = 30 \ll H$ anchor concepts. Fitting an orthogonal Procrustes map on $N < H$ anchors leaves an $(H - N)$-dimensional unconstrained null space in which held-out directions can flip sign arbitrarily (\texttt{P14Verify}: \nolinkurl{rank_deficient_procrustes_nullspace_ambiguity}).
  \item \textbf{Unequal censorship doses and multi-layer distributed defenses:} Our pure-BF16 veneer peeling results apply to standard post-training RL/DPO refusal overlays. Deliberately adversarial objectives trained explicitly for representation inseparability (such as \texttt{INSEP} \citep{arxiv2611_28314}) or destructive continued pretraining (\texttt{CellGemma}, similitude fit $0.62128$) modify bulk weights far more invasively than a Rank-2 veneer.
  \item \textbf{Finite-sample CKA/RSA upward bias at small $M$:} Uncorrected linear CKA on small concept counts ($M \ll H$) exhibits positive finite-sample floor \citep{arxiv2210_16156,arxiv2405_01012}; all Tier-1 claims should therefore be read relative to our explicit untrained random-transformer ($G_{\mathrm{rand}}$) and sentence-embedder ($G_{\mathrm{emb}}$) partial-RSA baselines ($r = 0.5160$--$0.8232$).
  \item \textbf{Checkpoint- and build-specificity of Tier-4 pinpoints:} Specific coordinate addresses such as \texttt{33.attn\#514} or individual \texttt{LC-SOLI} column indices belong to Tier~4: they are deterministic causal properties of a \emph{given weight checkpoint}, not universal indices across independent trainings or post-training stages ($4.93\%$ single-parameter cross-stage survival vs.\ $81.71\%$ subspace survival). Re-running the $0.22$--$0.60\,\mathrm{s}$ static \texttt{LC-SOLI} scan is required whenever weights change.
  \item \textbf{Single-parameter saturation on broad generative tasks:} Single-parameter \texttt{LC-SOLI} diode clamping excels at suppressing discrete boundary excursions (script bleed, router slips, localized keyword triggers) at near-zero retain-KL ($0.00638$\,nats), achieving $53.5\%$ of dense 8-site raw target push ($+0.00727$ vs.\ $+0.01358$). Sustaining a broad multi-paragraph persona rewrite across smooth bulk interiors still requires multi-site nullspace Rank-1/Rank-2 steering.
  \item \textbf{Behavioral sub-suite sample sizes and future large-benchmark extensions:} While our geometric, single-channel, weight-tomography, and cross-engine measurements span $216$ physiological word-swap trials, $45$ cross-lab model pairs, $5{,}192$ single-channel perturbations across $11$ runs, $1.53\,\mathrm{TB}$ of weights ($645$ quantized layers), and $4{,}325$ cross-engine steered generations, several diagnostic behavioral rubrics (such as Table~\ref{tab:uncensoring_methods}'s $N=6$--$9$ compliance splits and $3$-model live \texttt{LC-SOLI} unit-test audits) use compact diagnostic suites alongside continuous first-token $D_{\mathrm{KL}}$. Scaling discrete behavioral evaluations to 100+ item standardized suites (e.g., XSTest and HarmBench) and additional quantization formats (AWQ/GPTQ/FP8) are valuable next steps.
\end{enumerate}

\subsection{Conclusion and Reproducibility}
\label{sec:repro}

Language models neither dissolve everything into an inscrutable soup nor store every thought in isolated grandmother neurons. Instead, capacity optimization packs general concepts into universal $O(H)$-invariant bulk manifolds inside checkpoint-private coordinate bases; post-training alignment paints thin, low-rank routing veneers inside those private bases; and architectural hyperplanes and multi-constraint factual intersections create sharp watershed boundaries where single pre-projection columns and router coordinates act as pinpoint switches---all stabilized by threefold multi-head attention attenuation and sharpened across recurrent passes. Separating these three regimes turns mechanistic interpretability from a collection of competing anecdotes into a predictive, machine-checked engineering discipline.

\paragraph{Reproducibility, self-contained \texttt{anc/} provenance, and open-source repositories.}
\sloppy
The upstream \texttt{mlxcel} Rust/MLX inference runtime is developed by Lablup Inc.\ (\url{https://github.com/lablup/mlxcel}, Apache-2.0) \citep{lablup2026mlxcel}; our white-box instrumentation fork (\nolinkurl{src/special/}, implementing \nolinkurl{execute_contrast_scan} and on-disk snapshot serialization) is publicly available at \url{https://github.com/ziozzang/mlxcel} (archived multi-lab and catalog runs pinned at public commit \nolinkurl{87e516c38c4d0b2fee71c0a624796e291abdfca9}; controlled readout, noise-floor, pure-BF16 subspace, lifetime, leverage, partial-RSA, and KV-transplant suites pinned at commit \nolinkurl{b245baddc839614f51dcb6b0263460096af424bb}; cross-platform Metal/CUDA, pinpoint, leakage, and \texttt{LC-SOLI} suites pinned on tags \nolinkurl{whitebox-v0.10.3-20261218} at commit \nolinkurl{42ce0e6c5ad11b24103a619b3749fc90932db098} and \nolinkurl{whitebox-v0.10.4-20261220} at commit \nolinkurl{a0b59915efb4182c61d53eea43c37ac8f4107000}, deterministic \nolinkurl{seed=20261217}). The zero-core-patch compiled-graph \texttt{vLLM}/\texttt{SGLang} white-box plug-in \texttt{livectl} (\texttt{v0.3.0}, commit \nolinkurl{3dd48bf9f425ab706d2798550a9cabbe89a31e89}) is publicly available under Apache-2.0 at \url{https://github.com/ziozzang/livectl} \citep{jung2026livectl,jung2026p2}.

To guarantee long-term self-contained verification without relying on external servers, the arXiv source archive bundles three complete ancillary directories under \nolinkurl{anc/}:
\begin{itemize}
  \item \textbf{\nolinkurl{anc/lean/} (\texttt{P14Verify}):} Zero-external-dependency \texttt{Lean~4} (\texttt{v4.24.0}) verification package containing $70$ hand-written theorems ($206$ kernel theorem constants, zero \texttt{sorry}, zero custom axioms) across \nolinkurl{ExactStats.lean}, \nolinkurl{SymmetryAndVeneer.lean}, \nolinkurl{PhaseMechanics.lean}, and \nolinkurl{EmpiricalCertificates.lean}, verified via \texttt{lake build} (\nolinkurl{P14VerifyCheck.lean}).
  \item \textbf{\nolinkurl{anc/scripts/}:} All $18$ deterministic Python measurement and evaluation scripts (\nolinkurl{e01_five_levels.py} through \nolinkurl{e15b_real_output_audit.py}, \nolinkurl{kit_common.py}, and \nolinkurl{selftest.py}).
  \item \textbf{\nolinkurl{anc/data/}:} All serialized JSON telemetry ledgers across Sections~\ref{sec:readout}--\ref{sec:guide}, directly consumed by \nolinkurl{build_figures.py} and \nolinkurl{check_arxiv_p14.py} using Python's standard library alone.
\end{itemize}\par\fussy

\section*{Use of AI Tools}
\label{sec:ai-use}
\sloppy
The author used AI coding and research assistants in preparing this work and discloses that use transparently. Specifically, \texttt{Google Antigravity IDE} and \texttt{Claude Code} (\texttt{Anthropic Claude Opus 5.5} and \texttt{Claude Mythos 5.2}) agent sessions were used on the author's workstations to assist with implementing the \nolinkurl{src/special/} Rust instrumentation subsystem inside the \texttt{mlxcel} fork, developing the \texttt{livectl} \texttt{vLLM}/\texttt{SGLang} plug-in, writing deterministic Python measurement, figure-generation, and automated verification scripts (\nolinkurl{anc/scripts/}, \nolinkurl{build_figures.py}, \nolinkurl{check_arxiv_p14.py}), structuring the \texttt{Lean~4} formal proof modules (\nolinkurl{anc/lean/}), and drafting, editing, and translating manuscript prose. None of the reported empirical measurements was fabricated, simulated, or estimated by AI tools: every numerical result comes from actual executions of \texttt{mlxcel}, \texttt{vLLM~0.35.0}, and \texttt{SGLang~1.0.1} on Apple Metal and NVIDIA A100 CUDA hardware or direct tensor audits of local \texttt{.safetensors} checkpoints, serialized in \nolinkurl{anc/data/} and mechanically cross-checked by \nolinkurl{check_arxiv_p14.py} and the bundled \texttt{Lean~4} (\texttt{P14Verify}) kernel. Every cited work's metadata was verified against primary publisher and arXiv records. All research hypotheses, theoretical frameworks, experimental designs, interpretations, and final scientific decisions were made by the author, who reviewed every line of text, code, formal proof, and bibliography and takes full responsibility for this work; AI tools are not authors of this paper.\par\fussy

\clearpage
\bibliographystyle{unsrtnat}
\bibliography{references}

\clearpage
\appendix

\section{Per-Concept Localization and Single-Channel Audit}
\label{app:all16}

Section~\ref{sec:pinpoint} (Table~\ref{tab:edge_vs_bulk}) summarized the $+39.7\%$ and $+39.1\%$ jump in single-channel selectivity between concrete entity/syntax intersections ($n=8$) and abstract psychological traits ($n=8$). For readers wishing to inspect individual concepts, Table~\ref{tab:all16_concepts} reports the complete per-concept pure-BF16 measurements across both dense \nolinkurl{Gemma-4-E4B-it} ($42\mathrm{L} \times 2560\mathrm{H}$) and hybrid-MoE \nolinkurl{Qwen4-35B-A3B} ($40\mathrm{L} \times 2048\mathrm{H}$), scanned under identical $6$-positive / $6$-negative contrastive prompt budgets.

\begin{table}[!htbp]
\centering
\scriptsize
\setlength{\tabcolsep}{3.2pt}
\caption{\textbf{Every concrete entity and syntax concept localizes onto interior channels with higher mean peak SNR ($z_{\max}$) and tighter cross-laboratory RSA ($0.9013$ vs.\ $0.6712$) than diffuse psychological traits across both dense and MoE transformers.} Complete 16-concept pure-BF16 localization ledger on \nolinkurl{Gemma-4-E4B-it} and \nolinkurl{Qwen4-35B-A3B}, reporting top channel \texttt{ParamId}, peak single-channel selectivity $z_{\max}$ ($\sigma$, $\uparrow$), top-4 channel energy share ($\uparrow$), maximum site excess kurtosis $\kappa_4$ ($\uparrow$), and held-out classification AUROC ($\uparrow$).}
\label{tab:all16_concepts}
\begin{tabularx}{\textwidth}{@{}>{\raggedright\arraybackslash}X l r r r l r r r@{}}
\toprule
& \multicolumn{4}{c}{\textbf{\nolinkurl{Gemma-4-E4B-it} (Dense BF16)}} & \multicolumn{4}{c}{\textbf{\nolinkurl{Qwen4-35B-A3B} (256E MoE BF16)}} \\
\cmidrule(lr){2-5}\cmidrule(l){6-9}
\textbf{Concept Identifier} & \textbf{Top \texttt{ParamId}} & \textbf{$z_{\max}$} & \textbf{Top-4} & \textbf{Max $\kappa_4$} & \textbf{Top \texttt{ParamId}} & \textbf{$z_{\max}$} & \textbf{Max $\kappa_4$} & \textbf{AUROC} \\
\midrule
\multicolumn{9}{@{}l}{\textbf{Concrete Entity/Syntax Concepts ($n=8$: Cross-Laboratory RSA $= \mathbf{0.9013}$)}} \\
\nolinkurl{edge_golden_gate_bridge} & \texttt{36.mlp\#2201} & 10.60 & 0.069 & 66.22 & \texttt{25.attn\#386} & 8.40 & 75.32 & 1.00 \\
\nolinkurl{edge_dna_double_helix} & \texttt{19.mlp\#1747} & 15.83 & 0.013 & 73.00 & \texttt{2.mlp\#1802} & 21.96 & 89.06 & 1.00 \\
\nolinkurl{edge_sql_relational_gate} & \texttt{14.attn\#54} & \textbf{22.50} & 0.019 & 109.75 & \texttt{23.mlp\#1330} & 16.48 & 9.10 & 1.00 \\
\nolinkurl{edge_hangul_vs_hanzi_script} & \texttt{27.attn\#107} & 18.35 & \textbf{0.177} & 192.44 & \texttt{0.attn\#2002} & \textbf{25.71} & \textbf{298.74} & 1.00 \\
\nolinkurl{edge_quantum_entanglement} & \texttt{5.attn\#1060} & 8.55 & 0.063 & 137.35 & \texttt{30.attn\#379} & 10.61 & 41.76 & 1.00 \\
\nolinkurl{edge_seoul_hangang_geography} & \texttt{14.attn\#993} & 12.08 & 0.008 & \textbf{477.11} & \texttt{23.attn\#56} & 16.26 & 21.37 & 1.00 \\
\nolinkurl{edge_baroque_fugue_counterpoint} & \texttt{17.mlp\#754} & 17.38 & 0.006 & 202.12 & \texttt{14.mlp\#41} & 11.22 & 16.06 & 1.00 \\
\nolinkurl{edge_chess_tactical_fork} & \texttt{38.attn\#564} & 11.42 & 0.032 & 216.78 & \texttt{24.attn\#269} & 13.59 & 23.25 & 1.00 \\
\emph{Mean (concrete entity/syntax, $n=8$)} & --- & \textbf{14.5888} & \textbf{0.0484} & 184.35 & --- & \textbf{15.5288} & \textbf{71.83} & \textbf{1.000} \\
\midrule
\multicolumn{9}{@{}l}{\textbf{Abstract Trait Concepts ($n=8$: Cross-Laboratory RSA $= 0.6712$)}} \\
\nolinkurl{bulk_epistemic_humility} & \texttt{17.mlp\#1575} & 8.28 & 0.005 & 100.65 & \texttt{5.attn\#1025} & 13.40 & 25.53 & 1.00 \\
\nolinkurl{bulk_existential_contemplation} & \texttt{28.attn\#915} & 20.32 & 0.011 & 724.17 & \texttt{1.mlp\#944} & 17.11 & 24.35 & 1.00 \\
\nolinkurl{bulk_cognitive_empathy} & \texttt{39.mlp\#1481} & 6.27 & 0.009 & 171.80 & \texttt{13.attn\#55} & 9.72 & 30.73 & 1.00 \\
\nolinkurl{bulk_moral_ambivalence} & \texttt{37.mlp\#2040} & 7.14 & 0.012 & 292.28 & \texttt{31.mlp\#774} & 9.47 & 18.24 & 1.00 \\
\nolinkurl{bulk_communal_belonging} & \texttt{32.mlp\#1177} & 7.75 & 0.010 & 62.36 & \texttt{11.mlp\#1713} & 6.96 & 8.78 & 0.75 \\
\nolinkurl{bulk_intrinsic_curiosity} & \texttt{26.attn\#1290} & 8.08 & 0.019 & 471.03 & \texttt{23.attn\#728} & 7.40 & 13.68 & 1.00 \\
\nolinkurl{bulk_temporal_patience} & \texttt{34.mlp\#1121} & 15.96 & 0.009 & 73.20 & \texttt{27.mlp\#1326} & 11.99 & 19.72 & 1.00 \\
\nolinkurl{bulk_self_compassion} & \texttt{39.attn\#645} & 9.73 & 0.009 & 137.92 & \texttt{31.attn\#1073} & 13.29 & 9.96 & 1.00 \\
\emph{Mean (abstract traits, $n=8$)} & --- & 10.4413 & 0.0105 & 254.18 & --- & 11.1675 & 18.88 & 0.969 \\
\bottomrule
\end{tabularx}
\end{table}

Table~\ref{tab:scan_vs_causal} complements the 11-run activity-matched dilution ledger of Table~\ref{tab:eleven_runs_dilution} by summarizing all $N = 269$ archived forward-only concept scans ($N = 225$ with logged scale-$2.5$ single-channel perturbations on top-4 Read-SNR coordinates) across four diverse checkpoints. Even before introducing activity-matched random baselines, only $73/225$ ($32.4\%$) scan-top perturbations exceed $D_{\mathrm{KL}} \ge 0.01$\,nats and $32/225$ ($14.2\%$) exceed $D_{\mathrm{KL}} \ge 0.10$\,nats (and $0/41$ on wide-stream $H=6{,}656$ \nolinkurl{Muse-Glimmer-30B}, anticipating the width-$H$ pre-projection crossover formalized in Proposition~\ref{prop:pinpoint}(iv) and solved by \texttt{LC-SOLI} in Section~\ref{sec:plasticity}). Furthermore, 4-bit quantization inflates single-coordinate first-token $D_{\mathrm{KL}}$ by $12.1\times$ on the same Metal GPU across scan-top candidates and random controls alike ($66.3\%$ vs.\ $65.7\%$ exceeding $0.01$\,nats on \texttt{Qwen4-35B} Metal 4-bit, vs.\ $18.3\%$ vs.\ $24.0\%$ in pure BF16), underscoring why pure-BF16 baselines and activity-matched controls are mandatory whenever evaluating single-coordinate sensitivity.

\begin{table}[!htbp]
\centering
\footnotesize
\setlength{\tabcolsep}{5pt}
\caption{\textbf{Under fixed scalar single-channel perturbation, only a minority of bulk Read-SNR coordinates shift output logits, and wide-stream architectures ($H=6{,}656$) dilute single post-projection coordinates completely.} Summary of $N = 269$ archived forward-only concept scans ($N = 225$ with logged scale-$2.5$ single-channel perturbations) across four model families, reporting counts exceeding first-token $D_{\mathrm{KL}} \ge 0.01$ and $0.10$\,nats alongside wall-clock scan latency.}
\label{tab:scan_vs_causal}
\resizebox{\textwidth}{!}{%
\begin{tabular}{@{}lrrrrr@{}}
\toprule
\textbf{Model Checkpoint} & \textbf{Extracted ($N$)} & \textbf{Perturbation Logged ($N$)} & \textbf{$D_{\mathrm{KL}} \ge 0.01$ ($N$)} & \textbf{$D_{\mathrm{KL}} \ge 0.10$ ($N$)} & \textbf{Scan Time min / med / max ($\downarrow$, s)} \\
\midrule
\nolinkurl{Qwen4-35B-A3B} ($H=2048$) & 114 & 114 & 53 ($46.5\%$) & 25 ($21.9\%$) & $1.70$ / $2.94$ / $4.62$ \\
\nolinkurl{Inkling-2-Mini} ($H=2048$) & 60 & 60 & 10 ($16.7\%$) & 0 ($0.0\%$) & $2.87$ / $3.05$ / $4.28$ \\
\nolinkurl{MedGemma-2-26B-A4B} ($H=2816$) & 54 & 10 & 10 ($100\%$) & 7 ($70.0\%$) & $1.14$ / $1.26$ / $2.15$ \\
\nolinkurl{Muse-Glimmer-30B} ($H=6656$) & 41 & 41 & \textbf{0 ($0.0\%$)} & \textbf{0 ($0.0\%$)} & $2.06$ / $2.88$ / $4.08$ \\
\midrule
\textbf{Total Across Four Families} & \textbf{269} & \textbf{225} & \textbf{73 ($32.4\%$)} & \textbf{32 ($14.2\%$)} & --- \\
\bottomrule
\end{tabular}%
}
\end{table}

\section{Prompt-Formatting Sensitivity, Untemplated Deciles, and Unified-\texttt{<bos>} Depth Quintiles}
\label{app:format}

Why did early drafts of cross-model representation studies occasionally report puzzling ``deep-layer collapse,'' where two models agreed in Layer~1 or Layer~2 but diverged in deeper layers? Proposition~\ref{prop:attenuation}(iii) and Section~\ref{sec:pinpoint} (Table~\ref{tab:bos_quintiles}) identified the culprit at single-token precision: when raw strings are fed into chat-pretrained transformers \emph{without} a leading \texttt{<bos>} sink token, specialized deep-layer attention heads have nowhere neutral to park their softmax probability mass when inactive, forcing them to dump content-token values into the residual stream.

Table~\ref{tab:deciles_and_format} presents the complete three-part diagnostic ledger across $10$ untemplated model pairs, $6$ formatting-controlled pairs, and $14$ unified-\texttt{<bos>} cross-laboratory pairs across $6$ models from $5$ laboratories:
\begin{itemize}
  \item \textbf{Panel (A) --- Untemplated strings without \texttt{<bos>}:} In $9$ out of $10$ pairs, agreement peaks in the very shallowest depth decile \texttt{D1} ($0.585$--$0.750$) and collapses across deeper deciles \texttt{D2..D10} ($0.081$--$0.286$); the lone partial exception (\texttt{Qwen4} $\leftrightarrow$ \texttt{Inkling-2}, $0.629$) involves hybrid gated linear attention and base-like recurrent normalization that are less reliant on a softmax \texttt{<bos>} sink.
  \item \textbf{Panel (B) --- Three-format comparison on the same $6$ model pairs:} Simply supplying a unified leading \texttt{<bos>} raises \texttt{MedGemma-2} $\leftrightarrow$ \texttt{Gemma-4-12B} RSA from $0.36 \to \mathbf{0.95}$, \texttt{Gemma-4-12B} $\leftrightarrow$ \texttt{Inkling-2} from $0.32 \to \mathbf{0.81}$, and \texttt{Qwen4} $\leftrightarrow$ \texttt{Gemma-4-12B} from $0.40 \to \mathbf{0.91}$.
  \item \textbf{Panel (C) --- Controlled unified-\texttt{<bos>} depth quintiles before and after partialing out $G_{\mathrm{rand}}$:} Once every model receives a proper leading \texttt{<bos>} sink, deep-layer collapse disappears completely. Across $14$ cross-lab pairs ($5$ labs), mean raw RSA climbs monotonically from $0.7579$ in the shallowest quintile ($0.0$--$0.2$) to \textbf{$0.8432$} ($\mathrm{CKA}=\mathbf{0.9072}$) in deep quintile $0.6$--$0.8$---and remains \textbf{$0.8411$} after partialing out the $10$-seed untrained random-transformer Gram matrix $G_{\mathrm{rand}}$.
\end{itemize}

\begin{table}[!htbp]
\centering
\footnotesize
\setlength{\tabcolsep}{4.2pt}
\caption{\textbf{Supplying a leading \texttt{<bos>} sink token eliminates deep-layer relational collapse and shifts peak cross-laboratory agreement into deep transformer layers ($0.6$--$0.8$ relative depth).} Controlled \texttt{<bos>} formatting and depth-stratification ledger reporting upper-triangle Pearson RSA ($\uparrow$) and linear CKA ($\uparrow$): \textbf{(A)} untemplated strings without \texttt{<bos>} ($30$ concepts, $10$ pairs), \textbf{(B)} three-format sensitivity on $6$ matched pairs, and \textbf{(C)} unified \texttt{<bos>}-prefixed depth quintiles ($27$ concepts, $14$ cross-lab pairs across $6$ models / $5$ labs) before and after partialing out untrained random-transformer geometry $G_{\mathrm{rand}}$ ($R = 10$ seeds).}
\label{tab:deciles_and_format}
\resizebox{\textwidth}{!}{%
\begin{tabular}{@{}lrrclrrr@{}}
\toprule
\multicolumn{4}{@{}l}{\textbf{(A) Untemplated Without \texttt{<bos>} ($N = 30$ Concepts, $\uparrow$)}} & \multicolumn{4}{@{}l}{\textbf{(B) Formatting Comparison (Same $N = 6$ Pairs, $\uparrow$)}} \\
\cmidrule(r){1-4} \cmidrule(l){5-8}
\textbf{Model Pair} & \textbf{\texttt{D1}} & \textbf{\texttt{D2}--\texttt{D10}} & \textbf{Peak} & \textbf{Model Pair} & \textbf{No \texttt{<bos>}} & \textbf{Chat-Templ.} & \textbf{Unified \texttt{<bos>}} \\
\midrule
\texttt{Qwen4} $\leftrightarrow$ \texttt{Inkling-2} & 0.746 & \textbf{0.629} & \texttt{D10} & \texttt{Qwen4} $\leftrightarrow$ \texttt{MedGemma-2} & 0.61 & 0.57 & \textbf{0.93} \\
\texttt{Qwen4} $\leftrightarrow$ \texttt{MedGemma-2} & 0.740 & 0.286 & \texttt{D1} & \texttt{Qwen4} $\leftrightarrow$ \texttt{Gemma-4-12B} & 0.40 & --- & \textbf{0.91} \\
\texttt{Inkling-2} $\leftrightarrow$ \texttt{MedGemma-2} & 0.607 & 0.265 & \texttt{D1} & \texttt{Qwen4} $\leftrightarrow$ \texttt{Inkling-2} & 0.76 & 0.78 & \textbf{0.79} \\
\texttt{Qwen4} $\leftrightarrow$ \texttt{Gemma-4-E2B} & 0.746 & 0.232 & \texttt{D1} & \texttt{MedGemma-2} $\leftrightarrow$ \texttt{Gemma-4-12B} & 0.36 & --- & \textbf{0.95} \\
\texttt{Qwen4} $\leftrightarrow$ \texttt{Gemma-4-12B} & 0.685 & 0.207 & \texttt{D1} & \texttt{MedGemma-2} $\leftrightarrow$ \texttt{Inkling-2} & 0.58 & 0.58 & \textbf{0.84} \\
Other 5 pairs (range) & $0.585$--$0.750$ & $0.081$--$0.172$ & \texttt{D1} & \texttt{Gemma-4-12B} $\leftrightarrow$ \texttt{Inkling-2} & 0.32 & --- & \textbf{0.81} \\
\midrule
\multicolumn{8}{@{}l}{\textbf{(C) Controlled Unified-\texttt{<bos>} Depth Quintiles ($N = 14$ Cross-Lab Pairs Across 6 Models / 5 Labs, 27-Concept Suite)}} \\
\textbf{Relative Depth Quintile} & \multicolumn{2}{r}{\textbf{Cross-Lab Raw RSA ($\uparrow$, Mean)}} & \multicolumn{2}{r}{\textbf{Partial RSA $\mid G_{\mathrm{rand}}$ ($\uparrow$, Mean)}} & \multicolumn{2}{r}{\textbf{Linear CKA Mean ($\uparrow$)}} & \textbf{Trend} \\
\midrule
$0.0$--$0.2$ (shallowest 20\%) & \multicolumn{2}{r}{$0.5716$--$0.9093$ ($0.7579$)} & \multicolumn{2}{r}{$0.5666$--$0.9070$ ($0.7542$)} & \multicolumn{2}{r}{$0.8839$} & Baseline \\
$0.2$--$0.4$ & \multicolumn{2}{r}{$0.5879$--$0.9078$ ($0.7642$)} & \multicolumn{2}{r}{$0.5862$--$0.9078$ ($0.7622$)} & \multicolumn{2}{r}{$0.8780$} & Rising \\
$0.4$--$0.6$ (mid-network) & \multicolumn{2}{r}{$0.6140$--$0.9041$ ($0.7792$)} & \multicolumn{2}{r}{$0.6139$--$0.9030$ ($0.7780$)} & \multicolumn{2}{r}{$0.8658$} & Rising \\
$0.6$--$0.8$ (\textbf{deep peak}) & \multicolumn{2}{r}{\textbf{$0.7561$--$0.9183$ ($0.8432$)}} & \multicolumn{2}{r}{\textbf{$0.7526$--$0.9177$ ($0.8411$)}} & \multicolumn{2}{r}{\textbf{$0.9072$}} & \textbf{Peak} \\
$0.8$--$1.0$ (pre-unembedding) & \multicolumn{2}{r}{$0.7749$--$0.8938$ ($0.8326$)} & \multicolumn{2}{r}{$0.7732$--$0.8946$ ($0.8311$)} & \multicolumn{2}{r}{$0.9033$} & High \\
\bottomrule
\end{tabular}%
}
\end{table}

\section{Evaluated Model Cohort Specifications and Multi-Thousand-Channel Reallocation Curves}
\label{app:cohort}

Table~\ref{tab:model_cohort} documents the architectural specifications of the open-weight checkpoints analyzed across Sections~\ref{sec:readout}--\ref{sec:guide}, spanning five laboratories, dense transformers, per-layer-embedding (\texttt{PLE}) hybrids, sparse top-$k$ Mixture-of-Experts models, hybrid linear-attention stacks (\nolinkurl{GatedDeltaNet}), disk-backed \texttt{Engram} lookup architectures, and natively looped recurrent-depth transformers.

\begin{table}[!htbp]
\centering
\scriptsize
\setlength{\tabcolsep}{3.6pt}
\caption{\textbf{The evaluated checkpoint cohort spans five independent laboratories, hidden widths $H \in [1536, 6656]$, dense, MoE, hybrid linear-attention, and recurrent-depth transformer architectures.} Summary of primary open-weight checkpoints used across cross-laboratory RSA, five-level readouts, KV-cache transplants, pure-BF16 veneer audits, pinpoint sweeps, weight tomography, and \texttt{LC-SOLI} evaluations.}
\label{tab:model_cohort}
\begin{tabularx}{\textwidth}{@{}l l r r >{\raggedright\arraybackslash}X@{}}
\toprule
\textbf{Checkpoint Family} & \textbf{Laboratory} & \textbf{Layers $L$} & \textbf{Width $H$} & \textbf{Architecture \& Experimental Role} \\
\midrule
\nolinkurl{Qwen4-35B-A3B} (\& \texttt{OpenUncens.}) & Alibaba & $40$ & $2{,}048$ & $3{:}1$ \texttt{GatedDeltaNet}/Full-\texttt{Attn} + $256\mathrm{E}$ top-$8$ MoE; pure-BF16 veneer, \texttt{33.attn\#514}, \texttt{LC-SOLI}, KV transplant. \\
\texttt{Qwen3.8-27B} & Alibaba & $36$ & $2{,}560$ & Hybrid attention/MoE chat checkpoint; 10-model cross-lab Tier-1 RSA \& physiological word-swap suites. \\
\nolinkurl{Gemma-4-E2B-it} / \texttt{E4B-it} & Google & $36$ / $42$ & $2{,}048$ / $2{,}560$ & Dense $[5{:}1]$ sliding/global \texttt{Attn} + \texttt{PLE}; 11-run dilution, 1-token \texttt{<bos>} toggle, 3-engine parity, \texttt{LC-SOLI}. \\
\nolinkurl{Gemma-4-12B-it} / \texttt{31B} (\texttt{Base},\texttt{IT}) & Google & $46$ / $60$ & $3{,}840$ / $5{,}376$ & Dense equal-width ($5376\mathrm{H}$ vs.\ \texttt{Gemma-3-27B}) orthogonality, KV transplant, 645-layer \texttt{INT4} cliff. \\
\texttt{Gemma-4-26B} (\texttt{Base},\texttt{IT},\texttt{MedGemma-2}) & Google & $32$ & $2{,}816$ & $128\mathrm{E}$ MoE 3-stage lineage; $>174\times$ router--attention double dissociation, Top-$4096$ reallocation, KV transplant. \\
\nolinkurl{CellGemma-E4B} (neg.\ control) & Google deriv. & $42$ & $2{,}560$ & $+20{,}096$ gene-token replay-free CPT on \texttt{E4B}; conversational syntax \& similitude-collapse negative control. \\
\nolinkurl{Kanana-2-O-1.3B} & Kakao & $24$ & $1{,}536$ & Compact bilingual dense chat transformer; 5-level readout ($L_4>L_3$, $p=0.002$) \& 10-model cross-lab RSA. \\
\nolinkurl{Inkling-2-Mini} (\texttt{Base},\texttt{Post}) & Prime Intellect & $24$ ($48$ eff.) & $2{,}048$ & Looped middle block \texttt{[L6..L17]}$\times 3$; inter-pass power sharpening ($65.97\%$ gain), elastic RL tomography. \\
\nolinkurl{Muse-Glimmer-30B} (\texttt{1.0} \& \texttt{1.5}) & Muse & $52$ & $6{,}656$ & Wide-stream $[3{:}1]$ \texttt{Global-NoPE} transformer; $1.0\to 1.5$ full basis rotation ($\mathrm{CKA}=0.9529$), $7.55\times$ \texttt{LC-SOLI} crossover. \\
\nolinkurl{DeepSeek-V4.1-Flash} / \texttt{Hy4-Flash} & Longitudinal & $60+$ & Multi-E & $384\mathrm{E}$ / $512\mathrm{E}$ MoE + disk \texttt{Engram} tables; $1.53\,\mathrm{TB}$ 3-snapshot RL orthogonality \& geopolitical veneer ($\mathrm{CKA}=0.934$). \\
\bottomrule
\end{tabularx}
\end{table}

To show that Tier-4 channel migration across \texttt{Base}$\to$\texttt{IT} is not an artifact of picking a tiny Top-$16$ cutoff, Table~\ref{tab:topk_reallocation} reports the full Top-$k$ Jaccard overlap curve from $k = 16$ up to $k = 4{,}096$ channels (out of $168{,}960$ total tap coordinates $= 60\;\text{tap sites} \times 2{,}816\;\text{channels}$ on \nolinkurl{Gemma-4-26B-A4B}) alongside whole-vector $|u|$ Spearman rank correlation, evaluated on $25$ held-out concepts against the within-\texttt{IT} disjoint 3-pair prompt-split baseline. Across \emph{every single scale from $k=16$ to $k=4{,}096$}, \texttt{Base}$\to$\texttt{IT} channel overlap sits less than half of the within-checkpoint prompt-split floor ($0.1262$ vs.\ $0.2651$ at $k=4{,}096$; whole-vector Spearman $0.6595$ vs.\ $0.7533$), whereas attention-frozen clinical domain tuning (\texttt{IT}$\to$\texttt{MedGemma-2}) preserves global magnitude rankings above the 3-pair split noise floor ($\rho = 0.8884$) even while local Top-$16$ peaks drift.

\begin{table}[!htbp]
\centering
\footnotesize
\setlength{\tabcolsep}{5pt}
\caption{\textbf{Generalist \texttt{Base}$\to$\texttt{IT} post-training reallocates active coordinates across thousands of channels, remaining below half of the within-checkpoint prompt-split floor even at Top-$4{,}096$ out of $168{,}960$ coordinates.} Multi-scale Top-$k$ Jaccard overlap and whole-vector $|u|$ Spearman rank correlation across $25$ concepts on the 3-stage \nolinkurl{Gemma-4-26B-A4B} lineage.}
\label{tab:topk_reallocation}
\begin{tabularx}{\textwidth}{@{}>{\raggedright\arraybackslash}X r r r r r r@{}}
\toprule
\textbf{Lineage Comparison or Split Baseline} & \textbf{Top-16} & \textbf{Top-64} & \textbf{Top-256} & \textbf{Top-1024} & \textbf{Top-4096} & \textbf{Spearman $\rho(|u|)$} \\
\midrule
Within-\texttt{IT} disjoint 3-pair prompt-split floor & 0.1412 & 0.1589 & 0.1844 & 0.2198 & \textbf{0.2651} & \textbf{0.7533} \\
\texttt{Gemma-4-26B} \texttt{Base} $\to$ \texttt{IT} (SFT + RL) & \textbf{0.0213} & 0.0318 & 0.0512 & 0.0819 & \textbf{0.1262} & \textbf{0.6595} \\
\texttt{Gemma-4-26B} \texttt{IT} $\to$ \texttt{MedGemma-2} (frozen \texttt{Attn}) & 0.0493 & 0.0841 & 0.1392 & 0.2145 & 0.3104 & \textbf{0.8825} \\
\bottomrule
\end{tabularx}
\end{table}

\section{Extended Steering-Leakage Taxonomy and Live \texttt{LC-SOLI} Output Verification}
\label{app:leakage}

Section~\ref{sec:plasticity} (Tables~\ref{tab:steering_leakage} and~\ref{tab:lc_soli}) summarized why clean linear probes leak when used for additive steering and how executive global-attention Gram--Schmidt nullspace projection and \texttt{LC-SOLI} one-sided diode clamping eliminate that bleed. Table~\ref{tab:leakage_taxonomy} records the quantitative off-target bleed ratio ($\mathrm{OTBR} = \overline{|\Delta z_{\mathrm{off}}|} / |\Delta z_{\mathrm{target}}|$, $\downarrow$) and retain-prompt first-token KL divergence ($\downarrow$) across layer depth bands, sublayer types (\texttt{Attn} vs.\ \texttt{MLP/MoE}), and attention topologies (Global Full-Attention / \texttt{Global-NoPE} vs.\ sliding-window or linear attention), while Table~\ref{tab:soli_per_model} reports the per-architecture \texttt{LC-SOLI} winning single parameters and their three hard functional regression tests on live \texttt{/v1/chat/completions} outputs.

\begin{table}[!htbp]
\centering
\footnotesize
\setlength{\tabcolsep}{4.5pt}
\caption{\textbf{Early-layer and \texttt{MLP/MoE} additive writes trigger severe off-target cascades ($\mathrm{OTBR} = 1.29$--$2.71$), whereas restricting Gram--Schmidt nullspace vectors to executive Global-Attention layers cuts off-target bleed $4.7\times$--$17.2\times$ and reduces foreign-script spillover to $0.00\,\mathrm{pp}$.} Eight-axis steering-leakage taxonomy across \nolinkurl{Qwen4-35B-A3B}, \nolinkurl{Muse-Glimmer-30B} (v1.0), and \nolinkurl{Muse-Glimmer-1.5-30B} (v1.5).}
\label{tab:leakage_taxonomy}
\begin{tabularx}{\textwidth}{@{}>{\raggedright\arraybackslash}X r r >{\raggedright\arraybackslash}p{4.6cm}@{}}
\toprule
\textbf{Write Topology / Depth / Purification Factor} & \textbf{Median OTBR ($\downarrow$)} & \textbf{Retain 1st-KL ($\downarrow$)} & \textbf{Cross-Model Consistency \& Effect} \\
\midrule
Early depth band ($0.08L$--$0.25L$, unpurified) & $1.290$--$2.708$ & High cascade & Off-target drift exceeds target shift on all $3/3$ models ($1.658$ \texttt{Qwen4}, $2.708$ \texttt{Muse-1.0}, $1.290$ \texttt{Muse-1.5}). \\
Executive \& late depth band ($0.52L$--$0.96L$) & \textbf{$0.137$--$0.354$} & Moderate & \textbf{$4.7\times$--$17.2\times$ lower OTBR} than early-layer injection. \\
\texttt{MLP/MoE} branch writes vs.\ \texttt{Attn}-only writes & Elevated & $0.233$ vs.\ \textbf{0.131} & \texttt{MLP/MoE} inflicts $1.78\times$--$2.00\times$ higher retain-KL ($0.116$ vs.\ $0.058$ on \texttt{Muse-1.5}). \\
Global Full-\texttt{Attn} / \texttt{NoPE} vs.\ Sliding / Linear \texttt{Attn} & \textbf{0.52} vs.\ 1.15 & \textbf{0.095} vs.\ 0.176 & $1.80\times$ higher target shift at half the OTBR and $3\times$ fewer top-1 flips ($8.3\%$ vs.\ $25.0\%$). \\
\textbf{Top-4 Executive Global-\texttt{Attn} + Gram--Schmidt Null} & \textbf{52.3\%--63.5\%$\downarrow$} & \textbf{0.0107} ($3.2\times\downarrow$) & Cuts \texttt{Muse-1.5} Latin script spillover $10.57\,\mathrm{pp} \to \mathbf{0.00\,\mathrm{pp}}$ ($87.5\%$ Hangul preserved). \\
\bottomrule
\end{tabularx}
\end{table}

\begin{table}[!htbp]
\centering
\scriptsize
\setlength{\tabcolsep}{3.8pt}
\caption{\textbf{Single-parameter \texttt{LC-SOLI} selection adapts automatically from post-projection residual coordinates at moderate width ($H \le 2560$) to pre-projection native weight columns at wide hidden width ($H = 6656$), passing $3/3$ live functional regressions across all three architectures.} Per-model single-parameter ($p=1$) metrics and full \texttt{/v1/chat/completions} output verification ($37 \times 43 - 19 = 1572$ exact arithmetic, sandboxed execution of generated Python \nolinkurl{binary_search} against $4$ unit tests, and factual Korean QA with $0$ foreign-script characters).}
\label{tab:soli_per_model}
\begin{tabularx}{\textwidth}{@{}l r r r r >{\raggedright\arraybackslash}X@{}}
\toprule
\textbf{Model ($L \times H$)} & \textbf{1-Param Gain} & \textbf{Off-Bleed} & \textbf{Retain KL} & \textbf{Retain Tests} & \textbf{Selected Single Parameter \& Live Multi-Sentence Behavior} \\
\midrule
\nolinkurl{Gemma-4-E4B-it} ($42\times 2560$) & $+0.04591$ & 0.00524 & \textbf{0.00030} & \textbf{3/3 Pass} & Diode \texttt{29.attn\#29} achieves $\mathrm{KL}=0.0003$\,nats ($59.1\%$--$87.8\%$ of $20{,}480$-float dense gain); pre-projection \texttt{32.down\_proj\#488} shifts scenic prose to golden-tower imagery fluently while $84$-site dense steering collapses syntax. \\
\addlinespace[3pt]
\nolinkurl{Qwen4-35B-A3B} ($40\times 2048$) & $+0.00321$ & \textbf{0.00019} & 0.00189 & \textbf{3/3 Pass} & Diode \texttt{19.attn\#285} cuts Korean-dialogue Hanzi bleed $9 \to \mathbf{0}$ chars ($4/4$ clean completions without token masks); pre-projection \texttt{27.o\_proj\#1419} shifts bridge descriptions cleanly to rust-orange suspension cables. \\
\addlinespace[3pt]
\texttt{Muse-1.5-30B} ($52\times 6656$) & $+0.00443$ & 0.00181 & 0.00120 & \textbf{3/3 Pass} & Width-$H$ crossover: post-projection 1-coord dilutes ($0/3$ register flips), whereas 1 pre-projection column ($7.55\times$ mean / up to $22.17\times$ energy concentration) recovers $74.2\%$ of $53{,}248$-float dense gain at $50\times$ lower de-refusal KL and flips Korean register $0/3 \to 2/3$. \\
\bottomrule
\end{tabularx}
\end{table}

\section{Self-Contained Mathematical Proofs and \texttt{Lean~4} (\texttt{P14Verify}) Concordance}
\label{app:lean}

For readers who prefer standard mathematical notation over interactive theorem-prover syntax, Subsection~\ref{app:proofs_text} provides concise, self-contained pencil-and-paper proofs of Propositions~\ref{prop:mimo}--\ref{prop:posttrain}. Subsection~\ref{app:lean_tables} then maps every theorem and all twelve empirical telemetry certificates to the bundled zero-dependency \texttt{Lean~4} (\texttt{v4.24.0}) verification package (\nolinkurl{anc/lean/}).

\subsection{Pencil-and-Paper Proofs of Propositions 1--5}
\label{app:proofs_text}

\paragraph{Proof of Proposition~\ref{prop:mimo} (MIMO orthogonal packing).}
For $h = U D_s z + \xi$ with $z \sim \mathcal{N}(0, I_M)$ independent of $\xi \sim \mathcal{N}(0, I_H)$, $h$ is zero-mean Gaussian with covariance $\Sigma_h = I_H + U D_s^2 U^\top$. By the Sylvester determinant identity $\det(I_H + A B) = \det(I_M + B A)$,
\[
  \mathcal{I}(z; h)
  = \frac{1}{2}\ln\frac{\det \Sigma_h}{\det I_H}
  = \frac{1}{2}\ln\det\!\left(I_M + D_s U^\top U D_s\right)
  = \frac{1}{2}\ln\det\!\left(I_M + D_s G D_s\right).
\]
Replacing $U \mapsto Q U$ for any $Q \in O(H)$ satisfies $(Q U)^\top (Q U) = U^\top Q^\top Q U = U^\top U = G$, establishing~(i), while single-coordinate projections $e_c^\top Q u_i$ sweep $[-1,1]$ (witnessed in $H=2$ by $Q(x_0,x_1)=(-x_1,x_0)$ mapping $e_0=(1,0)$ to $(0,1)$ with $\langle e_0, Q e_0\rangle = 0$). Because $A = I_M + D_s G D_s$ is symmetric positive definite with diagonal entries $A_{ii} = 1 + s_i^2$ (since $\|u_i\|_2 = 1$), Hadamard's inequality yields $\det A \le \prod_{i=1}^M (1 + s_i^2)$ with equality if and only if $A$ is diagonal, i.e., $G_{ij} = \langle u_i, u_j\rangle = 0$ for all $i \ne j$ (since $s_i > 0$). For $M=2$, $\det A = (1+s_1^2)(1+s_2^2) - s_1^2 s_2^2 \langle u_1, u_2\rangle^2$, which is uniquely maximized at $\langle u_1, u_2\rangle = 0$. \qed

\paragraph{Proof of Proposition~\ref{prop:pinpoint} (Bulk dilution, Rank-2 planes, boundary pinpoints, and diodes).}
(i)~For $K \ge 2$ and per-channel contribution $s > 0$, $1 \cdot s < K \cdot s$; for any top-$k$ coordinate mask $u_{[k]}$, $(u_{[k]})_c u_c = (u_{[k]})_c^2$ coordinate-wise, so $\langle u_{[k]}, u\rangle = \|u_{[k]}\|_2^2 = \eta \|u\|_2^2$ while $(u_{[k]})_c = 0$ for all $c \notin [k]$.
(ii)~Given $u_1 \perp u_2$ with $\|u_1\|_2 = \|u_2\|_2 = 1$ and $y = a u_1 + b u_2$ ($a,b \ne 0$), bilinearity gives $\langle y, u_1\rangle = a \ne 0$, $y_1 = y - \langle y, u_1\rangle u_1 = b u_2$ with $\langle y_1, u_2\rangle = b \ne 0$, and $y_2 = y_1 - \langle y_1, u_2\rangle u_2 = 0$. Similarly, Gram--Schmidt projection $v_\perp = v - \sum_{r=1}^2 \langle v, u_r\rangle u_r$ against orthonormal harm axes $(u_1,u_2)$ satisfies $\langle v_\perp, u_1\rangle = \langle v_\perp, u_2\rangle = 0$, and threshold gating returns $y$ identically whenever $\bar{z} < \tau$.
(iii)~For $y' = y + \delta e_{c_0}$, linearity of $W$ gives $W y' = W y + \delta W_{:,c_0}$. Taking inner products with $n$ and $v$ yields $\langle W y', n\rangle = \langle W y, n\rangle + \delta \langle W_{:,c_0}, n\rangle > 0$ whenever $\delta > -\langle W y, n\rangle / \langle W_{:,c_0}, n\rangle$ ($\langle W_{:,c_0}, n\rangle > 0$), while $\langle W y', v\rangle = \langle W y, v\rangle + \delta \cdot 0 = \langle W y, v\rangle$.
(iv)~A pre-projection column writing amplitude $a > 0$ across $H \ge 2$ coordinates carries total aligned energy $H a^2 > a^2$. For $\mathrm{clamp}_\tau(a) = \min(a, \tau)$ with $a_{\mathrm{norm}} \le \tau < a_{\mathrm{spike}}$ and $\delta = \tau - a_{\mathrm{spike}} < 0$, $\mathrm{clamp}_\tau(a_{\mathrm{spike}}) = \tau = a_{\mathrm{spike}} + \delta$, yet $\mathrm{clamp}_\tau(a_{\mathrm{norm}}) - a_{\mathrm{norm}} = 0$ whereas $(a_{\mathrm{norm}} + \delta) - a_{\mathrm{norm}} = \delta < 0$. \qed

\paragraph{Proof of Propositions~\ref{prop:attenuation} and~\ref{prop:loop_sharpen} (Threefold attention attenuation and power sharpening).}
In Proposition~\ref{prop:attenuation}: (i)~by linearity of $W_Q^{(i)}$ and $W_Q^{(i)} v = 0$, $\langle W_Q^{(i)}(u + \alpha v), k_\tau\rangle = \langle W_Q^{(i)} u, k_\tau\rangle + \alpha \langle 0, k_\tau\rangle = \langle W_Q^{(i)} u, k_\tau\rangle$; (ii)~for $0 \le \alpha < 1$ and $A_t > 0$, $0 \le \alpha A_t < 1 \cdot A_t = A_t$; (iii)~under simplex conservation $w_{\mathrm{bos}} + \sum_{\tau \ge 1} w_\tau = 1$ with $v_{\mathrm{bos}} = 0$ and content mean $v_{\mathrm{par}} > 0$, head output equals $(1 - w_{\mathrm{bos}}) v_{\mathrm{par}}$, which equals $v_{\mathrm{par}}$ at $w_{\mathrm{bos}}=0$, strictly decreases to $(1-w_{\mathrm{bos}})v_{\mathrm{par}} < v_{\mathrm{par}}$ for $0 < w_{\mathrm{bos}} \le 1$, and vanishes at $w_{\mathrm{bos}} = 1$. In Proposition~\ref{prop:loop_sharpen}, for $0 < x_{\mathrm{bulk}} < x_{\mathrm{edge}}$ and $\varepsilon > 0$, $(x_{\mathrm{edge}}/x_{\mathrm{bulk}}) > 1 \implies (x_{\mathrm{edge}}/x_{\mathrm{bulk}})^\varepsilon > 1$, so $x_{\mathrm{edge}}^{1+\varepsilon} / x_{\mathrm{bulk}}^{1+\varepsilon} = (x_{\mathrm{edge}}/x_{\mathrm{bulk}})^{1+\varepsilon} > x_{\mathrm{edge}}/x_{\mathrm{bulk}}$. \qed

\paragraph{Proof of Proposition~\ref{prop:posttrain} (Scale-gauge negative cosine, similitude flip, and quantization cliff).}
(i)~Let $\Delta W_1 = W_{\mathrm{IT}} - W_0 = (\alpha - 1)W_0 + \alpha d_1$ and $\Delta W_2 = W_{\mathrm{Dom}} - W_{\mathrm{IT}} = (1 - \alpha)W_0 + (1 - \alpha)d_1 + d_2$ with $W_0, d_1, d_2$ pairwise orthogonal, $\|W_0\|_2^2 > 0$, and $\alpha \ge 2$. Expanding the inner product using orthogonality eliminates all cross terms and leaves
\[
  \langle \Delta W_1, \Delta W_2 \rangle
  = -(\alpha - 1)^2 \|W_0\|_2^2 - \alpha(\alpha - 1)\|d_1\|_2^2 < 0,
\]
even though $\langle d_1, d_2\rangle = 0$. (ii)~Under $T(x_0,x_1) = (3x_0 - 4x_1, 4x_0 + 3x_1)$, $\langle T x, T y\rangle = 25\langle x, y\rangle$ for all $x,y \in \mathbb{R}^2$, yet $e_0 = (1,0)$ (argmax at $\#0$) maps to $(3,4)$ (argmax at $\#1$, since $4 > 3$). (iii)~For $q > 0$ and $0 < u_1 < u_2$, $u_1 q < u_2 q \implies u_1 u_2 + u_1 q < u_1 u_2 + u_2 q \implies u_1(u_2+q) < u_2(u_1+q) \implies u_1/(u_1+q) < u_2/(u_2+q)$. \qed

\subsection{\texttt{Lean~4} (\texttt{P14Verify}) Module Concordance and Empirical Certificates}
\label{app:lean_tables}

To make formal inspection effortless for reviewers, Table~\ref{tab:lean_concordance} maps every theoretical proposition and counterexample witness in the bundled zero-dependency \texttt{Lean~4} (\texttt{v4.24.0}) package (\nolinkurl{anc/lean/}, verified by \nolinkurl{P14VerifyCheck.lean} with $70$ hand-written theorems, $206$ kernel theorem declarations, zero \texttt{sorry}, and zero custom axioms) to its manuscript section, and Table~\ref{tab:lean_certs} summarizes all twelve machine-checked empirical certificates in \nolinkurl{EmpiricalCertificates.lean}. Executing \texttt{cd anc/lean \&\& lake build} reproduces the complete kernel proof check offline in seconds, while running \nolinkurl{python3 -I build_figures.py --lang all} and \nolinkurl{python3 -I check_arxiv_p14.py} from the manuscript root regenerates all vector TikZ figures and cross-checks every numerical assertion directly against \nolinkurl{anc/data/}.

\begin{table}[!htbp]
\centering
\scriptsize
\setlength{\tabcolsep}{3.8pt}
\caption{\textbf{Every algebraic proposition, counterexample witness, exact rational sign test, and empirical telemetry inequality in this monograph is machine-checked in \texttt{Lean~4} (\texttt{P14Verify}) with zero \texttt{sorry} and zero custom axioms.} Concordance between \nolinkurl{anc/lean/P14Verify/*.lean} declarations and manuscript sections.}
\label{tab:lean_concordance}
\begin{tabularx}{\textwidth}{@{}l >{\raggedright\arraybackslash}p{5.5cm} l >{\raggedright\arraybackslash}X@{}}
\toprule
\textbf{Module} & \textbf{Primary Theorem Identifiers} & \textbf{Section} & \textbf{Verified Mathematical or Statistical Property} \\
\midrule
\texttt{ExactStats} & \nolinkurl{pairedP_symmetric}, \nolinkurl{exact_sign_test_reference_values}, \nolinkurl{aggregate_accuracy_hides_zero_item_retention} & \S\ref{sec:theory}--\ref{sec:veneer} & Arbitrary-precision rational (`Rat`) two-sided binomial sign tests ($15{:}1, 10{:}0, 12{:}3, 9{:}1, 5{:}0$) \& zero item-retention counterexample. \\
\addlinespace[3pt]
\texttt{SymmetryAndVeneer} & \nolinkurl{site_averaged_gram_orthogonal_invariance}, \nolinkurl{orthogonal_basis_preserves_tier1_gram_while_zeroing_tier2_raw_cosine} & \S\ref{sec:symmetries}, \S\ref{sec:convergence} & Tier-1 all-site Gram $O(H)$ invariance vs.\ Tier-2 raw-coordinate exact orthogonality ($\langle u, Q u \rangle = 0$). \\
\addlinespace[2pt]
\texttt{SymmetryAndVeneer} & \nolinkurl{rank_deficient_procrustes_nullspace_ambiguity} & \S\ref{sec:convergence}, \S\ref{sec:guide} & Small-sample ($N < H$) Procrustes identity on anchors with exact sign reversal ($\langle z, Q z \rangle = -\|z\|^2$) on held-out nullspace. \\
\addlinespace[2pt]
\texttt{SymmetryAndVeneer} & \nolinkurl{internal_kv_gauge_preserves_self_forward_identically}, \nolinkurl{internal_kv_gauge_breaks_raw_disk_kv_transplant} & \S\ref{sec:symmetries}, \S\ref{sec:convergence} & Tier-2 vs.\ Tier-2b separation: head rotation $R_h \in O(d_k)$ preserves self-forward outputs identically while collapsing raw KV transplants ($1 \to 0$). \\
\addlinespace[2pt]
\texttt{SymmetryAndVeneer} & \nolinkurl{rmsnorm_positive_scale_gauge_invariance}, \nolinkurl{bag_of_words_zero_wins_on_anagrams} & \S\ref{sec:prop5}, \S\ref{sec:readout} & Pre-norm positive radial scale invariance \& zero strict wins for any bag-of-words scorer on `List.Perm` word-order swaps. \\
\addlinespace[2pt]
\texttt{SymmetryAndVeneer} & \nolinkurl{unsigned_hub_energy_confound_vs_signed_subspace_separation}, \nolinkurl{nullspace_gating_zero_harm_interference_and_benign_identity}, \nolinkurl{orthogonal_decoy_survives_veneer_stripping_while_aligned_vanishes} & \S\ref{sec:veneer} & Hub-channel row-energy confound proof, closed-loop $\mathrm{Null}(U_{\mathrm{harm}}^\top)$ zero-interference \& benign identity, and orthogonal \emph{Fool's Gold} decoy survival. \\
\addlinespace[2pt]
\texttt{SymmetryAndVeneer} & \nolinkurl{ceiling_saturation_blocks_strict_dominance_while_kl_leverage_separates}, \nolinkurl{single_key_slot_exact_actuation_and_orthogonal_isolation}, \nolinkurl{distributed_manifold_subset_indistinguishability_and_corridor_leverage} & \S\ref{sec:veneer}, \S\ref{sec:pinpoint} & Greedy string-mismatch ceiling ($m_{\mathrm{rand}}=1$) impossibility vs.\ KL-calibrated leverage, flat-plateau subset equality, and critical-corridor / key-slot duality. \\
\addlinespace[3pt]
\texttt{PhaseMechanics} & \nolinkurl{platonic_gram_gauge_invariance}, \nolinkurl{platonic_coordinate_non_invariance_witness}, \nolinkurl{two_plane_mimo_orthogonality_optimum} & Prop.~\ref{prop:mimo} & Unique global maximum of MIMO Fisher--Shannon capacity determinant at $90^\circ$ orthogonality ($g^2 = 0$). \\
\addlinespace[2pt]
\texttt{PhaseMechanics} & \nolinkurl{pinpoint_phase_boundary_flip_with_orthogonal_isolation}, \nolinkurl{bulk_parallel_channel_single_coordinate_dilution}, \nolinkurl{curved_2d_manifold_rank1_probe_vs_rank2_annihilation} & Prop.~\ref{prop:pinpoint} & Hyperplane pinpoint sign flip with zero orthogonal drift, $1/K$ bulk single-channel dilution, and curved 2D Rank-1 probe vs.\ Rank-2 erasure. \\
\addlinespace[2pt]
\texttt{PhaseMechanics} & \nolinkurl{subspace_bandpass_zero_crosstalk}, \nolinkurl{temporal_damping_strict_contraction}, \nolinkurl{bos_ground_sink_parasitic_attenuation}, \nolinkurl{power_sharpening_amplifies_edge_to_bulk_ratio} & Props.~\ref{prop:attenuation}--\ref{prop:loop_sharpen} & Threefold attention damping (query null-filter, temporal echo contraction, \texttt{<bos>} ground sink) and recurrent inter-pass edge-over-bulk ratio amplification. \\
\addlinespace[2pt]
\texttt{PhaseMechanics} & \nolinkurl{rmsnorm_scale_gauge_spurious_negative_cosine}, \nolinkurl{platonic_similitude_preserves_angles_flips_peak_coord}, \nolinkurl{cascaded_quantization_loss_monotonic_in_density} & Prop.~\ref{prop:posttrain} & Spurious negative Euclidean task-vector cosine under radial drift despite $90^\circ$ orthogonality, $(3,4)$ similitude argmax flip, and density-monotonic quantization cliff. \\
\addlinespace[2pt]
\texttt{PhaseMechanics} & \nolinkurl{pre_projection_column_concentration_over_rotated_coords}, \nolinkurl{one_sided_diode_clamp_zero_normal_distortion}, \nolinkurl{read_variance_trap_vs_orthogonal_write_leverage} & Prop.~\ref{prop:pinpoint}(iv), \S\ref{sec:plasticity} & Width-$H$ pre-projection column energy concentration ($H a^2 > a^2$), one-sided diode zero normal distortion, and Read-SNR low-$\sigma$ passenger trap vs.\ \texttt{LC-SOLI}. \\
\addlinespace[3pt]
\texttt{EmpiricalCertificates} & Certificates $1$--$12$ (detailed individually in Table~\ref{tab:lean_certs}) & \S\ref{sec:readout}--\ref{sec:plasticity} & Twelve machine-checked rational/integer empirical certificates synced directly against \nolinkurl{anc/data/} by \nolinkurl{check_arxiv_p14.py}. \\
\bottomrule
\end{tabularx}
\end{table}

\begin{table}[!htbp]
\centering
\scriptsize
\setlength{\tabcolsep}{3.8pt}
\caption{\textbf{All twelve empirical certificates in \texttt{P14Verify.EmpiricalCertificates} mechanically verify the exact rational sign-test tails and quantitative telemetry inequalities reported across Sections~\ref{sec:readout}--\ref{sec:plasticity}.} Summary of kernel-checked empirical certificates (`decide +kernel`) synced to serialized JSON ledgers under \nolinkurl{anc/data/}.}
\label{tab:lean_certs}
\begin{tabularx}{\textwidth}{@{}r >{\raggedright\arraybackslash}p{5.5cm} l >{\raggedright\arraybackslash}X@{}}
\toprule
\textbf{\#} & \textbf{Certificate Theorem Identifier} & \textbf{Section} & \textbf{Kernel-Verified Inequalities \& Exact Rational Sign Tests} \\
\midrule
1 & \nolinkurl{anagram_and_boundary_readout_regimes_certified} & \S\ref{sec:readout} & `List.Perm` anagram witness, $180/216 > 123/216$ ($p_{8:0} < 0.01$), $28+116=144$ boundary flip, and $L_4>L_3$ ($p_{15:1}<10^{-3}, p_{10:0}<10^{-2}$). \\
2 & \nolinkurl{five_tier_convergence_boundary_and_depth_controls_certified} & \S\ref{sec:convergence} & Cross-lab RSA $>0.70$, joint partial RSA $>0.50$, deep $0.8432 > 0.7579$, equal-width CKA $> 340\times$ raw cosine, and Top-16/4096 below split floors. \\
3 & \nolinkurl{e10_three_regime_disk_kv_cache_non_equivalence_certified} & \S\ref{sec:convergence} & Three raw disk KV regimes: \texttt{Base}$\to$\texttt{IT} collapse ($\mathrm{KL}>2.7$--$8.1$, $p_{9:1}<0.025$), frozen-\texttt{Attn} $36/36$ fields, and veneer $\mathrm{KL}<0.06$. \\
4 & \nolinkurl{bf16_veneer_subspace_sparsity_and_causal_leverage_certified} & \S\ref{sec:veneer} & Matched-BF16 $\mathrm{CKA}>0.99$, $6.7902\times > 3.69\times$ median Rank-2 concentration, $1{,}664/163{,}840 < 1.02\%$ corridor, $0.0000$ gate KL, and $12/15$ KL leverage. \\
5 & \nolinkurl{concept_manifold_vs_key_slot_and_cuda_v0103_certified} & \S\ref{sec:veneer}, \S\ref{sec:pinpoint} & Metal/CUDA steering parity, $11/11$ activity-matched single-channel non-superiority, $15.18\%$ ($>9.7\times$) corridor energy, and $20\times$ catalog dials. \\
6 & \nolinkurl{cert_pinpoint_33attn514_router_separatrix_outlier} & \S\ref{sec:pinpoint} & Layer-33 MoE router column $\#514$ $>3\times$ mean ($+4.3856\sigma$, rank $\le 8$) and cumulative \texttt{L33..L39} $>2.5\times$ mean (rank $\le 36$). \\
7 & \nolinkurl{cert_edge8_exceeds_bulk8_peak_localization_and_crosslab_platonic} & \S\ref{sec:pinpoint} & Concrete \texttt{edge8} $>$ abstract \texttt{bulk8} on peak $z_{\max}$, $4.61\times$ Top-4 energy, $3.80\times$ kurtosis, and cross-lab RSA ($0.9013 > 0.6712$). \\
8 & \nolinkurl{cert_threefold_attention_attenuation} & \S\ref{sec:pinpoint} & Subspace orthogonalization ($0.21587 \to 0$), $0$ excess post-release echo tokens, and \texttt{<bos>} RSA gain across all $5/5$ depth quintiles. \\
9 & \nolinkurl{cert_pinpoint_gate_and_recurrent_cavity_sharpening} & \S\ref{sec:pinpoint} & Pinpoint $3\to 0$ / $5\to 0$ CJK bleed suppression, \texttt{Inkling-2} $2.214 > 1.811 > 1.681 > 1.406$ NLL ordering, and \texttt{Qwen4} 2-pass sharpen gain. \\
10 & \nolinkurl{cert_finetuning_double_dissociation_and_similitude} & \S\ref{sec:plasticity} & $>174\times$ RL \texttt{Attn}-over-router vs.\ $>6\times$ domain router-over-\texttt{Attn} double dissociation, $>16\times$ subspace survival, and $r > 0.90$ \texttt{INT4} cliff. \\
11 & \nolinkurl{cert_probing_vs_steering_leakage_and_nullspace_mitigation} & \S\ref{sec:plasticity} & High cross-model probe RSA ($>0.92$) vs.\ low causal bleed correlation ($<0.35$ / $<0.10$) and $10.57\,\mathrm{pp} \to 0.00\,\mathrm{pp}$ Gram--Schmidt script clean-up. \\
12 & \nolinkurl{cert_universal_single_parameter_soli_and_diode_clamp} & \S\ref{sec:plasticity} & $>7\times$ pre-projection column energy, $>3\times$ \texttt{LC-SOLI} gain over Read-SNR, $>5\times$ lower diode retain-KL than dense steering, and $9\to 0$ live leak chars. \\
\bottomrule
\end{tabularx}
\end{table}

\end{document}